\documentclass[10pt,twocolumn,letterpaper]{article}

\usepackage[pagenumbers]{preprint}

\usepackage{graphicx}
\usepackage{booktabs}
\usepackage{multirow}
\usepackage{xspace}
\usepackage{amsmath,amssymb}
\usepackage{tikz}
\usetikzlibrary{positioning,arrows.meta,calc}
\usepackage{colortbl}\definecolor{idemrow}{RGB}{232,245,243}
\usepackage{caption}

\definecolor{linkblue}{rgb}{0.21,0.49,0.74}
\usepackage[pagebackref,breaklinks,colorlinks,allcolors=linkblue]{hyperref}
\hypersetup{pdftitle={Seeing Is Not Believing: Object Permanence for Online Zero-Shot 3D Segmentation in a Changing World},pdfauthor={Yuanyang Zhang, Li Yao, Xinchao Wang}}

\title{Seeing Is Not Believing:\\Object Permanence for Online Zero-Shot 3D Segmentation in a Changing World}

\author{
Yuanyang Zhang\textsuperscript{1,2}\qquad
Li Yao\textsuperscript{1,$\dagger$}\qquad
Xinchao Wang\textsuperscript{2}\\[4pt]
\textsuperscript{1}School of Computer Science and Engineering, Southeast University, Nanjing, China\\
\textsuperscript{2}National University of Singapore, Singapore
}

\begin{document}
\input{fig/teaser}
{\renewcommand{\thefootnote}{$\dagger$}\footnotetext{Corresponding author.}}
\begin{abstract}
Online zero-shot 3D instance segmentation lifts 2D foundation-model masks into a growing map and usually assumes that the scene does not change.
However, people may move objects during the scan.
The map then keeps a ghost at the old place and may erase the object at the new place or treat it as new.
A natural remedy is to learn which object each mask shows and relocate the object when its mask appears elsewhere.
Yet even with correct identities, this wrongly relocates objects hundreds of times per scene on a static indoor benchmark, because the mask may show another part of the same object.
Following a moved object thus takes two judgments, which object a mask shows and whether that object has moved.
We therefore present \emph{Identity DEcoupled from Motion} (IDEM), which treats a move as a hypothesis to test, not a consequence of recognizing the object.
A learned network scores whether a mask shows another object, the same object in place or the same object moved, and IDEM relocates the object only if a move explains the mask better than no move.
The scores are weighted by the map's belief that the object is still in place, which falls when the camera sees that place empty.
But the old place is often seen empty only after the object appears elsewhere, or never, so the object is easily taken for a new one.
IDEM therefore keeps identities open for a fixed lag and restores them by matching new objects to earlier ones no longer seen.
With CropFormer masks on 60 test recordings from the public Aria Digital Twin dataset, existing online zero-shot segmenters recover at most 9\% of the moved objects.
Our own hybrid of rules and learned association recovers 48\% and keeps the identity of 8\%, and IDEM raises these shares to 53\% and 19\%, at a higher AP50.
Without revising identities, it keeps only 9\%.
Its gains in identity and AP50 also hold with SLAM poses, on synthetic scenes and in unseen rooms from 3RScan.
On static ScanNet++, where every relocation is an error, IDEM makes about one per scene instead of hundreds and raises AP50 from the hybrid's 0.194 to 0.302.
{\urlstyle{same}The project page is available at \url{https://github.com/zhangyuanyang21/IDEM-3DIS}.}
\end{abstract}

\section{Introduction}
\label{sec:intro}
An embodied agent exploring a new space needs a map that grows as it moves and covers objects of any category.
Online zero-shot 3D instance segmentation~\cite{onlineanyseg,esam} builds such a map. It takes masks from 2D foundation models~\cite{sam,cropformer}, which have no fixed categories, lifts them into 3D as frames arrive and merges those of the same object.

Merging views over time assumes that the scene does not change.
In Fig.~\ref{fig:teaser}, however, a can is carried from a table to a bin during the scan.
At the old place, earlier views of the can leave a \emph{ghost} in the map.
At the new place, earlier views of the empty spot may erase the can, or the bin may \emph{absorb} it.
Even if the can survives, the map treats it as a new object.
Better masks are not enough. Even with ground-truth (GT) masks, an online segmenter recovers moved objects less than half as often as movable objects of similar size left in place, and removing every pixel of a moving object does not help (Tab.~\ref{tab:g1}).
We attribute the failure to the map, which keeps outdated evidence and lacks \emph{object permanence}, the knowledge that the can on the bin is the can from the table.

A natural remedy is to teach the map to recognize the can when it reappears.
A learned classifier decides which object each mask shows, and if most of the mask lies outside that object's place in the map, the object is relocated.
This recovers moved objects, but on ScanNet++~\cite{scannetpp}, where nothing moves, it relocates objects 772 times per scene with GT and 1444 times with predicted CropFormer masks. The bottom of Fig.~\ref{fig:teaser} shows one such scene.
Even \emph{perfect} identities leave 482 relocations per development scene with GT masks, because a mask outside the object's place may show another part of it, like the far end of a sofa.
\emph{Identity is thus not motion}, and object permanence needs both.

A mask therefore raises two questions: which object is it, and has it moved? The remedy above skips the second.
We present \emph{Identity DEcoupled from Motion} (IDEM), which answers them separately and treats a move as a hypothesis to test, not a consequence of recognizing the object.
As shown in Fig.~\ref{fig:overview}, a learned network scores three hypotheses: the mask shows another object, the same object in place, or the same object moved. The object is relocated only if a move explains the mask better than no move.
In the map, earlier views lose weight where new views contradict them, so the empty spot fades once the can is seen there.
Likewise, the presence belief that an object is still at its place falls when the camera sees that place empty.
This belief weights the scores, so while the can is believed to be on the table, a can elsewhere is unlikely to be the same one.

The old place, however, is often seen empty too late. In 45\% of the test moves in the public Aria Digital Twin (ADT) dataset~\cite{adt}, this happens only after the object appears elsewhere, or never, so it looks new.
IDEM thus keeps identities open for a fixed lag and compares new objects with earlier ones no longer seen.
It can still recognize the can if the table is later seen empty or the spot on the bin was empty before.
As shown in Fig.~\ref{fig:lag}, this keeps more identities than never revising them, twice as many on the test set.

We evaluate on held-out ADT recordings, synthetic rearrangements and pick-and-place from HOI4D~\cite{hoi4d}. ScanNet++ and ScanNet200~\cite{scannet,scannet200} test whether static objects stay in place, and 3RScan~\cite{rio} rescans test transfer to unseen rooms.
The learned parts use no category labels, so \emph{zero-shot} refers to object categories. They are trained on simulation, ScanNet++ training scenes and other ADT recordings of the same apartment. Training without ADT lowers AP50, recall and identity retention (supp.).
With CropFormer masks on ADT, existing online segmenters recover at most 9\% of the moved objects. Our own hybrid, which combines rules with a learned classifier, recovers 48\% and keeps the identity of 8\%. IDEM raises these shares to 53\% and 19\%, with about one relocation per static ScanNet++ scene instead of hundreds.

In summary, our contributions are as follows:

\begin{itemize}
\item We find that identity is not motion. Even with perfect identities, moving an object when its mask lies elsewhere causes hundreds of errors per static ScanNet++ scene.
\item We propose IDEM, which tests a move instead of inferring it from recognizing the object, and recognizes objects elsewhere more readily once their old place is seen empty.
\item We restore an object's identity from evidence that arrives after it reappears, which doubles the identities kept.
\item We design a protocol for changing scenes that scores whether moved objects are found and keep their identity.
\end{itemize}

\section{Related Work}
\label{sec:related}
\paragraph{Zero-shot 3D instance segmentation.}
The standard zero-shot recipe lifts class-agnostic 2D masks from foundation models~\cite{sam,cropformer} to 3D.
Offline methods merge the masks over the full reconstruction by frame-by-frame merging~\cite{sam3d,ovir3d}, region growing~\cite{sai3d}, view-consensus graph clustering~\cite{maskclustering} or by combining them with 3D proposals~\cite{openmask3d,open3dis}.
Online methods merge them while the scene is scanned. EmbodiedSAM~\cite{esam} learns to merge lifted query features, OnlineAnySeg~\cite{onlineanyseg} maintains mask associations with voxel hashing, and Stream3D~\cite{stream3d} filters noisy masks across views before merging them. AutoSeg3D~\cite{autoseg3d} casts online segmentation as instance tracking and leaves moving objects to future work.
All of these are evaluated on static scenes.
We keep their setting of posed RGB-D, frozen 2D models and no category labels, but let objects move during the scan.
Feed-forward 4D models such as IGGT4D~\cite{iggt4d} handle dynamic scenes and predict ids that persist over a video. We compare with it as a source of identities.

\paragraph{Changing scenes.}
Long-term mapping detects changes \emph{between} visits, by object re-localization across rescans~\cite{rio}, temporally consistent instance segmentation of rescans~\cite{rescene4d} or semi-static change detection~\cite{pocd,panopticmtsdf}.
Khronos~\cite{khronos} unifies short-term dynamics and long-term changes in spatio-temporal metric-semantic SLAM with any segmentation front end, even open-set. It detects objects that persist, appear or disappear, but links observations of an object only if their boxes overlap. We also ask whether an object that appears elsewhere is one that left.
DualMap~\cite{dualmap} updates an open-vocabulary map while navigating, and SuperMap~\cite{supermap} re-activates instances by 3D-aware association and prunes outdated content by confidence. Two online zero-shot segmenters~\cite{longtermseg3d,resegmap} remove outdated geometry, tested on scans joined across a change. None of the four measures whether a moved object keeps its identity (mechanisms in supp.\ Tab.~\ref{tab:mech}).
PreSIST~\cite{presist} predicts whether an object is still where it was last seen. Concurrent work~\cite{pointrefine} tracks visible objects with a 2D tracker and re-identifies a removed object, even one that reappeared first, once a single instance passes appearance and size thresholds three times in a row. We compare with this rule, not the full system. IDEM learns the match and needs no observed removal.
We address objects moved \emph{in front of the camera, during the scan being segmented}, and test whether they keep their identity, while scanning and at the end.

\paragraph{Object-level dynamic SLAM.}
Co-Fusion, MaskFusion, MID-Fusion, EM-Fusion and TSDF++~\cite{cofusion,maskfusion,midfusion,emfusion,tsdfpp} reconstruct and track multiple moving objects, each in its own frame as in object-level SLAM~\cite{fusionpp}. They rely on per-frame tracking and, mostly, on closed-set detectors. DynaSLAM~\cite{bescos2018dynaslam} removes dynamic content, and 4D Primitive-M\^ach\'e~\cite{fourdpm} keeps primitives persistent out of view.
Moving-object segmentation, recently grounded in 3D~\cite{gmos}, finds what moves at each instant. A map must also know what has moved while unobserved, and whether it is still the same object.
We share the object-frame representation, but relocate objects instead of tracking them, as per-frame tracking lowered AP50 in an earlier version of our system (supp.). As in multiple-hypothesis tracking~\cite{reid1979mht}, we keep association open until more evidence arrives, here free-space evidence~\cite{octomap} at the old or the new place.

\section{Objects That Move During the Scan}
\label{sec:problem}
\subsection{Data}
\paragraph{Aria Digital Twin.}
In the apartment recordings of ADT~\cite{adt}, one or two people clean, cook, decorate and work, moving objects as they go. We rectify the RGB stream to a 640$\times$480 pinhole camera, sample it at 10\,fps and use the ground-truth depth, camera poses, 2D instance masks and 6-DoF object trajectories.
An object is \emph{moved} if its last observed pose lies more than 0.3\,m from an earlier observed one.
We use 20 sequences for development (150 moved objects), 60 held-out ones for testing (478 moved objects, the first 20 sequences also with Aria MPS SLAM poses) and 23 more for training.

\paragraph{Synthetic, real and static benchmarks.}
To vary layouts and the amount of motion, we build sequences in Habitat-Sim~\cite{habitat} with ReplicaCAD~\cite{habitat2} layouts of one apartment. The camera follows navigation-mesh paths with a slow look-around while small objects in view are lifted, carried and put down on furniture 1--4.5\,m away. We test on 18 sequences with moves (110 objects) and 12 without, and train on 78 more.
HOI4D~\cite{hoi4d} provides egocentric pick-and-place (52 test sequences, 49 moved objects). From 3RScan~\cite{rio}, we join two visits to a room unseen in training, with objects moved in between (173 test pairs). In 19 ScanNet++~\cite{scannetpp} and 312 ScanNet200~\cite{scannet,scannet200} scenes nothing moves, so they show what allowing for change costs.
\subsection{Causal 4D evaluation}
We score the map as it stands every 100 frames (10\,s) and at the end, and report the last snapshot unless stated.
A method cannot know where an object went after it left the camera. The ground truth at time $k$ thus holds the static surfaces observed up to $k$ and every dynamic object at the pose of its \emph{last observation} before $k$.
Object shapes are accumulated in the object frame over all observations up to $k$. Mask-boundary pixels that carry background depth inflate an object's voxel count threefold (ADT median), so we reject per-frame depth outliers and keep voxels seen in at least two frames (supp.). All numbers use this corrected ground truth.
We evaluate on the predicted map in 4\,cm voxels. Besides the main scores (Sec.~\ref{sec:exp_setup}), we report the share of objects found at IoU 0.5 (r@50) and the mean best IoU for size-matched groups (Tab.~\ref{tab:g1}). A move can leave \emph{ghost geometry} (share of the old place, once seen empty, still in the map) and \emph{ghost instances} (per moved object).

\input{fig/overview}
\subsection{How online segmenters fail}
\label{sec:fail}
\begin{table}[t]
  \centering\small
  \caption{\textbf{Moved objects in an online zero-shot segmenter.} OnlineAnySeg~\cite{onlineanyseg} with ground-truth poses on the 11 of the first 20 ADT test sequences it completes with all three inputs (77 moved objects). r@50 / mean best IoU per group. Dynamic-unmoved: movable, but left in place. They and the static objects are re-weighted to the sizes of the moved ones.}
  \label{tab:g1}
  \setlength{\tabcolsep}{2.5pt}
  \resizebox{\linewidth}{!}{%
\begin{tabular}{lccc}
    \toprule
    & moved & static & dyn.-unmoved \\
    \midrule
    GT masks & 0.156 / 0.146 & 0.173 / 0.137 & 0.331 / 0.279 \\
    + oracle motion masks & 0.130 / 0.127 & 0.173 / 0.138 & 0.334 / 0.282 \\
    CropFormer masks & 0.052 / 0.074 & 0.075 / 0.080 & 0.159 / 0.151 \\
    \bottomrule
  \end{tabular}}
\end{table}
\emph{Moved objects are found less than half as often as movable ones at rest.} Even with GT masks, OnlineAnySeg~\cite{onlineanyseg} reaches r@50 0.156 on moved objects and 0.331 on dynamic-unmoved ones of similar size (significant, Tab.~\ref{tab:g1}). Static objects of similar size are not significantly easier (0.173).
\emph{Masking out motion does not help.} With all pixels of moving objects removed before fusion (oracle motion masks), r@50 does not rise (0.130).
With CropFormer masks the order holds, and the three online segmenters of Tab.~\ref{tab:main} recover $\le$9\% of moved ADT objects.

\section{Method}
\label{sec:method}
IDEM works online, in the setting of~\cite{onlineanyseg,esam}. At each frame $t$ it receives an RGB-D image with its camera pose $T_{wc}^t$, and on selected keyframes also class-agnostic 2D masks from a frozen segmenter. It updates a 3D map that can be queried at any time.
The map is a set of instances $\mathcal{O}=\{o_j\}$, with the background in a separate grid. Each instance has a sparse submap $V_j$ of 2\,cm voxels in its own object frame, an object-to-world pose $T_j$, an appearance descriptor $f_j$ and a presence belief that the object is still at its place. Static content has $T_j=I$, and $f_j$ is the running mean of the DINOv2~\cite{dinov2} features of the instance's masks.

As shown in Fig.~\ref{fig:overview}, a learned network decides for each mask which object it shows and whether that object has moved (Sec.~\ref{sec:hyp}).
It relies on the map, which holds three beliefs that new views can revise: which instance owns each voxel (Sec.~\ref{sec:odf}), whether an object is still in place (Sec.~\ref{sec:presence}), and which object it is. The last can be corrected even after the object was treated as new (Sec.~\ref{sec:revise}).

\subsection{Object-level map}
\label{sec:base}
\paragraph{Lifting.}
We lift each mask into 3D, but drop pixels at its boundary and at depth edges, which would land on the support or in free space. Every lifted pixel adds evidence that its voxel belongs to the mask's instance. At output, a voxel goes to the instance with at least half its evidence, but small ($<$0.4\,m), relocated or revised instances skip this vote.

\paragraph{Carving.}
Surfaces that are gone must leave the map. On every mask frame (a keyframe with masks), each instance's voxels $T_jV_j$ are projected into the depth map. A voxel is \emph{confirmed} if the depth agrees. If the depth lies behind it by a margin, it is \emph{seen through} and loses evidence.

\paragraph{Relocation.}
A relocated object keeps its identity, history and appearance, but its submap is rebuilt from new views. Moving the old submap recovered fewer objects (supp.).

\subsection{Voxel ownership: revised only by contradiction}
\label{sec:odf}
If evidence only accumulated, what once stood in a place could outvote what stands there now. If it faded with time, the map would lose whatever the camera has not looked at recently. In IDEM, the evidence $c_j(v)$ that voxel $v$ belongs to $o_j$ fades only when a new view contradicts it:
\begin{equation}
c_j(v)\leftarrow \lambda\, c_j(v)\quad\text{if } v\in\mathcal{K}_t \text{ and } \mathrm{own}_t(v)\neq j,
\label{eq:odf}
\end{equation}
where $\mathcal{K}_t$ is the set of voxels hit by the current mask frame and $\mathrm{own}_t(v)$ is the instance (or background) seen at $v$. With $\lambda{=}0.5$, evidence from before an object arrived halves with each mask frame that observes the object there. In log space, this is a constant decrease, as in occupancy mapping~\cite{octomap}, which tracks whether a voxel is occupied, not whose it is.

\subsection{Object presence: lowered by departure}
\label{sec:presence}
An object can appear elsewhere only if it has left its place. The presence belief that it is still there is kept as log-odds $\beta_j$ within $[-6,6]$, set to $\beta_0{=}3$ when it is created or relocated. It changes only on mask frames with the place in view:
\begin{equation}
\beta_j \leftarrow
\begin{cases}
\beta_j + \kappa_c & \text{confirmation } (\kappa_c{=}0.5),\\
\beta_j - \kappa_d & \text{departure } (\kappa_d{=}1.5),\\
\beta_j & \text{otherwise.}
\end{cases}
\label{eq:presence}
\end{equation}
A mask assigned to $o_j$ is a \emph{confirmation}. Without one, an object with at least 10 visible voxels is confirmed if the depth agrees with at least half of them. If at least three quarters are seen through, this is a \emph{departure event}. After five without a confirmation, it is \emph{missing} and not output.

\subsection{Identity and motion: three hypotheses, one likelihood}
\label{sec:hyp}
A new mask $m$ raises two questions: \emph{which object is this?} and \emph{has that object moved?}
Static-world systems never ask the second. Learned association that relocates every object it recognizes elsewhere takes the answer to the first as the answer to the second.
IDEM keeps the two apart by weighing three hypotheses for every candidate pair $(m,o_j)$: $H_\mathrm{d}$ ($m$ shows another object), $H_\mathrm{h}$ ($m$ shows $o_j$ where it is mapped) and $H_\mathrm{v}$ ($m$ shows $o_j$, which has moved).

\paragraph{Likelihood.}
Each mask has up to nine candidates: the instances it overlaps in 3D, the instance found at its pixels when the previous mask frame is warped into the current view, and the instances most similar in appearance.
Each pair is described by appearance and by 44 cues. The appearance input is the DINOv2 and CLIP~\cite{clip} features of the mask and the object's \emph{exemplar memory}, up to 12 per-view DINOv2 descriptors meant to bridge the change of viewpoint a move brings. The cues describe geometry (3D and warped 2D overlap, size, two ICP alignments) and history (presence belief, state, departure evidence, time since the last mask, past moves).
A small likelihood network scores all pairs of a mask jointly (Fig.~\ref{fig:overview}). The mask feature attends over each object's exemplars, the result is fused with the cues, and the pairs of the mask then attend to each other, so that each decision sees its alternatives.
A three-way head gives the probabilities $p_\mathrm{d},p_\mathrm{h},p_\mathrm{v}$ of the three hypotheses, averaged over three independently trained networks.
The ground truth labels a pair $H_\mathrm{d}$ if the mask and the instance hold different objects (supp.). Otherwise the label is $H_\mathrm{v}$ if the object moved by more than 5\,cm or 15$^\circ$ since the instance last received a mask, and $H_\mathrm{h}$ if not.

\paragraph{Association score from the map's beliefs.}
The network's output carries the frequencies $\pi_\mathrm{d}$ and $\pi_\mathrm{s}{=}\pi_\mathrm{h}{+}\pi_\mathrm{v}$ of ``another'' and ``same object'' in training logs (supp.), which are rich in rearrangement. The current scan may not be, so our score $S_{mj}$ replaces them with a prior $q_{mj}$ from the map's belief:
\begin{equation}
S_{mj} = \log\frac{p_\mathrm{h}+p_\mathrm{v}}{p_\mathrm{d}} - \log\frac{\pi_\mathrm{s}}{\pi_\mathrm{d}} + \operatorname{logit} q_{mj}.
\label{eq:posterior}
\end{equation}
The prior asks whether $o_j$ can be where the mask is. A mask that overlaps $o_j$ (at least 5\% of its voxels, or a warped 2D IoU of at least 0.2) fits if the object is still in its place, so $q_{mj}=b_j=\sigma(\beta_j)$. A mask elsewhere fits only if the object has left, so $q_{mj}=\rho\,(1-b_j)$ with $\rho{=}0.5$. Seeing the old place empty thus makes it easier to recognize the object elsewhere, and believing the object in place makes it harder. The latter is deliberately conservative and trades some identities for AP50 with CropFormer masks (Sec.~\ref{sec:exp_abl}).
As the network also sees the belief among its cues, $S_{mj}$ is a prior-corrected score, not a calibrated posterior (supp.).
Masks and instances are matched one-to-one by decreasing score among pairs with $S_{mj}>0$.
A further mask of a matched instance may be a fragment of it. It is tested with the same score under a fragment prior $q{=}0.2$ and needs at least 5\% 3D support. Every other mask starts a new instance.

\paragraph{Motion.}
Recognizing an object elsewhere is not enough to relocate it. For a matched pair, the same output also answers the second question: $r_{mj}=p_\mathrm{v}/(p_\mathrm{h}+p_\mathrm{v})$ is the probability of ``moved'' given ``same object''.
The object is relocated (Sec.~\ref{sec:base}) only if $r_{mj}\ge\frac12$ and the geometry is ambiguous (less than a quarter of the mask on the object, or their median points over 10\,cm apart). Otherwise the mask is fused at the object's current pose.
Our learned-association baselines relocate a match when less than a quarter of the mask lies on it and they are over 15\,cm apart. Sec.~\ref{sec:exp_hyp} shows what that costs, and Sec.~\ref{sec:exp_abl} what the belief prior adds.

\subsection{Identity: fixed-lag smoothing}
\label{sec:revise}
\begin{figure}[t]\centering
\definecolor{tTeal}{RGB}{13,158,148}\definecolor{tOrange}{RGB}{240,140,30}\definecolor{tRed}{RGB}{214,38,41}
\definecolor{tInk}{RGB}{55,60,70}\definecolor{tBlue}{RGB}{52,103,186}
\begin{tikzpicture}[x=1cm,y=1cm,font=\fontfamily{phv}\fontsize{6}{7}\selectfont,line cap=round,line join=round,
  ax/.style={black!70,line width=0.5pt},tk/.style={black!70,line width=0.5pt},
  lab/.style={text=tInk,inner sep=1pt},ttl/.style={anchor=south west,inner sep=0pt,font=\fontfamily{phv}\fontsize{6.5}{7.5}\selectfont\bfseries,text=tInk}]
\draw[black!22,line width=0.6pt] (4.447,-2.120) -- (4.447,-4.220);
\node[ttl] at (0,0.09) {\textbf{a}\enspace The evidence that an object left often arrives late, or never};
\draw[ax] (1.150,0) -- (1.150,-1.500) -- (7.900,-1.500);
\draw[tk] (1.150,-1.154) -- ++(-0.06,0) node[left,lab] {0.4};
\draw[tk] (1.150,-0.769) -- ++(-0.06,0) node[left,lab] {0.6};
\draw[tk] (1.150,-0.385) -- ++(-0.06,0) node[left,lab] {0.8};
\draw[tk] (1.150,0.000) -- ++(-0.06,0) node[left,lab] {1.0};
\draw[tk] (1.307,-1.500) -- ++(0,-0.06);
\draw[tk] (2.877,-1.500) -- ++(0,-0.06);
\draw[tk] (4.447,-1.500) -- ++(0,-0.06);
\draw[tk] (6.016,-1.500) -- ++(0,-0.06);
\draw[tk] (7.586,-1.500) -- ++(0,-0.06);
\node[rotate=90,lab,align=center,anchor=south] at (0.42,-0.750) {old place\\[-1pt]seen empty};
\draw[black!35,line width=0.5pt,dash pattern=on 0.8pt off 1.2pt] (1.150,-1.107) -- (7.900,-1.107);
\draw[tInk,line width=1.0pt] (1.307,-1.107) -- (1.333,-1.107) -- (1.333,-1.079) -- (1.359,-1.079) -- (1.359,-1.065) -- (1.412,-1.065) -- (1.412,-1.051) -- (1.464,-1.051) -- (1.464,-1.038) -- (1.490,-1.038) -- (1.490,-1.024) -- (1.516,-1.024) -- (1.516,-0.996) -- (1.569,-0.996) -- (1.569,-0.982) -- (1.595,-0.982) -- (1.595,-0.955) -- (1.699,-0.955) -- (1.699,-0.941) -- (1.726,-0.941) -- (1.726,-0.927) -- (1.778,-0.927) -- (1.778,-0.913) -- (1.804,-0.913) -- (1.804,-0.899) -- (1.961,-0.899) -- (1.961,-0.844) -- (1.987,-0.844) -- (1.987,-0.830) -- (2.144,-0.830) -- (2.144,-0.789) -- (2.170,-0.789) -- (2.170,-0.761) -- (2.275,-0.761) -- (2.275,-0.747) -- (2.667,-0.747) -- (2.667,-0.733) -- (3.138,-0.733) -- (3.138,-0.719) -- (3.295,-0.719) -- (3.295,-0.706) -- (3.871,-0.706) -- (3.871,-0.692) -- (5.310,-0.692) -- (5.310,-0.678) -- (7.848,-0.678);
\node[lab,anchor=north east,text=black!55] at (7.880,-1.147) {42\% already before the object is seen again};
\draw[black!55,line width=0.5pt,{Stealth[length=2.6pt,width=2.4pt]}-{Stealth[length=2.6pt,width=2.4pt]}] (7.508,-0.648) -- (7.508,0.000);
\node[lab,anchor=east] at (7.428,-0.339) {35\% never};
\node[lab,anchor=south east,text=black!50] at (4.407,-4.200) {departure lag we use};
\node[ttl] at (0,-2.030) {\textbf{b}\enspace Revision within a lag keeps more identities than a filter};
\draw[ax] (1.150,-2.120) -- (1.150,-4.220) -- (7.900,-4.220);
\draw[tk] (1.150,-4.220) -- ++(-0.06,0) node[left,lab] {0.0};
\draw[tk] (1.150,-3.800) -- ++(-0.06,0) node[left,lab] {0.1};
\draw[tk] (1.150,-3.380) -- ++(-0.06,0) node[left,lab] {0.2};
\draw[tk] (1.150,-2.960) -- ++(-0.06,0) node[left,lab] {0.3};
\draw[tk] (1.150,-2.540) -- ++(-0.06,0) node[left,lab] {0.4};
\draw[tk] (1.150,-2.120) -- ++(-0.06,0) node[left,lab] {0.5};
\draw[tk] (1.307,-4.220) -- ++(0,-0.06) node[below,lab] {0};
\draw[tk] (2.877,-4.220) -- ++(0,-0.06) node[below,lab] {300};
\draw[tk] (4.447,-4.220) -- ++(0,-0.06) node[below,lab] {600};
\draw[tk] (6.016,-4.220) -- ++(0,-0.06) node[below,lab] {900};
\draw[tk] (7.586,-4.220) -- ++(0,-0.06) node[below,lab] {1200};
\node[rotate=90,lab,align=center,anchor=south] at (0.42,-3.170) {moved objects\\[-1pt]keeping identity};
\node[lab,anchor=north] at (4.525,-4.520) {(a) frames since the object is first seen at its new place\quad (b) revision lag $L$};
\draw[tBlue,line width=0.7pt,dash pattern=on 2.4pt off 1.6pt] (1.150,-3.576) -- (7.900,-3.576);
\draw[tOrange,line width=0.7pt,dash pattern=on 2.4pt off 1.6pt] (1.150,-3.800) -- (7.900,-3.800);
\draw[tBlue,line width=1.0pt] (1.307,-3.016) -- (1.464,-2.848) -- (1.778,-2.512) -- (2.249,-2.456) -- (2.877,-2.428) -- (4.447,-2.484) -- (7.586,-2.484);
\fill[white] (1.307,-3.016) circle (0.062); \fill[tBlue] (1.307,-3.016) circle (0.045);
\fill[white] (1.464,-2.848) circle (0.062); \fill[tBlue] (1.464,-2.848) circle (0.045);
\fill[white] (1.778,-2.512) circle (0.062); \fill[tBlue] (1.778,-2.512) circle (0.045);
\fill[white] (2.249,-2.456) circle (0.062); \fill[tBlue] (2.249,-2.456) circle (0.045);
\fill[white] (2.877,-2.428) circle (0.062); \fill[tBlue] (2.877,-2.428) circle (0.045);
\fill[white] (4.447,-2.484) circle (0.062); \fill[tBlue] (4.447,-2.484) circle (0.045);
\fill[white] (7.586,-2.484) circle (0.062); \fill[tBlue] (7.586,-2.484) circle (0.045);
\node[lab,anchor=south east,text=tBlue!85!black,font=\fontfamily{phv}\fontsize{6}{7}\selectfont\bfseries] at (7.880,-2.424) {ground-truth masks};
\draw[tOrange,line width=1.0pt] (1.307,-3.548) -- (1.464,-3.492) -- (1.778,-3.408) -- (2.249,-3.268) -- (2.877,-3.352) -- (4.447,-3.268) -- (7.586,-3.268);
\fill[white] (1.307,-3.548) circle (0.062); \fill[tOrange] (1.307,-3.548) circle (0.045);
\fill[white] (1.464,-3.492) circle (0.062); \fill[tOrange] (1.464,-3.492) circle (0.045);
\fill[white] (1.778,-3.408) circle (0.062); \fill[tOrange] (1.778,-3.408) circle (0.045);
\fill[white] (2.249,-3.268) circle (0.062); \fill[tOrange] (2.249,-3.268) circle (0.045);
\fill[white] (2.877,-3.352) circle (0.062); \fill[tOrange] (2.877,-3.352) circle (0.045);
\fill[white] (4.447,-3.268) circle (0.062); \fill[tOrange] (4.447,-3.268) circle (0.045);
\fill[white] (7.586,-3.268) circle (0.062); \fill[tOrange] (7.586,-3.268) circle (0.045);
\node[lab,anchor=south east,text=tOrange!85!black,font=\fontfamily{phv}\fontsize{6}{7}\selectfont\bfseries] at (7.880,-3.208) {CropFormer masks};
\node[lab,anchor=north east,text=black!55] at (7.880,-3.830) {dashed: filter (no revision)};
\end{tikzpicture}
\caption{\textbf{Why a filter is not enough} (ADT development). (a) Of the 139 moved objects seen at their new place, the fraction whose old place has been seen empty within so many frames of that first sighting (ground truth), 42\% before it and 35\% never. (b) Moved objects keeping their identity (150 in 20 sequences) when the departure look-back and window and the maximum arrival age are all $L$ (at $L{=}0$ a departure is scored once, when marked missing, with no arrival trigger). We use 600 frames after a departure and 300 after an arrival (62 / 33 kept with GT / CropFormer masks).}
\label{fig:lag}
\end{figure}
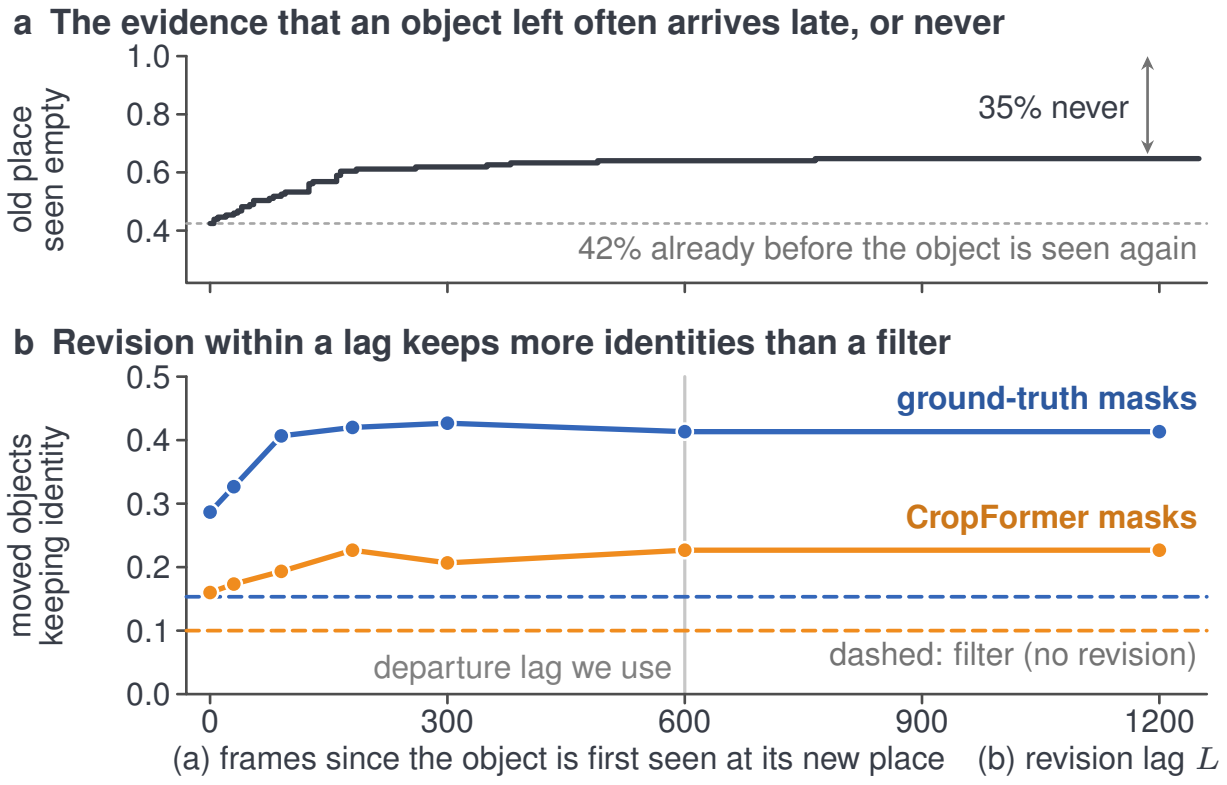
The evidence that an object has left often comes late, or never. On the ADT test split, 15\% of moved objects are seen at their new place before their old place is seen empty, and for another 30\% the old place is never seen empty (Supp.~\ref{sec:supp_order}). When such an object reappears, no free-space evidence says that it has left, and the prior favors a new instance.
We therefore keep identity decisions open for a fixed lag and revise them when the deciding evidence arrives. Revision matches objects that have left (\emph{departures}) one-to-one with newer instances (\emph{arrivals}). It uses only frames already seen, so IDEM stays online.

\paragraph{Candidate pairs.}
Once $o_a$ is marked missing (Sec.~\ref{sec:presence}), it stays open for $L{=}600$ input frames. Longer lags hardly help (Fig.~\ref{fig:lag}b). Its candidates are the current instances $o_b$ created after $o_a$ and no earlier than $L$ frames before the last mask of $o_a$.
A classifier scores each pair from appearance (DINOv2 and CLIP similarity, also between the two exemplar memories), shape (ratios of principal extents), context (size, distance, timing, states, beliefs) and \emph{arrival evidence}, that is, how much of $o_b$'s space was seen empty before $o_b$ was first segmented.

\paragraph{Assignment.}
Open pairs are re-scored as evidence accumulates, on mask frames whose input-frame index is a multiple of 30. Pairs above 0.3 are accepted greedily. Then $o_a$ takes over $o_b$'s geometry and keeps its identity and history. A wrong revision mislabels $o_b$ but keeps its geometry.

\paragraph{Unobserved departures.}
The old place may never be seen again, so pairs are also opened from the arrival side. From 20 to 300 frames after it appeared, an instance whose space had been seen empty is paired with the five most similar older instances that are not missing but have received no mask since, and assigned one-to-one in the same way.
As these old objects have not been seen to leave, a second classifier trained for this case scores the pairs (threshold 0.7, set on development data like the first). If such a pair is wrong, the old object also loses its submap.

\paragraph{Training.}
We train on 66 rearrangement and 12 static sequences from Habitat-Sim, 23 ADT sequences and 19 ScanNet++ training scenes, with CropFormer and GT masks. None is a development or test sequence, but some overlap in content (supp.). The synthetic ones use the six ReplicaCAD layouts and objects of 18 test sequences, with other moves. The ADT ones were recorded in the test apartment, three of them by a second person during a test sequence.
Each decision shapes the map that later ones see, so we log training pairs (0.68\,M for the likelihood network) while running the system's previous models, as in DAgger~\cite{dagger}. Masks without a moved candidate are subsampled and weighted up accordingly. Static scenes mostly supply negatives for revision. All models are frozen at test time.

\section{Experiments}
\label{sec:exp}
\begin{table*}[t]
  \centering\small
  \caption{\textbf{Main results}: AP50 / R$_\text{mv}$ on the dynamic benchmarks and AP50 on static ScanNet++ and ScanNet200 (class-agnostic, our voxel protocol). SLAM poses: 20 of the 60 ADT sequences. Bold: best per column and mask source. --: not run. $^*$Significant difference from IDEM (paired bootstrap, 95\%). $^\dagger$Runs out of 24\,GB on the longest sequences and is reported and compared on those it completes (CropFormer / GT masks: ADT 28 / 30 of 60, synthetic 22 / 22 of 30, ScanNet200 311 / 309 of 312, ScanNet++ 11 / 11 of 19, where IDEM reaches 0.273 / 0.713). $^\ddagger$Own detector instead of CropFormer. Its map holds only detected objects, so AP50 is measured on a much smaller domain (pairwise map intersection: supp.\ Sec.~\ref{sec:supp_more}). It covers 59 of 60 ADT and 18 of 19 ScanNet++ sequences. $^\circ$Only 31\% of the HOI4D GT masks overlap an IGGT4D instance. The rest are associated by the map's rules. All methods, AP50$_\text{mv}$ and ghost metrics: supp.}
  \label{tab:main}
  \setlength{\tabcolsep}{3.5pt}
  \begin{tabular}{lccccccccccc}
    \toprule
    & \multicolumn{2}{c}{ADT} & \multicolumn{2}{c}{ADT, SLAM poses} & \multicolumn{2}{c}{Synthetic} & \multicolumn{2}{c}{HOI4D} & ScanNet++ & ScanNet200 \\
    \cmidrule(lr){2-3}\cmidrule(lr){4-5}\cmidrule(lr){6-7}\cmidrule(lr){8-9}\cmidrule(lr){10-10}\cmidrule(lr){11-11}
    & AP50 & R$_\text{mv}$ & AP50 & R$_\text{mv}$ & AP50 & R$_\text{mv}$ & AP50 & R$_\text{mv}$ & AP50 & AP50 \\
    \midrule
    \multicolumn{11}{l}{\emph{CropFormer masks}} \\
    OnlineAnySeg$^\dagger$ & 0.040$^*$ & 0.058$^*$ & -- & -- & 0.251$^*$ & 0.391$^*$ & 0.244 & 0.224$^*$ & 0.245 & 0.289$^*$ \\
    ESAM-E & 0.015$^*$ & 0.071$^*$ & 0.015$^*$ & 0.090$^*$ & 0.155$^*$ & 0.436$^*$ & 0.122$^*$ & 0.286$^*$ & 0.101$^*$ & 0.332$^*$ \\
    Stream3D & 0.046$^*$ & 0.089$^*$ & 0.052$^*$ & 0.069$^*$ & 0.271$^*$ & 0.582$^*$ & 0.228$^*$ & 0.347$^*$ & 0.203$^*$ & 0.363$^*$ \\
    SAM\,2 tracking & 0.115$^*$ & 0.421$^*$ & 0.114$^*$ & 0.361$^*$ & 0.344$^*$ & 0.718 & 0.249$^*$ & 0.490$^*$ & 0.102$^*$ & -- \\
    IGGT4D tracking & 0.101$^*$ & 0.397$^*$ & 0.085$^*$ & 0.306$^*$ & 0.316$^*$ & 0.645$^*$ & 0.241$^*$ & 0.510$^*$ & 0.095$^*$ & -- \\
    DualMap$^\ddagger$ & 0.257 & 0.229$^*$ & -- & -- & \textbf{0.536}$^*$ & 0.409$^*$ & 0.289 & \textbf{0.673} & \textbf{0.350} & -- \\
    learned everywhere & 0.225$^*$ & 0.462$^*$ & 0.208$^*$ & 0.493 & 0.413$^*$ & 0.745 & 0.227$^*$ & 0.612 & 0.204$^*$ & 0.358$^*$ \\
    geometry-first hybrid & 0.243$^*$ & 0.483$^*$ & 0.224$^*$ & 0.463 & 0.427$^*$ & 0.755 & 0.275 & 0.626 & 0.194$^*$ & 0.379$^*$ \\
    \rowcolor{idemrow}\textbf{IDEM (ours)} & \textbf{0.270} & \textbf{0.527} & \textbf{0.261} & \textbf{0.535} & 0.467 & \textbf{0.782} & \textbf{0.290} & 0.653 & 0.302 & \textbf{0.421} \\
    \midrule
    \multicolumn{11}{l}{\emph{ground-truth masks}} \\
    OnlineAnySeg$^\dagger$ & 0.267$^*$ & 0.147$^*$ & -- & -- & 0.615$^*$ & 0.420$^*$ & 0.381$^*$ & 0.102$^*$ & 0.624$^*$ & 0.440$^*$ \\
    Stream3D & 0.268$^*$ & 0.175$^*$ & 0.210$^*$ & 0.104$^*$ & 0.610$^*$ & 0.682$^*$ & 0.472$^*$ & 0.245$^*$ & 0.419$^*$ & 0.680$^*$ \\
    SAM\,2 tracking & 0.639$^*$ & 0.551$^*$ & 0.491$^*$ & 0.472$^*$ & 0.771$^*$ & 0.845$^*$ & 0.762 & 0.408 & 0.375$^*$ & -- \\
    IGGT4D tracking & 0.589$^*$ & 0.514$^*$ & 0.443$^*$ & 0.493$^*$ & 0.723$^*$ & 0.755$^*$ & \textbf{0.763}$^\circ$ & 0.388$^\circ$ & 0.274$^*$ & -- \\
    learned everywhere & 0.667$^*$ & 0.575$^*$ & 0.519$^*$ & 0.507$^*$ & 0.800$^*$ & 0.855$^*$ & 0.735$^*$ & 0.388 & 0.327$^*$ & 0.748$^*$ \\
    geometry-first hybrid & 0.685$^*$ & 0.608$^*$ & 0.568$^*$ & 0.539$^*$ & 0.838$^*$ & 0.873$^*$ & 0.753 & 0.361 & 0.466$^*$ & 0.845$^*$ \\
    \rowcolor{idemrow}\textbf{IDEM (ours)} & \textbf{0.707} & \textbf{0.683} & \textbf{0.589} & \textbf{0.681} & \textbf{0.854} & \textbf{0.900} & \textbf{0.763} & \textbf{0.429} & \textbf{0.675} & \textbf{0.916} \\
    \bottomrule
  \end{tabular}
\end{table*}
\subsection{Setup}
\label{sec:exp_setup}
\paragraph{Tuning.}
Design choices and tuning use development splits (20 ADT and 15 HOI4D sequences, 12 ScanNet++ scenes, 54 3RScan pairs), not test data.

\paragraph{Baselines.}
OnlineAnySeg~\cite{onlineanyseg}, EmbodiedSAM~\cite{esam} (ESAM-E) and Stream3D~\cite{stream3d} are recent online zero-shot segmenters. DualMap~\cite{dualmap} is an open-vocabulary mapper for changing scenes with its own detector.
Two baselines take identities from a tracker. In \emph{SAM\,2 tracking}, SAM\,2~\cite{sam2} propagates every mask over windows of 12 mask frames, a mask takes the identity of the track it overlaps, and an object whose track reappears elsewhere is relocated. A variant adds only the re-identification rule of~\cite{pointrefine} (tuned CLIP and DINO thresholds, supp.). \emph{IGGT4D tracking} uses the ids of IGGT4D~\cite{iggt4d}.
Two baselines use learned association in our framework. \emph{Learned everywhere} decides every association with an identity model (gradient-boosted, 25 cues) and relocates accepted matches with less than 25\% 3D support and over 15\,cm offset. The \emph{geometry-first hybrid} keeps 3D-overlap matches by rule and asks the identity model only where geometry fails. The model is trained on IDEM's data (for learned everywhere without static scenes, supp.).
IDEM averages three likelihood networks, and each alone scores above the hybrid on ADT and ScanNet++ (supp.). Hybrid scores average three models unless marked. We test differences by a paired bootstrap over sequences (95\%).

\paragraph{Settings and metrics.}
CropFormer~\cite{cropformer} masks are the zero-shot setting. Ground-truth 2D masks isolate map maintenance from mask errors.
We report class-agnostic AP50 and, for moved objects, whether they are recovered and keep their identity. R$_\text{mv}$ is the fraction of moved objects (at least 8 ground-truth voxels at the end) whose final best mask exceeds IoU 0.5. R$_\text{id}$ is the fraction of all moved objects whose final mask reaches IoU $\ge0.5$ and belongs to an instance created for the object before the move.

\subsection{Moved objects without breaking static scenes}
\label{sec:exp_main}
\begin{table*}[t]
  \centering\footnotesize
  \caption{\textbf{Ablation} (60 ADT test sequences, 19 static ScanNet++ test scenes, CF: CropFormer masks). In a static scene every relocation is an error, so the last two columns count errors. Top: from rules to learned association. Verification allows a relocation beyond 15\,cm (centroids) only after departure evidence and never while the old place is confirmed. A vetoed match is either not fused or fused in place (supp.). Middle: the likelihood, its prior, and the motion decision. Bottom: switching off one belief. $^\dagger$One identity model (seed 0), whereas Tab.~\ref{tab:main} averages three for the hybrid. $^*$Significant difference from IDEM (paired bootstrap over sequences, 95\%; not tested for relocations).}
  \label{tab:ablation}
  \setlength{\tabcolsep}{4pt}
  \begin{tabular}{lcccccccccc}
    \toprule
    & \multicolumn{3}{c}{ADT, GT masks} & \multicolumn{3}{c}{ADT, CropFormer masks} & \multicolumn{2}{c}{ScanNet++ AP50} & \multicolumn{2}{c}{relocations / scene} \\
    \cmidrule(lr){2-4}\cmidrule(lr){5-7}\cmidrule(lr){8-9}\cmidrule(lr){10-11}
    & AP50 & R$_\text{mv}$ & R$_\text{id}$ & AP50 & R$_\text{mv}$ & R$_\text{id}$ & GT & CF & GT & CF \\
    \midrule
    rules & 0.647$^*$ & 0.568$^*$ & 0.075$^*$ & 0.151$^*$ & 0.406$^*$ & 0.056$^*$ & 0.473$^*$ & 0.159$^*$ & 111 & 204 \\
    learned everywhere$^\dagger$ & 0.667$^*$ & 0.575$^*$ & 0.130$^*$ & 0.225$^*$ & 0.462$^*$ & 0.082$^*$ & 0.327$^*$ & 0.204$^*$ & 772 & 1444 \\
    \quad + verification (veto: no fusion)$^\dagger$ & 0.667$^*$ & 0.587$^*$ & 0.140$^*$ & 0.228$^*$ & 0.492$^*$ & 0.119$^*$ & 0.438$^*$ & 0.258$^*$ & 198 & 459 \\
    geometry-first hybrid$^\dagger$ & 0.685$^*$ & 0.616$^*$ & 0.094$^*$ & 0.244$^*$ & 0.471$^*$ & 0.071$^*$ & 0.470$^*$ & 0.193$^*$ & 249 & 385 \\
    \midrule
    \rowcolor{idemrow}\textbf{IDEM (ours)} & 0.707 & 0.683 & 0.291 & 0.270 & 0.527 & 0.192 & 0.675 & 0.302 & 1.2 & 1.1 \\
    \midrule
    gradient-boosted likelihood & 0.703$^*$ & 0.646$^*$ & 0.291 & 0.241$^*$ & 0.467$^*$ & 0.169 & 0.654$^*$ & 0.270$^*$ & 14.7 & 43.8 \\
    training prior of ``same object'' & 0.708 & 0.667 & 0.326 & 0.239$^*$ & 0.538 & 0.224$^*$ & 0.691 & 0.236$^*$ & 1.1 & 1.0 \\
    motion: 3D support $<$25\% & 0.704 & 0.685 & 0.268 & 0.273 & 0.527 & 0.149$^*$ & 0.400$^*$ & 0.180$^*$ & 950 & 1591 \\
    \quad + verification (veto: fuse in place) & 0.699$^*$ & 0.661 & 0.253$^*$ & 0.263$^*$ & 0.492$^*$ & 0.165 & 0.574$^*$ & 0.223$^*$ & 391 & 694 \\
    motion: separate model & 0.700$^*$ & 0.633$^*$ & 0.262 & 0.269 & 0.521 & 0.186 & 0.675 & 0.296 & 3.4 & 41 \\
    two networks: identity, motion & 0.707 & 0.670 & 0.249$^*$ & 0.270 & 0.523 & 0.176 & 0.687$^*$ & 0.303 & 0.5 & 0.4 \\
    \midrule
    -- ownership revision (Sec.~\ref{sec:odf}) & 0.732$^*$ & 0.704 & 0.301 & 0.238$^*$ & 0.542 & 0.167 & 0.653$^*$ & 0.265$^*$ & 1.3 & 0.8 \\
    -- presence belief (Sec.~\ref{sec:presence}) & 0.706 & 0.659$^*$ & 0.266 & 0.261$^*$ & 0.505 & 0.182 & 0.685 & 0.303 & 0.6 & 0.7 \\
    -- identity revision: filter (Sec.~\ref{sec:revise}) & 0.704$^*$ & 0.691 & 0.144$^*$ & 0.269 & 0.525 & 0.090$^*$ & 0.672 & 0.288$^*$ & 1.1 & 0.9 \\
    \bottomrule
  \end{tabular}
\end{table*}
\emph{Existing online segmenters lose moved objects.} With CropFormer masks (used here unless stated), they recover at most 9\% of moved ADT objects (Tab.~\ref{tab:main}; maps in supp.\ Fig.~\ref{fig:qual}). Stream3D, the best of them, leaves 0.45 ghost instances per moved object.
\emph{Tracking gives identities, not motion.} SAM\,2 and IGGT4D tracking recover 42\% and 40\%, but relocate objects 507 and 1023 times per ScanNet++ scene (234 for SAM\,2 with a motion model, supp.).
\emph{A map of detected objects keeps few identities.} DualMap recovers 23\% and keeps 4\% (stricter test, supp.).
\emph{Learned association damages static scenes.} Learned everywhere and the hybrid recover five times as many moved objects as Stream3D, but on ScanNet++ their AP50 is 0.10--0.11 below IDEM's (0.21--0.35 with GT masks).
\emph{IDEM avoids this damage.} It makes about one relocation per ScanNet++ scene. On ADT, it beats the hybrid in recovered objects (53\% vs.\ 48\%, GT masks 68\% vs.\ 61\%) and AP50, all significant. Its other CropFormer R$_\text{mv}$ gains, and both gains on HOI4D, are not significant. No method that segments the whole scene is significantly better in any column.
Tab.~\ref{tab:main} scores each method on its own map. On the ground-truth surface, the same for all, again none is significantly better (supp.\ Tab.~\ref{tab:gtdom}). The AP50 and identity gains over the hybrid persist, but the R$_\text{mv}$ gain is not significant (0.315 vs.\ 0.294, Tab.~\ref{tab:dom}).

\begin{table}[t]
  \centering\footnotesize
  \caption{\textbf{Two evaluation domains} (ADT test). \emph{Own map}: each method scored on the voxels it reconstructs (Tab.~\ref{tab:main}). \emph{GT surface}: both scored on the same observed ground-truth surface, of which IDEM / the hybrid reconstruct 47 / 46\% (GT masks) and 44 / 29\% (CropFormer). AP50 includes observed objects of at least 8 GT voxels. R$_\text{mv}$ covers the 463 moved objects with at least 8 GT voxels, both identity rows all 478. \emph{One instance}: R$_\text{id}$ counting only the instance that last held the object (IoU $\ge$0.5) in a pre-move snapshot of the method's own map, in both domains. Hybrid: three seeds. $^*$Significant vs.\ IDEM.}
  \label{tab:dom}
  \setlength{\tabcolsep}{7.2pt}
  \begin{tabular}{@{}l>{\columncolor{idemrow}}cc>{\columncolor{idemrow}}cc@{}}
    \toprule
    & \multicolumn{2}{c}{scored on own map} & \multicolumn{2}{c}{scored on GT surface} \\
    \cmidrule(lr){2-3}\cmidrule(l){4-5}
    & \textbf{IDEM} & hybrid & \textbf{IDEM} & hybrid \\
    \midrule
    \emph{GT masks} & & & & \\
    AP50 & 0.707 & 0.685$^*$ & 0.182 & 0.173$^*$ \\
    R$_\text{mv}$ & 0.683 & 0.608$^*$ & 0.490 & 0.452$^*$ \\
    R$_\text{id}$ & 0.291 & 0.098$^*$ & 0.220 & 0.061$^*$ \\
    R$_\text{id}$, one instance & 0.241 & 0.075$^*$ & 0.184 & 0.045$^*$ \\
    \midrule
    \emph{CropFormer masks} & & & & \\
    AP50 & 0.270 & 0.243$^*$ & 0.051 & 0.037$^*$ \\
    R$_\text{mv}$ & 0.527 & 0.483$^*$ & 0.315 & 0.294 \\
    R$_\text{id}$ & 0.192 & 0.079$^*$ & 0.126 & 0.054$^*$ \\
    R$_\text{id}$, one instance & 0.159 & 0.054$^*$ & 0.103 & 0.036$^*$ \\
    \bottomrule
  \end{tabular}
\end{table}
\subsection{Identity is not motion}
\label{sec:exp_hyp}
\emph{Recognizing an object does not show that it moved.} Learned everywhere makes 772 / 1444 relocations per static ScanNet++ scene, the rules 111 / 204 (GT / CropFormer masks, Tab.~\ref{tab:ablation}).
Better recognition alone would not fix this. Even with \emph{perfect} identities, relocating matches that lie mostly off the mapped object moves objects 482 / 966 times per development scene, as a mask can show an unmapped part. This costs 0.27 / 0.17 AP50 against a motion model (supp.\ Tab.~\ref{tab:oracle}).
\emph{Simple motion rules do not fix this.} Checking departure evidence (verification) still leaves learned everywhere at 198 / 459. If the 25\% support rule replaces IDEM's motion decision, its 1.2 / 1.1 relocations become 950 / 1591, or 391 / 694 with verification. A tuned distance threshold still makes 492 / 879 or loses 0.10 / 0.035 R$_\text{mv}$ (supp.\ Tab.~\ref{tab:rule}).
Learned motion decisions come close, but with GT a separate motion model finds fewer moved objects and two networks keep fewer identities.

\subsection{What each belief contributes}
\label{sec:exp_abl}
We switch off one belief at a time (Tab.~\ref{tab:ablation}, bottom; changes named are significant).
\emph{Ownership revision} adds 0.022 / 0.037 AP50 on ScanNet++ (GT / CropFormer) and 0.032 on ADT with CropFormer, but costs 0.025 there with GT.
\emph{Updating presence} instead of freezing it adds 0.024 R$_\text{mv}$ (GT) and 0.009 AP50 (CropFormer) on ADT. \emph{Identity revision} doubles R$_\text{id}$.
\emph{Presence as the prior} adds 0.031 / 0.066 AP50 on ADT / ScanNet++ over the training prior with CropFormer masks, but keeps fewer identities. A tuned fixed prior raises AP50 with GT but lowers it with CropFormer (supp.).
\emph{The likelihood network}, which also sees appearance, adds 0.037 / 0.060 R$_\text{mv}$ on ADT over trees on its 44 cues. Even with trees, IDEM keeps 2.4--3.1 times as many identities as the seed-0 hybrid at 6--11\% of its relocations.

\subsection{Keeping identity across moves}
\label{sec:exp_id}
\emph{Revision doubles the identities kept.} It raises the share of moved ADT objects that keep their identity from 14.4\% / 9.0\% to 29.1\% / 19.2\% (GT / CropFormer masks, Tab.~\ref{tab:ablation}). Scoring each departure once, when marked missing, brings 53\% / 61\% of this gain. The rest comes from wider candidate windows, re-scoring and arrival-opened pairs (supp.).
\emph{Identities return during the scan.} In the first snapshot at least 10\,s after an object came to rest, IDEM links 24\% / 19\% of 332 moved objects to a pre-move instance (IoU $\ge$0.25), the seed-0 hybrid 9\% / 7\%. Recovered identities return after a median of 11--12\,s (supp.\ Tab.~\ref{tab:lat}). Along the way, its ids switch more often than the hybrid's (supp.\ Tab.~\ref{tab:snap}).
\emph{Revisions are not free.} In static ScanNet++ scenes, they should only reunite two instances of one object, but of 26.0 / 68.8 per scene, 8.4 / 25.4 are wrong and, with CropFormer, at least 7.2 cannot be judged. Static AP50 still does not drop (supp.).
\emph{The gain holds in other settings.} IDEM also keeps significantly more identities than the hybrid with SLAM poses, on synthetic scenes, on HOI4D with CropFormer masks and in unseen 3RScan rooms (52.7\% / 8.1\% vs.\ 12.8\% / 2.3\%). There AP50 is also significantly higher, but not R$_\text{mv}$ (supp.\ Tab.~\ref{tab:rid} and Sec.~\ref{sec:supp_more}).

\section{Conclusion}
\label{sec:conclusion}
Object permanence in a map takes two judgments, which object a mask shows and whether that object has moved.
Inferring the second from the first relocates static objects hundreds of times per ScanNet++ scene, even with perfect identities.
IDEM tests a move as a hypothesis, weighs each match by the belief that the object is still in place, and revises identities on late evidence, with about one relocation per scene.
With CropFormer masks on ADT, it recovers 53\% and keeps the identity of 19\% of moved objects, against the hybrid's 48\% and 8\%.
The identity and AP50 gains hold with SLAM poses, synthetic scenes and 3RScan.

\paragraph{Limitations.}
About a third of IDEM's misses on ADT are merged into a larger instance.
With CropFormer masks every method stays low. When IDEM and the hybrid are trained without ADT, IDEM has a lower AP50 with these masks and no significant identity gain.
Under pose drift of 2\,cm (synthetic) or 4\,cm (ADT, CropFormer masks) the hybrid recovers more moved objects.
ESAM-E has a higher CropFormer AP50 on 3RScan.
The parallel CPU back end runs at 1.9--3.1\,fps, excluding masks and features.

{
    \small
    \bibliographystyle{ieeenat_fullname}
    \bibliography{main}
}

\clearpage
\maketitlesupplementary

All numbers are from the final IDEM, except in paragraphs marked $^\S$, which were run with an earlier version that used 3\,cm map voxels and gradient-boosted identity and motion models instead of the likelihood network. The components they analyse are otherwise unchanged. Numbers of other configurations (3\,cm maps, earlier versions on 3RScan, \emph{What did not work}) are labelled where they appear.

\section{Evaluation protocol details}
\label{sec:supp_eval}
\paragraph{Ground-truth state.}
At snapshot $k$ the ground truth contains (i) every static surface voxel (4\,cm) observed in some frame up to $k$, labelled with its ADT instance, and (ii) every dynamic object at the 6-DoF pose of its last observation before $k$, with its shape accumulated in the object frame over all observations up to $k$. It is built from every second frame at half resolution.
ADT's ground-truth streams are clamped outside their time bounds: over the first and last frames of a sequence (medians 125 and 154 frames, 24\% of the test frames) depth, pose and ground-truth masks repeat while the RGB images keep changing. These frames are kept in the main protocol and the SLAM trajectories are frozen over the same ranges; ``Without the frozen frames at the ends of ADT sequences'' (Sec.~\ref{sec:supp_more}) rebuilds the IDEM and hybrid maps without them, with ground-truth poses.
\paragraph{Groups and size matching.}
An object is \emph{moved} if its last observed pose lies more than 0.3\,m from an earlier observed one. The other dynamic objects of ADT are \emph{dynamic-unmoved}, and all remaining objects are static.
For group-wise r@50 and mean best IoU, static and dynamic-unmoved objects are re-weighted to the voxel-count histogram of the moved objects (bins 8/30/100/300/1000 voxels), so that the comparison is not dominated by size.
\paragraph{State metrics.}
\emph{Ghost geometry}: share of the provably stale footprint of moved objects that is still in the output map. The footprint consists of the voxels an object occupied at an earlier rest pose and that were later seen empty (depth more than 8\,cm behind them in at least two frames). Voxels outside any instance count too. Counting only instance voxels lowers the numbers (IDEM 0.035 / 0.068, hybrid 0.077 / 0.099, Stream3D 0.694 / 0.634 on ADT test with GT / CropFormer masks) but not their order.
\emph{Ghost instances}: predicted instances with at least half of their voxels on such a stale footprint, per moved object. Both are averaged over the moved objects of a sequence, then over sequences.
AP50 is class-agnostic and measured on the final map (mean over sequences), with predictions ranked by size. Each map voxel takes the label of the ground-truth surface within one voxel; voxels with no ground-truth surface there -- stale geometry in space later seen empty, or spurious geometry -- stay in the instance and lower its IoU or make it a false positive, and only instances lying entirely on unannotated surfaces are ignored.
\emph{AP50$_\text{mv}$} is AP50 over the moved objects with at least 8 voxels in the map. An unmatched instance is a false positive if at least half of it lies on the current or an earlier place of a moved object.
\emph{R$_\text{mv}$} pools the moved objects of a benchmark that keep at least 8 ground-truth voxels at the end (463 of the 478 on ADT test) and counts those whose best final instance exceeds IoU 0.5. \emph{R$_\text{id}$} pools all moved objects (478) and counts those whose best final instance reaches IoU $\ge$0.5 and was created before the object was first displaced by more than 0.3\,m, from a mask of the same object.
\emph{Ground-truth-domain AP50} (Sec.~\ref{sec:supp_more}) instead labels every observed ground-truth surface voxel with the smallest predicted instance within one voxel and measures IoU on ground-truth voxels, so every method is scored on the same domain, whatever it reconstructs, and every observed object of at least 8 voxels counts.
\emph{Significance}: sequences (rooms on 3RScan) are resampled with replacement at least 2000 times; AP50 differences are averaged over the resampled sequences, and recalls are recomputed from their pooled objects. A difference is called significant if its 95\% percentile interval excludes zero. We do not correct for multiple comparisons, and a missing star is not evidence of equivalence.
\paragraph{Object-frame ground truth.} Per frame we drop object points whose depth deviates from the object's median depth by more than $\max(5\,\text{cm}, 3\hat\sigma)$, with $\hat\sigma=1.48\,\mathrm{MAD}$, and keep 1\,cm cells seen in at least two frames. Without this, an apple in one ADT test sequence (\emph{clean} 135) spans $0.91{\times}0.82{\times}1.59$\,m and 118 cells of 4\,cm. With it, the apple measures $0.09{\times}0.08{\times}0.10$\,m and 25 cells.

\section{Data}
\label{sec:supp_data}
\paragraph{ADT.} Development: \emph{clean} 131/133/134/138/145, \emph{meal} 131/132/133/139/144, \emph{decoration} 131/132/136, \emph{work} 106/107/110, \emph{multiuser cook} 111/112, \emph{multiuser clean} 111, \emph{multiuser meal} 131.
Test, first 20 (with MPS closed-loop trajectories; per-sequence median ATE 0.1--1.2\,cm, RMSE 0.5--2.3\,cm): \emph{clean} 135/140/143/147, \emph{meal} 136/141/145, \emph{decoration} 133/135/138, \emph{work} 108/136/139, \emph{multiuser cook} 113/119/145, \emph{multiuser clean} 112/117, \emph{multiuser meal} 132/136.
Test, 40 added (drawn at random, seed 2027, from the 116 apartment sequences not used otherwise): \emph{clean} 136/144/149; \emph{decoration skeleton} 136/138; \emph{golden skeleton} 100; \emph{meal} 147/150; \emph{meal skeleton} 134/139; \emph{multiskeleton party} 106/108/114/119/122/123/127; \emph{multiuser clean} 118/119/120; \emph{multiuser cook} 116/118/141/144; \emph{multiuser meal} 133/137; \emph{multiuser party} 131/132/137/138/141/142/143/146; \emph{work} 109; \emph{work skeleton} 110/131/133/137/138.
Training: 23 further sequences, \emph{clean} 137; \emph{decoration skeleton} 134; \emph{meal} 140/143; \emph{meal skeleton} 133; \emph{multiskeleton party} 101/103/106$^b$/107$^b$/114$^b$/116/117$^b$/121/127; \emph{multiuser cook} 117/120/142/147/149; \emph{multiuser meal} 139; \emph{multiuser party} 139; \emph{work skeleton} 108/134. ($^b$: recorded by the second of two people wearing glasses, as is test sequence \emph{multiskeleton party} 127.)
Three training sequences (\emph{multiskeleton party} 106, 114 and 127) show the same activity as the test sequence of that number, recorded at the same time by the other person. The viewpoints differ, but the same objects are moved in the same way.
Leaving these three sequences (26 of the 478 moved objects) out of the test set changes the ADT entries of Tabs.~\ref{tab:main} and~\ref{tab:ablation} by at most 0.012 (OnlineAnySeg not recomputed). IDEM vs.\ the hybrid is then 0.706 vs.\ 0.685$^*$ / 0.269 vs.\ 0.242$^*$ in AP50, 0.680 vs.\ 0.607$^*$ / 0.523 vs.\ 0.478$^*$ in R$_\text{mv}$ and 0.285 vs.\ 0.091$^*$ / 0.186 vs.\ 0.075$^*$ in R$_\text{id}$ (GT / CropFormer masks). No star of Tab.~\ref{tab:main} changes. In Tab.~\ref{tab:ablation} three differences are no longer significant: R$_\text{mv}$ without the presence belief (GT masks), and with CropFormer masks R$_\text{id}$ under the training prior and AP50 of the support rule with verification. The R$_\text{mv}$ of that rule with GT masks becomes significantly lower than IDEM's.
ADT's office recordings contain no object that is moved by our definition and are not used.
\paragraph{Other benchmarks.} Synthetic: 78 training and 30 test sequences. The 18 test sequences with moves use the same six ReplicaCAD layouts and the same objects as the training sequences. The generator's seed only decides which objects move, when and where to, and in the median test sequence 63\% of the frames (48--69\%) have the camera position of a training sequence. The 12 static test sequences use other layouts. HOI4D: 52 test and 15 development sequences. ScanNet++: 19 test scenes (validation split), 12 development and 19 training scenes (training split). ScanNet200: the 312 validation scenes, for testing only. 3RScan: Sec.~\ref{sec:supp_more}.

\paragraph{Order of evidence.}
\label{sec:supp_order}
For every moved object we search the ground truth in steps of five frames. \emph{Arrival} is the first frame after the object is put down in which its ground-truth mask has at least 200 pixels. \emph{Departure} is the first frame after it is lifted in which at least three quarters of its surface points in view at the old place (at least 30 points) are seen through by at least 5\,cm.
Tab.~\ref{tab:order} counts the four possible orders.
For 45\% of the moved objects in the ADT test split and 41\% in the synthetic test split, the new place is seen first or the old place is never seen empty. When the new place is first seen, no free-space evidence then says that the object has left, so a filter that commits immediately must either relocate on a guess or start a new identity.
When the departure does follow, it comes a median of 125 frames later on ADT development (90th percentile 350). This is why a departure is also paired with instances that appeared up to 600 frames earlier. What keeping it open for another 600 frames adds is tested in Tab.~\ref{tab:revab}. The arrival-opened trigger is for departures that never come. On the test splits the delays are similar, with medians of 80 (ADT) and 110 frames (synthetic) and 90th percentiles of 365 and 444.
Almost every moved object (98--100\%) is visible in at least one sampled frame while it is carried, so a tracker could in principle follow it. In our rules system, however, per-frame rigid tracking of carried objects lowers AP50, with CropFormer masks from 0.142 to 0.092 on ADT and from 0.240 to 0.150 on the synthetic benchmark with 2\,cm drift (Tab.~\ref{tab:carry}).
\begin{table}[h]\centering\footnotesize
\caption{Order in which the evidence for a move is observed (ground truth). Dep./arr.: departure / arrival. Moved objects with at least 8 ground-truth voxels at the end, as for R$_\text{mv}$ (463 of 478 on ADT test, 145 of 150 on ADT development). Departure and arrival in the same sampled frame (6 / 1 / 1 objects) count as departure first.}
\label{tab:order}
\setlength{\tabcolsep}{3pt}\begin{tabular}{lrrrrr}\toprule
Split & Moved & Dep.\ 1st & Arr.\ 1st & Dep.\ never & Arr.\ never\\\midrule
ADT test & 463 & 49.9\% & 15.3\% & 30.0\% & 4.8\%\\
ADT dev & 145 & 40.7\% & 21.4\% & 33.8\% & 4.1\%\\
Synthetic test & 110 & 56.4\% & 20.9\% & 20.0\% & 2.7\%\\\bottomrule
\end{tabular}\end{table}

\paragraph{Perfect identity is not enough} (Tab.~\ref{tab:oracle}; Sec.~\ref{sec:exp_hyp}).
On the static ScanNet++ development scenes we replace the learned identity decision by the ground truth: a candidate pair is accepted if the majority object of the mask is also the majority object of the instance. The candidates and the one-to-one matching stay the same.
Executed as relocations whenever less than 25\% of a matched mask lies on its instance and their median points are over 15\,cm apart, perfect identities still move static objects 482 / 966 times per scene (GT / CropFormer masks).
In the second row motion is not inferred: a match is relocated only if, in addition, the mask overlaps its instance neither in 3D ($<$5\%) nor after 2D warping, that is, if it shows surface that the instance does not contain yet. This still causes 107 / 341 relocations. A further 14 / 40 matches of instances below 0.4\,m are re-aligned in place and not counted.
With a separate motion model 7.0 / 44 remain, and AP50 rises from 0.473 to 0.742 (0.172 to 0.346).
Perfect identities thus do not remove the relocation errors, and inferring motion separately removes most of them.
With CropFormer masks, perfect identities with the motion model reach 0.346 AP50 and IDEM 0.270. The two rows differ both in identity and in how motion is decided.
\begin{table}[h]
  \centering\small
  \caption{\textbf{Perfect identity is not enough} (static ScanNet++ development scenes, where every relocation is an error). AP50 and relocations per scene, GT / CropFormer masks.}
  \label{tab:oracle}
  \setlength{\tabcolsep}{2.7pt}
  \begin{tabular}{llcc}
    \toprule
    identity & motion & AP50 & relocations \\
    \midrule
    perfect & $a{<}0.25$, $\delta{>}0.15$\,m & 0.473 / 0.172 & 482 / 966 \\
    perfect & not inferred & 0.647 / 0.254 & 107 / 341 \\
    perfect & motion model & \textbf{0.742} / \textbf{0.346} & 7.0 / 44 \\
    IDEM & likelihood & 0.673 / 0.270 & \textbf{0.6} / \textbf{0.2} \\
    \bottomrule
  \end{tabular}
\end{table}

\section{One mask frame of IDEM}
\label{sec:supp_algo}
Keyframes are every second frame (5\,fps on ADT), processed at half resolution with depth up to 8\,m. GT masks are used on every keyframe on the development and the first 20 test sequences of ADT, the synthetic benchmark, HOI4D, 3RScan and ScanNet200, and on every second keyframe on the 40 added ADT test sequences. CropFormer masks are used on every second keyframe on ADT and the synthetic benchmark and on every keyframe on HOI4D, 3RScan and ScanNet200. ScanNet++ and all training sequences use both mask sources on every second keyframe. All methods of our framework receive the same mask frames. On a keyframe with masks, in this order:
\begin{enumerate}\setlength{\itemsep}{0pt}
\item \emph{Lift.} Back-project each mask with depth and pose. Pixels within one pixel of a mask boundary and at depth edges (depth range above 5\,cm in a $3{\times}3$ window) are dropped, and masks with fewer than 100 remaining pixels at this resolution are skipped. Every 10 frames the depth map is buffered for arrival evidence (last 1500 frames).
\item \emph{Candidates and likelihood.} For each mask collect up to nine candidate instances: the four with the largest 3D overlap, the instance of the overlapping mask after 2D warping of the previous mask frame, and four by appearance. The last four are the most similar among the twelve most similar instances, restricted to those within 1.5\,m of the mask or in state \emph{missing}, \emph{moving} or \emph{moved}. A static instance is thus no appearance candidate for a mask farther than 1.5\,m away. Such a move can be recovered only through the warped mask, after the instance is marked missing, or by identity revision. Compute the 44 cues (ICP only for ambiguous pairs) and score all pairs of the mask jointly with the network: $p(H_\mathrm{d}), p(H_\mathrm{h}), p(H_\mathrm{v})$.
\item \emph{Association.} Score $S_{mj}$ of ``same object'' with the presence prior (Eq.~\ref{eq:posterior}). A pair counts as overlapping if at least 5\% of the mask's voxels lie on the instance or $w_{mj}\ge0.2$, where $w_{mj}$ is the IoU of the mask with the previous mask frame's mask it overlaps most after warping into the current view, if that mask was assigned to $o_j$, and 0 otherwise; $q_{mj}$ is clipped to $[10^{-4}, 1-10^{-4}]$. Pairs are matched greedily one to one by decreasing score, provided that $S_{mj}>0$. Further masks of a matched instance are then tested as fragments ($q=0.2$, at least 5\% of the mask on it), by decreasing score.
\item \emph{Motion.} For a matched pair whose geometry is ambiguous (less than a quarter of the mask's voxels on the instance, or $\delta_{mj}$ above 10\,cm), the instance is relocated if $r_{mj}=p_\mathrm{v}/(p_\mathrm{h}+p_\mathrm{v})\ge0.5$: its old submap is dropped and rebuilt from the new observations, its presence reset to $\beta_0$ and its state set to \emph{moving}. Otherwise the mask is fused in place. The two ICP alignments serve as cues only. In an earlier version with ground-truth identity and motion, moving the old submap with ICP wherever the alignment fitted at least 75\% of the mask's points recovered 47\% / 41\% of the moved objects (GT / CropFormer masks, ADT development), and always rebuilding it 66\% / 51\%. Unambiguous pairs are fused in place. Every mask assigned to an instance, fragments included, goes through this test, in the segmenter's mask order.
\item \emph{Presence.} Every non-missing instance that received no mask and has at least 10 visible voxels (of at most 600 sampled) is tested against the depth map. A voxel is visible if it agrees with the depth to 6\,cm or is seen through, that is, the depth lies more than 8\,cm behind it, so occluded voxels do not count. A confirmation raises $\beta_j$ by $\kappa_c$, a departure (75\% of the visible voxels seen through) lowers it by $\kappa_d$, within $[-6,6]$. Five departure frames mark it \emph{missing}, which opens it as a departure for revision.
\item \emph{Identity revision.} A departure (an instance just marked missing) is scored on that mask frame against the current instances created after it and no earlier than 600 frames before it last received a mask. A pair above the threshold is accepted at once. Otherwise the departure stays open for 600 frames, its candidates refreshed at every re-scoring, unless the object is matched again. An instance aged 20 to 300 frames whose space was at least 30\% seen through before it appeared opens pairs, on re-scoring frames only, with the five most similar older live (not missing) instances that have received no mask since it appeared. On mask frames whose input-frame index is a multiple of 30 all open pairs are re-scored and accepted greedily one to one, first the departure-opened pairs above 0.3, then the arrival-opened pairs above 0.7. The departed instance takes over the arrival's geometry, presence belief and state and keeps its identity and history. Accepted revisions are not undone. The lag bounds the time from the observed departure (600 frames) or from the arrival (300 frames, arrival-opened) to the revision, not the time between arrival and departure, which the camera path decides. Measured from the moment the object comes to rest, revised identities return after a median of 11--12\,s, 90\% within 36--41\,s and 95\% within 49--52\,s, at most 79\,s (10\,s snapshots).
\item \emph{New instances.} Every mask left unmatched starts a new instance.
\item \emph{Ownership.} A voxel's evidence for an owner decays (factor 0.5) only where the current frame observes it with a different owner, and the voxel is removed below 1. Voxels of any non-missing instance that lie more than 8\,cm in front of the depth (minimum over a $3{\times}3$ window) lose 2 units of evidence and are removed at 0 (carving). Evidence counts the mask pixels that fell on the voxel.
\end{enumerate}
\emph{Output.} An instance is output if it is not missing and keeps at least 20 voxels with evidence of 2 or more. A voxel is output with the instance that holds at least half of all evidence on it, instances and background together. Two groups skip this vote: instances with an extent below 0.4\,m, whose voxels are also removed from larger instances, and relocated or revised instances, because old background evidence at the new place would outvote them.
\emph{Clocks.} Three clocks run at different rates: input frames $t$ (10\,Hz on ADT), keyframes (every second frame) and \emph{mask frames} (keyframes with masks: every keyframe or every second one, see above). All eight steps run on mask frames only; on a keyframe without masks nothing but the depth buffer is updated (when $t$ is a multiple of 10). Windows and lags (600, 300 and 1500 frames) count input frames. Open pairs are re-scored on mask frames whose input-frame index $t$ is a multiple of 30: every 30 frames with masks on every keyframe, every 60 frames with masks on every second keyframe. Snapshots are taken on mask frames whose index is a multiple of 100.
\emph{Presence updates within a mask frame}, in this order: (i) a relocation (step 4) sets $\beta_j=\beta_0$ and clears the count of departure frames; (ii) step 5 gives every non-missing instance without a mask and with at least 10 voxels in view one event: a \emph{departure} if at least 75\% of them are seen through ($\beta_j\leftarrow\beta_j-\kappa_d$, count $+1$), else a \emph{confirmation} if at least half are confirmed by depth ($\beta_j\leftarrow\beta_j+\kappa_c$, count reset), else none; (iii) a revision (step 6) gives the departed instance the arrival's current $\beta$ (before (iv); after a relocation in the same frame, $\beta_0$) and clears its count; (iv) every instance that was assigned a mask in this frame, a relocated one included, gains $\kappa_c$ and its count is reset, while a new instance starts at $\beta_0$. All values are clipped to $[-6,6]$. A relocated instance that is not taken over in the same frame thus ends at $\beta_0+\kappa_c=3.5$ (Fig.~\ref{fig:mech}). A departure taking it over inherits $\beta_0$ before that bonus. The five departure frames that mark an instance missing need not be consecutive but must not be interrupted by a confirmation or a mask.
\emph{Notation.} $t$: input frame; $T_{wc}^t$: camera-to-world pose; $o_j$: instance with object-frame submap $V_j$, object-to-world pose $T_j$ and descriptor $f_j$; $c_j(v)\ge0$: evidence that voxel $v$ belongs to $o_j$, decay $\lambda=0.5$; $\beta_j$: presence log-odds, $b_j=\sigma(\beta_j)=1/(1+e^{-\beta_j})$, $\beta_0=3$, $\kappa_c=0.5$, $\kappa_d=1.5$; $p_\mathrm{d},p_\mathrm{h},p_\mathrm{v}$: mean output of the three networks for a pair (mask $m$, instance $o_j$), averaged after the softmax; $\pi_\mathrm{d},\pi_\mathrm{h},\pi_\mathrm{v}$: frequencies in earlier training logs ($0.662/0.332/0.0057$, Sec.~\ref{sec:supp_learn}), $\pi_\mathrm{s}=\pi_\mathrm{h}+\pi_\mathrm{v}$; $q_{mj}$: prior of ``same object'' ($b_j$ with overlap, $\rho(1-b_j)$ without, $\rho=0.5$; $\pi_\mathrm{f}=0.2$ for fragments); $S_{mj}$: association score (Eq.~\ref{eq:posterior}); $r_{mj}$: probability of ``moved'' given ``same object''; $L=600$ / 300 frames: time a departure / an arrival stays open for revision.
\emph{Decisions}, with $a_{mj}$ the share of the mask's voxels on $o_j$, $w_{mj}$ the warped 2D IoU defined in step 3, and $\delta_{mj}$ the offset between mask and instance, the distance between the coordinate-wise medians of their points:
\begin{center}\footnotesize
\begin{tabular}{@{}l@{\hspace{5pt}}l@{}}
\toprule
decision & rule \\
\midrule
prior $q_{mj}$ & $b_j$ if $a_{mj}\ge0.05$ or $w_{mj}\ge0.2$, else $\rho(1-b_j)$ \\
match & greedy one-to-one by $S_{mj}$, $S_{mj}>0$ \\
fragment & owner matched $\wedge$ $a_{mj}\ge0.05$ $\wedge$ $S_{mj}|_{q=0.2}>0$ \\
relocate (IDEM) & ($a_{mj}<0.25\vee\delta_{mj}>0.1$\,m) $\wedge$ $r_{mj}\ge0.5$ \\
relocate (3D support) & $a_{mj}<0.25$ \\
relocate (baselines)$^\dagger$ & $a_{mj}<0.25$ $\wedge$ $\delta_{mj}>0.15$\,m \\
relocate (Tab.~\ref{tab:rule})$^\ast$ & $a_{mj}<0.25$ $\wedge$ $\delta_{mj}>\max(d,k\,e_j)$ \\
\bottomrule
\end{tabular}
\end{center}
Every relocation also requires a match. $e_j$ is the instance's largest extent (5th--95th percentile). $^\dagger$Learned everywhere, and the hybrid when its identity model matches a mask. $^\ast$The six tuned settings; the support-only reference row has no offset test. A revision gives the departed instance the arrival's geometry and belief; the arrival's mask of that frame does not confirm it again. A new instance starts at $\beta_0$ and a relocated one at $\beta_0+\kappa_c$ (its own mask), unless it is taken over in the same frame.
States: a new instance is \emph{static}, a relocated one \emph{moving}, an instance that has departed \emph{missing}, and a missing instance that is matched again without being relocated \emph{moved}. The states serve as cues and select candidates. A relocated or revised instance starts a new departure window when it leaves again, so an object that moves several times is handled move by move.

\section{Learned components}
\label{sec:supp_learn}
The likelihood is a small neural network. The two revision scorers are histogram gradient-boosted trees (300 iterations). All are trained on logs of the system running on the 120 training sequences with both GT and CropFormer masks. The logs were recorded with the system's previous models and 3\,cm map voxels, and nothing was retrained for the 2\,cm voxels of the final system.
\paragraph{Likelihood network.} \emph{Cues} (44 per candidate pair). Identity (25): 3D overlap as a share of the mask and of the instance, DINOv2 similarity and whether it is available, centroid distance, log sizes of mask and instance and their log ratio, instance state (four flags), miss count, time since the instance last received a mask, its age, its number of past relocations and revisions, warped 2D IoU, whether it has the best overlap and the best similarity among the candidates, its margins to the others, number of overlapping candidates, background share of the mask, whether any of its voxels are currently seen through, and a size flag that is constant here. Motion (19): 3D overlap as a share of the mask, median offset, an ambiguity flag (overlap below a quarter or offset above 10\,cm), translation, rotation and fitness of two ICP alignments (from zero and from the centroid offset, computed only for ambiguous pairs), log extent, log size ratio, presence belief, state (three flags), miss count, time since the last mask, seen-through share of the instance, and number of past relocations and revisions.
\emph{Labels}: the object of a mask is the one that covers most of its lifted pixels with a ground-truth id. The object of an instance is the one with the most pixels over the masks fused into it so far, where each mask counts in full for its own object. A pair is ``same object'' if the two agree and this object holds at least half of these pixels. All other pairs are labelled $H_\mathrm{d}$, including those of a mask without any ground-truth id. Motion is measured between the last mask of the instance and the current one, so a drift that stays below 5\,cm and 15$^\circ$ from one mask to the next is labelled $H_\mathrm{h}$. The revision classifiers use the same majority objects, without the condition on the share.
\emph{Features}: DINOv2 is the ViT-L/14 model. Its input is the bounding box of the mask with a 10\% margin, background included, resized to 224$\times$224, and the feature is the normalised class token. CLIP is the ViT-H/14 model trained on LAION-2B. For CropFormer masks we keep the CLIP features of OnlineAnySeg's pipeline, the mean over crops at three scales, each padded to a square. For GT masks, the crop is that of DINOv2 with CLIP's own preprocessing. All methods of our framework use the same features.
\emph{Appearance tokens}: the mask's DINOv2 and CLIP features, up to 12 descriptors sampled evenly from the object's exemplar memory (described with the revision features below), and the object's mean descriptors. All are projected by PCA fitted on masks of the training sequences (DINOv2 1024$\to$256 dimensions, 80.5\% of the variance, and CLIP 1024$\to$128, 82.1\%).
\emph{Architecture} (1.7\,M parameters): the mask feature attends over the exemplars (dot-product attention). An MLP maps the attended descriptor, cosine statistics (top three, mean, to the mean descriptor, CLIP) and the tokens, and its output is fused with an MLP of the standardised cues. The pairs of one mask then pass two transformer layers (width 256, 4 heads) and a three-way head.
\emph{Training}: 0.68\,M pairs in 175\,k mask groups (66\%\,/\,32\%\,/\,2.3\% different / same here / same moved). Groups that contain a moved pair are kept, and the others are subsampled to 20\% with weight 5, which gives weighted frequencies of 0.666 / 0.329 / 0.0049. The $\pi$ of Eq.~\eqref{eq:posterior} ($0.662/0.332/0.0057$) are instead the frequencies of the earlier logs (3.24\,M pairs, not subsampled) from which the gradient-boosted likelihood was trained. The difference shifts $S_{mj}$ by 0.02. The loss is weighted cross-entropy, optimised with AdamW ($3{\cdot}10^{-4}$, one-cycle) for 10 epochs with 384 groups per batch. We keep the epoch with the lowest log-loss on the ADT development logs and average three seeds.
\emph{Development} (the same ADT development logs, 277\,k pairs): the average of the three networks has a log-loss of 0.144 (0.148--0.152 for each), against 0.200 for the gradient-boosted trees on the 44 cues alone. Identity AP is 0.977 vs.\ 0.959, and AP of ``moved'' among ambiguous same-object pairs 0.966 vs.\ 0.922.
\emph{Reading Eq.~\eqref{eq:posterior}}: the network also sees the presence belief, the state and the departure evidence among its cues. Eq.~\eqref{eq:posterior} is therefore a prior correction of a discriminative score rather than an exact posterior: it divides out the training frequencies and puts the map's belief in their place. The alternative that keeps the training prior is the ``training prior'' row of Tab.~\ref{tab:ablation}. With CropFormer masks it keeps more identities but loses 0.031 / 0.066 AP50 on ADT / ScanNet++.
\emph{Calibration} (the same logs, labels ``same object'' or not). As a probability of ``same object'', the network's output is well calibrated (NLL 0.137, Brier 0.042, ECE 0.006). The prior-corrected score of Eq.~\eqref{eq:posterior} is not (0.532, 0.103, 0.102, computed on $\sigma(S_{mj})$) and serves only as a decision score. As a diagnostic without the one-to-one matching and fragments of the map, we take for each mask the best candidate with $\sigma(S_{mj})>0.5$, or else a new instance. The correction then cuts missed matches from 1.4\% to 0.4\% of the masks and raises wrong matches from 3.2\% to 5.9\%. This agrees with its effect in the map with CropFormer masks, where it adds AP50 and costs identities (Tab.~\ref{tab:ablation}). A network retrained without the belief cues (presence belief, missing state, miss count, seen-through share, while the flag for seen-through voxels stays) is as accurate and as well calibrated (NLL 0.137, ECE 0.007, mask-level accuracy 95.4\% for both). The network thus does not need these cues, as the map's belief also enters through the prior of Eq.~\eqref{eq:posterior}.
\paragraph{A fixed prior.} To see what updating the presence belief adds over a constant, we froze every object's belief at $\beta_0$, without confirmation or departure updates (the ``-- presence belief'' row of Tab.~\ref{tab:ablation} uses $\beta_0=3$). The belief is frozen everywhere it is read (prior, network input, revision cues), while departures still mark objects missing. We swept $\beta_0\in\{-1,0,1,2,3,4,6\}$ on the development splits and chose $\beta_0=0$ by a rule set before testing: the highest sum of ADT AP50, R$_\text{mv}$, R$_\text{id}$ and ScanNet++ AP50 over both mask sources (3.936, against 3.883 for IDEM and 3.539 for $\beta_0=-1$). On ADT development data it reaches AP50 0.699 / 0.263 (GT / CropFormer masks; IDEM 0.692 / 0.297), R$_\text{mv}$ 0.766 / 0.545 (0.738 / 0.579) and R$_\text{id}$ 0.467 / 0.247 (0.413 / 0.220).
On the test sets (ADT AP50 / R$_\text{mv}$ / R$_\text{id}$ and ScanNet++ AP50, $^*$significant difference from IDEM), it reaches 0.711$^*$ / 0.652$^*$ / 0.322 and 0.709$^*$ with GT masks, against 0.707 / 0.683 / 0.291 and 0.675 for IDEM. With CropFormer masks it reaches 0.249$^*$ / 0.503 / 0.211 and 0.287$^*$, against 0.270 / 0.527 / 0.192 and 0.302. On both test sets, the tuned fixed prior thus has a higher AP50 with GT masks and a lower one with CropFormer masks. On ADT it also finds fewer moved objects with GT masks, and R$_\text{id}$ does not differ significantly. Our first sweep stopped at $\beta_0=1$, which it chose and which we also tested (0.710$^*$ / 0.661 / 0.316 and 0.709$^*$, 0.252$^*$ / 0.514 / 0.192 and 0.286$^*$). We then added 0 and $-1$ with the same rule.
\paragraph{Likelihood network components} (Tab.~\ref{tab:comp}). Variants that change the network are retrained as three networks on the same data. Removing the appearance tokens costs most: 0.052 / 0.050 R$_\text{id}$ on ADT (GT / CropFormer masks), 0.030 AP50 on ADT with CropFormer masks and 0.035 / 0.028 AP50 on ScanNet++, all significant. The network on the scalar cues alone matches the gradient-boosted trees on the same cues in ADT AP50 (0.704 / 0.240 vs.\ 0.703 / 0.241) but keeps fewer identities (0.238 / 0.142 vs.\ 0.291 / 0.169, both significant). Exemplar memory and candidate attention each matter little on their own. Their only significant losses are 0.017 AP50 on ScanNet++ with CropFormer masks (without exemplars) and 0.002 AP50 on ADT with GT masks (without attention). Removing the ICP cues changes no AP50, R$_\text{mv}$ or R$_\text{id}$ entry by more than 0.011. Two networks of the same architecture, one trained for identity and one for motion, match IDEM's ADT AP50 to three decimals and improve static AP50 with GT masks (0.687 vs.\ 0.675), but keep fewer identities with GT masks (0.249 vs.\ 0.291).
\emph{Decisions.} Two rows keep the network and change how it is used. Scoring fragments with the earlier gradient-boosted identity model costs 0.027 AP50 and 0.034 R$_\text{id}$ on ADT with CropFormer masks. Splitting ``same object'' into ``here'' and ``moved'' by the presence belief instead of the training frequencies raises the static relocations to 9.3 / 6.3 per scene and lowers R$_\text{mv}$ with GT masks (0.659 vs.\ 0.683).
\emph{Belief cues and prior.} With the presence prior, removing the belief cues from the network's inputs changes no AP50, R$_\text{mv}$ or R$_\text{id}$ entry by more than 0.015, none significantly. The choice of prior matters more. With CropFormer masks, the training prior of ``same object'' loses 0.031 / 0.066 AP50 on ADT / ScanNet++ with the belief cues and 0.031 / 0.073 without them. It keeps more identities in both cases (0.224 vs.\ 0.192 and 0.226 vs.\ 0.178, both significant).
\emph{Variance.} We also run each of the three networks of IDEM's ensemble alone (the first is the ``one network'' row). With GT masks they reach ADT AP50 0.707--0.708, R$_\text{mv}$ 0.665--0.689 and R$_\text{id}$ 0.259--0.276, and ScanNet++ AP50 0.677--0.690 (0.7--2.1 relocations). With CropFormer masks the ranges are 0.265--0.267, 0.508--0.536, 0.174--0.213 and 0.274--0.304 (0.5--2.8 relocations). ADT AP50 thus hardly depends on the network, while identity and static AP50 with CropFormer masks do. With GT masks the ensemble keeps more identities than every single network (0.291). With CropFormer masks one network alone keeps more (0.213 vs.\ 0.192, not significant).
\begin{table*}[h]
  \centering\footnotesize
  \caption{\textbf{Likelihood network and prior} (60 ADT test sequences, 19 static ScanNet++ test scenes). $^*$Significant difference from IDEM (paired bootstrap over sequences, 95\%).}
  \label{tab:comp}
  \setlength{\tabcolsep}{4pt}
  \begin{tabular}{lcccccccccc}
    \toprule
    & \multicolumn{3}{c}{ADT, GT masks} & \multicolumn{3}{c}{ADT, CropFormer masks} & \multicolumn{2}{c}{ScanNet++ AP50} & \multicolumn{2}{c}{relocations / scene} \\
    \cmidrule(lr){2-4}\cmidrule(lr){5-7}\cmidrule(lr){8-9}\cmidrule(lr){10-11}
    & AP50 & R$_\text{mv}$ & R$_\text{id}$ & AP50 & R$_\text{mv}$ & R$_\text{id}$ & GT & CF & GT & CF \\
    \midrule
    \rowcolor{idemrow}\textbf{IDEM (ours)} & 0.707 & 0.683 & 0.291 & 0.270 & 0.527 & 0.192 & 0.675 & 0.302 & 1.2 & 1.1 \\
    \midrule
    one network instead of three & 0.707 & 0.665 & 0.268 & 0.265 & 0.523 & 0.180 & 0.690$^*$ & 0.304 & 2.1 & 2.8 \\
    without exemplar memory & 0.707 & 0.680 & 0.282 & 0.266 & 0.533 & 0.188 & 0.672 & 0.285$^*$ & 0.6 & 0.6 \\
    without candidate attention & 0.705$^*$ & 0.674 & 0.274 & 0.265 & 0.525 & 0.176 & 0.689$^*$ & 0.296 & 0.5 & 1.3 \\
    scalar cues only (no appearance tokens) & 0.704$^*$ & 0.672 & 0.238$^*$ & 0.240$^*$ & 0.484$^*$ & 0.142$^*$ & 0.640$^*$ & 0.274$^*$ & 1.2 & 3.4 \\
    without the six ICP cues & 0.706 & 0.672 & 0.280 & 0.264$^*$ & 0.531 & 0.192 & 0.672 & 0.293 & 0.3 & 0.2 \\
    two networks: identity, motion & 0.707 & 0.670 & 0.249$^*$ & 0.270 & 0.523 & 0.176 & 0.687$^*$ & 0.303 & 0.5 & 0.4 \\
    fragments by the earlier identity model & 0.707 & 0.687 & 0.293 & 0.243$^*$ & 0.536 & 0.159$^*$ & 0.673 & 0.298 & 1.1 & 1.2 \\
    belief as prior of motion as well & 0.704$^*$ & 0.659$^*$ & 0.272 & 0.271 & 0.508 & 0.190 & 0.674 & 0.304 & 9.3 & 6.3 \\
    \midrule
    \multicolumn{11}{l}{\emph{belief cues among the inputs $\times$ prior of ``same object''}} \\
    cues, presence belief (IDEM) & 0.707 & 0.683 & 0.291 & 0.270 & 0.527 & 0.192 & 0.675 & 0.302 & 1.2 & 1.1 \\
    cues, training prior & 0.708 & 0.667 & 0.326 & 0.239$^*$ & 0.538 & 0.224$^*$ & 0.691 & 0.236$^*$ & 1.1 & 1.0 \\
    no cues, presence belief & 0.708 & 0.687 & 0.287 & 0.270 & 0.518 & 0.178 & 0.671 & 0.304 & 0.6 & 0.9 \\
    no cues, training prior & 0.710$^*$ & 0.670 & 0.318 & 0.239$^*$ & 0.538 & 0.226 & 0.709$^*$ & 0.231$^*$ & 0.9 & 0.8 \\
    \bottomrule
  \end{tabular}
\end{table*}
\paragraph{Identity revision, departure-opened pairs} (32 features). \emph{Base} (19): DINOv2 similarity, margin to the best other candidate, rank, number of candidates, extent ratio, voxel-count ratio, time since the candidate was created, time since the departed object last received a mask, the difference between these two moments, distance between the two places, CLIP similarity and its availability, candidate state (moving / moved), observation counts of both, presence belief of the candidate, and number of past relocations and revisions and extent of the departed object. \emph{Exemplar memories} (6): maximum, mean of the top three, mean best match in both directions, mean and minimum of the pairwise similarities. Each object stores one DINOv2 descriptor per mask it receives, and whenever 24 are reached every second one is dropped, which keeps the set spread over time. \emph{Shape} (3): log-ratios of the three principal standard deviations of the two submaps. \emph{Arrival evidence} (4): how much of the candidate's space was seen through and how much was seen occupied (maximum over the depth maps), and in how many depth maps it was at least half seen through and in how many it was in view. We use one depth map every 10 frames over the last 1500 frames, up to 10 frames before the candidate was first segmented.
The training logs hold 0.80\,M pairs, 3\% of them positive. They follow the final re-scoring schedule (Sec.~\ref{sec:supp_algo}, \emph{Clocks}), but revisions were accepted by an earlier appearance rule while logging. Development AP is 0.491 with the base features, 0.509 with arrival evidence added, 0.514 with arrival evidence and exemplars, 0.525 with arrival evidence and shape, and 0.525 with all.
\paragraph{Identity revision, arrival-opened pairs} (38 features). The features above are extended by six on the old object: how much of its place was seen through and how much was confirmed since the arrival, the number of depth maps this rests on (at most the last 12), its miss count, its presence belief and whether it is \emph{static}. Pairs are opened as in Sec.~\ref{sec:supp_algo}, step 6. The training logs hold 0.16\,M pairs, 14\% of them positive. Development AP is 0.877, and 0.881 without the six added features, so these do not help on this measure.
We also tried to open pairs without the 30\% seen-through gate and up to 600 instead of 300 frames after the arrival. This opens 1.3\,M training pairs, and the classifier is weaker (AP 0.716). At the same threshold of 0.7, R$_\text{id}$ on ADT development data goes from 0.300 / 0.140 (GT / CropFormer masks) to 0.247 / 0.147, and the revisions per static ScanNet++ development scene from 12.9 / 46.6 to 17.5 / 79.8 (all measured with the earlier version marked $^\S$ below). We therefore keep the gate.
\paragraph{$^\S$One or two revision classifiers.} We compared the two classifiers with a single one for both kinds of pairs, trained on the 32 shared features and a flag for the trigger. Development AP is about the same (0.523 / 0.881 on departure- / arrival-opened pairs, against 0.525 / 0.881 for two classifiers on the 32 features). So is R$_\text{id}$ on the 60 ADT test sequences (0.217 / 0.112 vs.\ 0.218 / 0.116 with GT / CropFormer masks). On the synthetic benchmark the single classifier keeps fewer identities (0.115 vs.\ 0.194 with GT masks, significant, and 0.061 vs.\ 0.082 with CropFormer masks, not significant). With SLAM poses the difference is not significant (0.120 vs.\ 0.162 and 0.076 vs.\ 0.091). ScanNet++ AP50 is lower by 0.007 with both mask sources, both significant. We ran this comparison on the test sets after the two-classifier design had been fixed on the development split (\emph{Identity revision variants} below), and it did not change the design.
\paragraph{Frozen thresholds.} Association accepts pairs with $S_{mj}>0$, i.e.\ $\sigma(S_{mj})>0.5$, with $\rho=0.5$ and a fragment prior of 0.2. The presence belief uses $\beta_0=3$, $\kappa_c=0.5$ and $\kappa_d=1.5$ and is clipped to $[-6,6]$, so four departure events bring even a long-confirmed object back to even odds. A departure needs 75\% of the visible voxels seen through, and five departures mark an object missing. Ownership decays with $\lambda=0.5$. Relocation needs $r_{mj}\ge0.5$ and ambiguous geometry. Revision accepts pairs above 0.3 (departure-opened) and 0.7 (arrival-opened), re-scores them on mask frames with $t$ a multiple of 30, and keeps departures open for 600 and arrivals for 300 frames.
On the development splits we varied $\rho$, the parameters of the presence belief, the departure rule, $\lambda$, the thresholds of relocation and revision, and the revision windows. Most of this was done with earlier versions of the system and 3\,cm voxels, and the values were not retuned for the final one (see \emph{Sensitivity} below). The fragment prior and most of the other constants of Sec.~\ref{sec:supp_algo} were set by hand.

\paragraph{What the departure classifier uses} (ADT development logs, AP 0.525). Permuting one group of features lowers AP by 0.44 for the base features (appearance, size, timing, state), 0.12 for the exemplar memories, 0.10 for the arrival evidence and 0.06 for the shape. The drops are smaller when the classifier is retrained without the group: 0.10, less than 0.001, 0.02 and 0.01. The base features thus matter most, and the exemplar memories add nothing that the other features cannot replace on this measure.

\section{Additional results}
\label{sec:supp_more}
All results use 2\,cm map voxels unless stated otherwise.

\paragraph{All methods.} Tabs.~\ref{tab:main_full} and~\ref{tab:other_full} give AP50$_\text{mv}$ and ghost metrics for all methods, including the internal baselines. Fig.~\ref{fig:reloc} counts relocations on the static ScanNet++ test scenes. The 312 ScanNet200 scenes are static too. There, IDEM relocates objects 0.41 / 0.25 times per scene (GT / CropFormer masks), the hybrid 28 / 54 times and learned everywhere 63 / 138 times.
\paragraph{Learned everywhere with static training data.} The identity model of learned everywhere is trained without static scenes. To see whether its errors on them come from this, we give it the identity model of the hybrid, which is also trained on 12 static synthetic sequences and 19 ScanNet++ scenes. It still relocates objects 666 / 1188 times per static ScanNet++ test scene (GT / CropFormer masks) instead of 772 / 1444. Its AP50 there is 0.354 / 0.161 instead of 0.327 / 0.204, and only the drop with CropFormer masks is significant. On ADT, AP50 falls significantly with CropFormer masks (0.208 instead of 0.225). R$_\text{mv}$ (0.596 / 0.495) and R$_\text{id}$ (0.132 / 0.079) do not change significantly. The static data thus removes only 14\% / 18\% of the relocations.
\emph{DualMap on a common domain.} DualMap maps only the objects that its own detector finds, and AP50 is computed on the voxels a method reconstructs. We therefore also restrict both final maps to the voxels that the other map reconstructs as well (one voxel of tolerance). DualMap keeps 96--100\% of its map and IDEM 15--56\% of its own. With CropFormer masks, IDEM's AP50 is then 0.367 vs.\ 0.265 on ADT, 0.591 vs.\ 0.544 on the synthetic benchmark, 0.407 vs.\ 0.354 on ScanNet++ and 0.286 vs.\ 0.290 on HOI4D, significant except on HOI4D (paired bootstrap). Its R$_\text{mv}$ is 0.473 vs.\ 0.233 on ADT and 0.655 vs.\ 0.409 on the synthetic benchmark (both significant), and 0.653 vs.\ 0.673 on HOI4D (not significant). With GT masks IDEM's AP50 is higher by 0.37--0.53 and its R$_\text{mv}$ by 0.36 on ADT and 0.30 on the synthetic benchmark, but on HOI4D it finds significantly fewer moved objects (0.429 vs.\ 0.673).
\emph{DualMap's identities.} We read DualMap's object ids from snapshots taken every three processed frames. A moved object keeps its identity if the instance that matches it at the end (IoU $\ge$0.5) also held it in the last snapshot before the move. This holds for 4\% of the moved ADT objects (19 of 470) and for none on the synthetic and HOI4D benchmarks. Two sequences (one ADT, one ScanNet++) are missing because DualMap ends in an error on frames without detections.
\paragraph{Motion verification} (Tab.~\ref{tab:verif}, and Tab.~\ref{tab:ablation}). An alternative to IDEM's decomposition keeps the identity model and verifies motion before executing a relocation. A relocation is then allowed only if the object shows departure evidence (at least one departure event since it was last confirmed or received a mask, or state \emph{missing}, \emph{moving} or \emph{moved}), and never while at least half of its visible voxels are confirmed at the old place in the current frame. Pairs whose centroids lie within 15\,cm are not checked. An object that was relocated once stays in state \emph{moving}, so the first condition no longer stops its later relocations. A vetoed relocation is handled in one of three ways. Either the pair is dropped, so that the mask goes to another candidate or starts a new instance, or the identity is kept and the mask is fused into the object where it is mapped, or the identity is kept and the geometry is not updated.
On learned everywhere, every variant still relocates 150--688 times per static ScanNet++ scene and keeps fewer identities than IDEM. On the three-hypothesis likelihood alone (training prior, no identity revision), dropping the pair lowers static AP50 from 0.682 / 0.225 to 0.413 / 0.146 (GT / CropFormer masks), and keeping the identity avoids most or all of this loss. None of these variants reaches IDEM throughout. With CropFormer masks their AP50 on ADT and ScanNet++ is significantly lower, and with GT masks they keep fewer identities on ADT. On the synthetic benchmark with GT masks, two of them have a slightly but significantly higher AP50 than IDEM (0.867 and 0.866 vs.\ 0.854).
\begin{table*}[h]
  \centering\footnotesize
  \caption{\textbf{Motion verification}: AP50 / R$_\text{mv}$ / R$_\text{id}$ on ADT (60 sequences), ADT with SLAM poses (20) and the synthetic benchmark (30), and static ScanNet++ AP50 with relocations per scene in brackets. ``New instance'' (the pair is dropped), ``kept, fused'' and ``kept, no update'' say how a vetoed relocation is handled. $^\dagger$One identity model (seed 0). $^*$Significant difference from IDEM (paired bootstrap, 95\%).}
  \label{tab:verif}
  \setlength{\tabcolsep}{3pt}
  \begin{tabular}{lcccc}
    \toprule
    & ADT & ADT, SLAM poses & Synthetic & ScanNet++ \\
    \midrule
    \multicolumn{5}{l}{\emph{GT masks}} \\
    learned everywhere$^\dagger$ & 0.667$^*$ / 0.575$^*$ / 0.130$^*$ & 0.519$^*$ / 0.507$^*$ / 0.053$^*$ & 0.800$^*$ / 0.855$^*$ / 0.091$^*$ & 0.327$^*$ (772) \\
    \quad + verification, new instance$^\dagger$ & 0.638$^*$ / 0.631$^*$ / 0.149$^*$ & 0.503$^*$ / 0.583$^*$ / 0.047$^*$ & 0.797$^*$ / 0.827$^*$ / 0.073$^*$ & 0.346$^*$ (273) \\
    \quad + verification, kept, fused$^\dagger$ & 0.658$^*$ / 0.533$^*$ / 0.123$^*$ & 0.533$^*$ / 0.500$^*$ / 0.060$^*$ & 0.831$^*$ / 0.855$^*$ / 0.027$^*$ & 0.491$^*$ (150) \\
    \quad + verification, kept, no update$^\dagger$ & 0.667$^*$ / 0.587$^*$ / 0.140$^*$ & 0.538$^*$ / 0.562$^*$ / 0.060$^*$ & 0.826$^*$ / 0.864$^*$ / 0.045$^*$ & 0.438$^*$ (198) \\
    geometry-first hybrid$^\dagger$ & 0.685$^*$ / 0.616$^*$ / 0.094$^*$ & 0.567$^*$ / 0.535$^*$ / 0.033$^*$ & 0.837$^*$ / 0.873 / 0.018$^*$ & 0.470$^*$ (249) \\
    likelihood alone & 0.707 / 0.678 / 0.243$^*$ & 0.596 / 0.688 / 0.167 & 0.867$^*$ / 0.882 / 0.164 & 0.682 (1.4) \\
    \quad + verification, new instance & 0.670$^*$ / 0.687 / 0.203$^*$ & 0.532$^*$ / 0.667 / 0.147$^*$ & 0.809$^*$ / 0.873 / 0.100$^*$ & 0.413$^*$ (1.0) \\
    \quad + verification, kept, fused & 0.703 / 0.667 / 0.201$^*$ & 0.591 / 0.660 / 0.147$^*$ & 0.866$^*$ / 0.864$^*$ / 0.173 & 0.685 (0.9) \\
    \quad + verification, kept, no update & 0.701$^*$ / 0.680 / 0.213$^*$ & 0.584 / 0.701 / 0.127$^*$ & 0.854 / 0.882 / 0.164 & 0.617$^*$ (1.3) \\
    \rowcolor{idemrow}\textbf{IDEM (ours)} & 0.707 / 0.683 / 0.291 & 0.589 / 0.681 / 0.220 & 0.854 / 0.900 / 0.191 & 0.675 (1.2) \\
    \midrule
    \multicolumn{5}{l}{\emph{CropFormer masks}} \\
    learned everywhere$^\dagger$ & 0.225$^*$ / 0.462$^*$ / 0.082$^*$ & 0.208$^*$ / 0.493 / 0.073$^*$ & 0.413$^*$ / 0.745 / 0.045$^*$ & 0.204$^*$ (1444) \\
    \quad + verification, new instance$^\dagger$ & 0.190$^*$ / 0.525 / 0.103$^*$ & 0.164$^*$ / 0.521 / 0.073$^*$ & 0.359$^*$ / 0.718 / 0.073 & 0.143$^*$ (688) \\
    \quad + verification, kept, fused$^\dagger$ & 0.189$^*$ / 0.428$^*$ / 0.069$^*$ & 0.173$^*$ / 0.417$^*$ / 0.040$^*$ & 0.407$^*$ / 0.764 / 0.027$^*$ & 0.169$^*$ (395) \\
    \quad + verification, kept, no update$^\dagger$ & 0.228$^*$ / 0.492$^*$ / 0.119$^*$ & 0.224$^*$ / 0.493 / 0.087 & 0.429$^*$ / 0.782 / 0.027$^*$ & 0.258$^*$ (459) \\
    geometry-first hybrid$^\dagger$ & 0.244$^*$ / 0.471$^*$ / 0.071$^*$ & 0.232$^*$ / 0.472 / 0.047$^*$ & 0.435$^*$ / 0.745 / 0.000$^*$ & 0.193$^*$ (385) \\
    likelihood alone & 0.239$^*$ / 0.540 / 0.167 & 0.223$^*$ / 0.542 / 0.120 & 0.452 / 0.809 / 0.064 & 0.225$^*$ (1.5) \\
    \quad + verification, new instance & 0.233$^*$ / 0.536 / 0.142$^*$ & 0.186$^*$ / 0.569 / 0.093 & 0.400$^*$ / 0.755 / 0.073 & 0.146$^*$ (0.8) \\
    \quad + verification, kept, fused & 0.237$^*$ / 0.525 / 0.134$^*$ & 0.219$^*$ / 0.535 / 0.093$^*$ & 0.451 / 0.800 / 0.045$^*$ & 0.225$^*$ (0.7) \\
    \quad + verification, kept, no update & 0.258$^*$ / 0.527 / 0.155 & 0.227$^*$ / 0.583 / 0.093 & 0.440$^*$ / 0.773 / 0.027$^*$ & 0.274$^*$ (1.0) \\
    \rowcolor{idemrow}\textbf{IDEM (ours)} & 0.270 / 0.527 / 0.192 & 0.261 / 0.535 / 0.153 & 0.467 / 0.782 / 0.136 & 0.302 (1.1) \\
    \bottomrule
  \end{tabular}
\end{table*}
\paragraph{Same network, other motion decisions} (Tabs.~\ref{tab:motiondec} and~\ref{tab:ablation}, middle). To separate the motion decision from the network, we keep IDEM's likelihood network, presence prior and identity revision and replace only the decision whether a matched object has moved. We use a 3D-support rule (relocate whenever less than a quarter of the mask's voxels lie on the instance), this rule with motion verification (a vetoed relocation is fused in place), and a separately trained gradient-boosted motion model on 19 geometric and state cues. A fourth variant uses two networks, one for identity and one for motion.
\begin{table}[h]
  \centering\footnotesize
  \caption{\textbf{Same identity revision and prior, other motion decisions}: AP50 / R$_\text{mv}$ / R$_\text{id}$ on ADT with SLAM poses (20 sequences) and on the synthetic benchmark (30). ADT with ground-truth poses and ScanNet++ are in Tab.~\ref{tab:ablation}. $^*$Significant difference from IDEM (paired bootstrap, 95\%).}
  \label{tab:motiondec}
  \setlength{\tabcolsep}{3pt}
  \resizebox{\linewidth}{!}{%
  \begin{tabular}{lcc}
    \toprule
    & ADT, SLAM poses & Synthetic \\
    \midrule
    \multicolumn{3}{l}{\emph{GT masks}} \\
    3D-support rule & 0.568$^*$ / 0.694 / 0.227 & 0.843$^*$ / 0.900 / 0.173 \\
    \quad + verification & 0.570$^*$ / 0.632 / 0.233 & 0.853 / 0.882 / 0.136$^*$ \\
    separate motion model & 0.583$^*$ / 0.604$^*$ / 0.193 & 0.853 / 0.891 / 0.209 \\
    two networks & 0.591 / 0.681 / 0.167 & 0.853 / 0.891 / 0.200 \\
    \rowcolor{idemrow}\textbf{IDEM (ours)} & 0.589 / 0.681 / 0.220 & 0.854 / 0.900 / 0.191 \\
    \midrule
    \multicolumn{3}{l}{\emph{CropFormer masks}} \\
    3D-support rule & 0.245$^*$ / 0.465$^*$ / 0.120 & 0.454 / 0.745$^*$ / 0.082$^*$ \\
    \quad + verification & 0.242$^*$ / 0.472 / 0.087$^*$ & 0.464 / 0.745 / 0.055$^*$ \\
    separate motion model & 0.266 / 0.562 / 0.140 & 0.464 / 0.800 / 0.118 \\
    two networks & 0.257 / 0.549 / 0.113 & 0.471 / 0.755 / 0.109 \\
    \rowcolor{idemrow}\textbf{IDEM (ours)} & 0.261 / 0.535 / 0.153 & 0.467 / 0.782 / 0.136 \\
    \bottomrule
  \end{tabular}}
\end{table}
The choice matters most in static scenes, where the rule relocates 950 / 1591 times per ScanNet++ scene (GT / CropFormer masks) and lowers AP50 to 0.400 / 0.180, against 1.2 / 1.1 relocations and 0.675 / 0.302 for IDEM. On ADT with ground-truth poses, in contrast, the rule matches IDEM in AP50 and R$_\text{mv}$ (0.704 / 0.273 and 0.685 / 0.527, against 0.707 / 0.270 and 0.683 / 0.527) and keeps fewer identities with CropFormer masks. On these sequences, the motion decision thus matters little for AP50 and R$_\text{mv}$, but the static scenes depend on it.
The learned decisions are close to IDEM. The separate motion model recovers fewer moved ADT objects with GT masks (0.633 vs.\ 0.683, and 0.604 vs.\ 0.681 with SLAM poses, both significant) and relocates 3.4 / 41 times per static scene. The two networks relocate slightly less often than IDEM (0.5 / 0.4) but keep fewer identities on ADT with GT masks (0.249 vs.\ 0.291, significant). A single network with three hypotheses also needs no second model to train.
\paragraph{Tracker identities with a learned motion decision.} A video tracker could supply the identities and a learned model the motion. We test this by giving SAM\,2 tracking the separately trained motion model of Tab.~\ref{tab:ablation} (19 cues, gradient-boosted). Without this model, a track that reappears elsewhere (less than a quarter of the mask on its object and a median offset above 15\,cm) relocates the object. With it, the object is relocated only if the model says that it moved. Otherwise the mask keeps the track's identity and is fused at the object's mapped pose. Two of the 19 cues, the warped 2D IoU and the presence belief, do not exist in this system and are held constant.
In static ScanNet++ scenes, the model reduces the relocations by 35\% / 54\% (from 179 / 507 to 116 / 234 per scene, GT / CropFormer masks) and raises AP50 from 0.375 / 0.102 to 0.455$^*$ / 0.154$^*$ ($^*$significant change). On ADT, AP50 changes from 0.639 / 0.115 to 0.643 / 0.154$^*$, R$_\text{mv}$ from 0.551 / 0.421 to 0.531 / 0.382$^*$ and R$_\text{id}$ from 0.098 / 0.071 to 0.088 / 0.063. All of these values remain significantly below IDEM's (Tab.~\ref{tab:ablation}), so this combination does not reach IDEM.
\paragraph{A tuned relocation rule} (Tab.~\ref{tab:rule}). To see whether a stricter 3D-support rule would do as well as a learned motion decision, we keep IDEM's network, presence prior and identity revision. A matched object is relocated only if less than a quarter of the mask lies on it \emph{and} its median offset exceeds $\max(d, k\cdot e)$, with $e$ the object's largest extent (5th--95th percentile). We ran six settings of $d$ and $k$, plus the support-only reference, on the development splits. Two of the six were chosen before testing, the one with the highest ADT R$_\text{mv}$ (sum over GT and CropFormer masks) and the one with the fewest relocations in static scenes.
On the test sets, neither setting reaches IDEM on both sides. The first ($d{=}0.15$\,m) does not differ significantly from IDEM in R$_\text{mv}$ but relocates 492 / 879 times per static scene (GT / CropFormer masks), lowers static AP50 by 0.21 / 0.08 and keeps fewer identities with CropFormer masks. The second ($d{=}0.3$\,m, $k{=}2$) does not differ significantly from IDEM in static AP50, with 3.7 / 22 relocations, but loses 0.10 / 0.035 R$_\text{mv}$ on ADT, and 0.08 R$_\text{id}$ with GT masks.
\begin{table*}[t]
  \centering\small
  \caption{\textbf{Tuned relocation rule}: relocate iff 3D support $<$25\% and, except in the support-only row, offset $>\max(d, k\cdot e)$. ADT AP50 / R$_\text{mv}$ / R$_\text{id}$ and static ScanNet++ AP50 (relocations per scene). Top: development splits (20 ADT sequences, 12 ScanNet++ scenes), without significance tests. Bottom: the two settings chosen on them, on the test sets. $^*$Significant difference from IDEM.}
  \label{tab:rule}
  \setlength{\tabcolsep}{6pt}
    \begin{tabular}{lcccc}
    \toprule
    & \multicolumn{2}{c}{ADT: AP50 / R$_\text{mv}$ / R$_\text{id}$} & \multicolumn{2}{c}{ScanNet++ AP50 (relocations)} \\
    \cmidrule(lr){2-3}\cmidrule(lr){4-5}
    & GT & CropFormer & GT & CropFormer \\
    \midrule
    \multicolumn{5}{l}{\emph{development}} \\
    IDEM & 0.692 / 0.738 / 0.413 & 0.297 / 0.579 / 0.220 & 0.673 (0.6) & 0.270 (0.2) \\
    3D support only (no offset test) & 0.686 / 0.745 / 0.427 & 0.289 / 0.531 / 0.153 & 0.418 (852) & 0.161 (1518) \\
    $d{=}0.15$\,m & 0.683 / 0.676 / 0.347 & 0.291 / 0.593 / 0.180 & 0.484 (388) & 0.191 (697) \\
    $d{=}0.3$\,m & 0.673 / 0.579 / 0.300 & 0.285 / 0.490 / 0.153 & 0.506 (240) & 0.237 (405) \\
    $d{=}0.5$\,m & 0.668 / 0.559 / 0.280 & 0.275 / 0.483 / 0.160 & 0.543 (143) & 0.250 (247) \\
    $d{=}0.15$\,m, $k{=}1$ & 0.673 / 0.600 / 0.287 & 0.283 / 0.483 / 0.193 & 0.660 (13.7) & 0.266 (51) \\
    $d{=}0.3$\,m, $k{=}1$ & 0.667 / 0.531 / 0.273 & 0.285 / 0.469 / 0.200 & 0.658 (10.4) & 0.269 (38) \\
    $d{=}0.3$\,m, $k{=}2$ & 0.665 / 0.524 / 0.253 & 0.284 / 0.462 / 0.187 & 0.671 (2.2) & 0.263 (11.8) \\
    \midrule
    \multicolumn{5}{l}{\emph{test}} \\
    \rowcolor{idemrow}\textbf{IDEM (ours)} & 0.707 / 0.683 / 0.291 & 0.270 / 0.527 / 0.192 & 0.675 (1.2) & 0.302 (1.1) \\
    $d{=}0.15$\,m (highest R$_\text{mv}$ of the six) & 0.700$^*$ / 0.665 / 0.280 & 0.272 / 0.544 / 0.151$^*$ & 0.467$^*$ (492) & 0.222$^*$ (879) \\
    $d{=}0.3$\,m, $k{=}2$ (fewest relocations) & 0.688$^*$ / 0.581$^*$ / 0.213$^*$ & 0.262$^*$ / 0.492$^*$ / 0.167 & 0.675 (3.7) & 0.295 (22) \\
    \bottomrule
  \end{tabular}
\end{table*}
\paragraph{Without the frozen frames at the ends of ADT sequences} (Tab.~\ref{tab:trim}). Depth, pose and ground-truth masks are frozen at both ends of the ADT sequences while the images go on (Sec.~\ref{sec:supp_eval}). To see how much this matters, we drop these frames, except the last one of the frozen head and the first one of the frozen tail, and rebuild the IDEM and hybrid maps (ground-truth poses). The remaining frames keep their indices, so masks, depth buffer, re-scoring and snapshots fall on the same frames as before. Models, ground truth and evaluated objects are those of the main protocol.
The comparison does not change. Every difference that is significant in Tab.~\ref{tab:dom} remains significant, and R$_\text{mv}$ with CropFormer masks on the ground-truth surface remains not significant. With CropFormer masks, both methods have a higher AP50 and R$_\text{mv}$ without the frozen frames (IDEM 0.329 and 0.624 instead of 0.270 and 0.527).
We also test whether IDEM's lead over the hybrid itself changes (paired bootstrap over the sequences). Without the frozen frames, the lead is significantly larger in AP50 with GT masks (by 0.003) and in R$_\text{mv}$ with CropFormer masks (by 0.032), both on the own map. It is significantly smaller for one fixed instance on the ground-truth surface with GT masks (0.116 instead of 0.139). The other 13 leads do not change significantly.
The same holds while scanning (protocol of Tab.~\ref{tab:lat}, IoU $\ge$0.25, three hybrid seeds). We use the 282 objects that come to rest after the frozen head and at least 30\,s before the frozen tail. In the first snapshot at least 10\,s after an object comes to rest, IDEM gives 28.4\% / 22.3\% of them a pre-move instance (GT / CropFormer masks) and the hybrid 8.7\% / 8.0\%, against 24.5\% / 19.9\% and 8.9\% / 7.4\% with the frozen frames. The lead is significant in all four cases, and it is significantly larger without the frozen frames with GT masks. We did not repeat the SLAM-pose experiments without these frames.
\begin{table}[h]
  \centering\footnotesize
  \caption{\textbf{ADT test without the frozen frames} (maps rebuilt; IDEM / hybrid, mean over three hybrid seeds; compare Tab.~\ref{tab:dom}). $^*$Significant difference (paired bootstrap over the 60 sequences).}
  \label{tab:trim}
  \setlength{\tabcolsep}{4pt}
  \begin{tabular}{@{}llcc@{}}
    \toprule
    domain & metric & GT masks & CropFormer masks \\
    \midrule
    own map & AP50 & 0.719 / 0.694$^*$ & 0.329 / 0.296$^*$ \\
    & R$_\text{mv}$ & 0.691 / 0.603$^*$ & 0.624 / 0.548$^*$ \\
    & R$_\text{id}$ & 0.287 / 0.096$^*$ & 0.213 / 0.105$^*$ \\
    & one instance & 0.220 / 0.067$^*$ & 0.157 / 0.075$^*$ \\
    \midrule
    GT surface & AP50 & 0.184 / 0.174$^*$ & 0.064 / 0.051$^*$ \\
    & R$_\text{mv}$ & 0.495 / 0.452$^*$ & 0.378 / 0.350 \\
    & R$_\text{id}$ & 0.209 / 0.067$^*$ & 0.134 / 0.068$^*$ \\
    & one instance & 0.165 / 0.050$^*$ & 0.105 / 0.047$^*$ \\
    \bottomrule
  \end{tabular}
\end{table}
\paragraph{Scoring on the ground-truth domain} (Tab.~\ref{tab:gtdom}). AP50 on the predicted map scores each method on what it reconstructs, and the maps cover different shares of the observed ground-truth surface. With CropFormer masks on ADT, this share is 44\% for IDEM, 29\% for the hybrid, 18\% for learned everywhere, 34\% for SAM\,2 tracking, 67\% for Stream3D, 78\% for ESAM-E and 7\% for DualMap. On ScanNet++ it is 88\% for IDEM and 29--96\% for the others. We therefore also score every method on the same domain, all observed ground-truth surface voxels (Sec.~\ref{sec:supp_eval}). Absolute values are lower, because AP50 then counts every observed object of at least 8 ground-truth voxels, also those seen in only a few frames.
The comparison does not change. No method is significantly better than IDEM on any benchmark, and IDEM is significantly better than every other method of our framework on ADT, the synthetic benchmark and ScanNet++. It also recovers significantly more moved ADT objects than every other method, except the hybrid with CropFormer masks.
For identity on this surface, we compare IDEM with the mean of the three hybrid seeds (Tab.~\ref{tab:dom}). R$_\text{id}$ is 0.220 / 0.126 against 0.061 / 0.054, a difference of $+0.158$ [$+0.125$, $+0.194$] and $+0.072$ [$+0.039$, $+0.107$], and 0.094 / 0.050 for IDEM without revision. If the final instance must also be the one that last held the object before the move (\emph{One fixed instance} below), IDEM reaches 0.184 / 0.103 against 0.045 / 0.036, a difference of $+0.139$ [$+0.106$, $+0.173$] and $+0.066$ [$+0.038$, $+0.096$].
\begin{table}[h]
  \centering\footnotesize
  \caption{\textbf{Scores on the ground-truth domain} (final map). AP50 is the mean over sequences and counts every observed ground-truth object of at least 8 voxels. R$_\text{mv}$ is pooled over the moved objects. The hybrid is the mean of three seeds. $^\dagger$On the sequences it completes (Tab.~\ref{tab:main}). Its $^*$ compares with IDEM on those. Bold: best among methods that complete (nearly) all sequences. $^*$Significant difference from IDEM (paired bootstrap, 95\%).}
  \label{tab:gtdom}
  \setlength{\tabcolsep}{2.5pt}
  \resizebox{\linewidth}{!}{%
  \begin{tabular}{lcccccc}
    \toprule
    & \multicolumn{2}{c}{ADT} & Synthetic & HOI4D & ScanNet++ & ScanNet200 \\
    & AP50 & R$_\text{mv}$ & AP50 & AP50 & AP50 & AP50 \\
    \midrule
    \multicolumn{7}{l}{\emph{CropFormer masks}} \\
    OnlineAnySeg$^\dagger$ & 0.023$^*$ & 0.048$^*$ & 0.272$^*$ & \textbf{0.047} & 0.034 & 0.174$^*$ \\
    ESAM-E & 0.007$^*$ & 0.097$^*$ & 0.134$^*$ & 0.018$^*$ & 0.005$^*$ & 0.129$^*$ \\
    Stream3D & 0.028$^*$ & 0.073$^*$ & 0.259$^*$ & 0.036 & 0.012$^*$ & \textbf{0.216} \\
    SAM\,2 tracking & 0.020$^*$ & 0.257$^*$ & 0.222$^*$ & 0.028 & 0.010$^*$ & -- \\
    IGGT4D tracking & 0.014$^*$ & 0.181$^*$ & 0.186$^*$ & 0.030 & 0.004$^*$ & -- \\
    DualMap & 0.017$^*$ & 0.132$^*$ & 0.265$^*$ & 0.001$^*$ & 0.013$^*$ & -- \\
    learned everywhere & 0.026$^*$ & 0.259$^*$ & 0.203$^*$ & 0.015$^*$ & 0.007$^*$ & 0.105$^*$ \\
    geometry-first hybrid & 0.037$^*$ & 0.294 & 0.268$^*$ & 0.035 & 0.012$^*$ & 0.162$^*$ \\
    \rowcolor{idemrow}\textbf{IDEM (ours)} & \textbf{0.051} & \textbf{0.315} & \textbf{0.326} & 0.035 & \textbf{0.024} & 0.212 \\
    \midrule
    \multicolumn{7}{l}{\emph{ground-truth masks}} \\
    OnlineAnySeg$^\dagger$ & 0.144$^*$ & 0.138$^*$ & 0.645$^*$ & 0.128$^*$ & 0.196$^*$ & 0.335$^*$ \\
    Stream3D & 0.175 & 0.218$^*$ & 0.611$^*$ & 0.122$^*$ & 0.076$^*$ & 0.553$^*$ \\
    SAM\,2 tracking & 0.154$^*$ & 0.391$^*$ & 0.609$^*$ & \textbf{0.233} & 0.088$^*$ & -- \\
    IGGT4D tracking & 0.134$^*$ & 0.354$^*$ & 0.546$^*$ & 0.231 & 0.052$^*$ & -- \\
    learned everywhere & 0.159$^*$ & 0.391$^*$ & 0.586$^*$ & 0.193$^*$ & 0.035$^*$ & 0.501$^*$ \\
    geometry-first hybrid & 0.173$^*$ & 0.452$^*$ & 0.689$^*$ & 0.228 & 0.104$^*$ & 0.668$^*$ \\
    \rowcolor{idemrow}\textbf{IDEM (ours)} & \textbf{0.182} & \textbf{0.490} & \textbf{0.723} & 0.231 & \textbf{0.193} & \textbf{0.788} \\
    \bottomrule
  \end{tabular}}
\end{table}
\begin{table*}[h]
  \centering\small
  \caption{\textbf{Held-out ADT, all methods}: AP50 / AP50$_\text{mv}$ / ghost instances per moved object / ghost geometry (lower is better for the last two), on 60 sequences with ground-truth poses (478 moved objects) and the first 20 with SLAM poses. $^\dagger$On the 30 (GT masks) and 28 (CropFormer) of the 60 sequences it completes. On these, IDEM reaches AP50 / AP50$_\text{mv}$ 0.719 / 0.641 and 0.268 / 0.423. $^\ddagger$Own detector, one run, 59 of 60 sequences. Its map holds only detected objects, so AP50 is measured on a much smaller domain (Sec.~\ref{sec:supp_more}, ``DualMap on a common domain''). Tracker + re-ID: SAM\,2 tracking with the threshold re-identification of~\cite{pointrefine}, thresholds tuned on our development split. Internal baselines and IDEM use 2\,cm map voxels. The hybrid is the mean of three training seeds.}
  \label{tab:main_full}
  \setlength{\tabcolsep}{3pt}
  \resizebox{\textwidth}{!}{%
\begin{tabular}{lcccc}
    \toprule
    & \multicolumn{2}{c}{GT poses (60)} & \multicolumn{2}{c}{SLAM poses (20)} \\
    \cmidrule(lr){2-3}\cmidrule(lr){4-5}
    Method & GT masks & CropFormer masks & GT masks & CropFormer masks \\
    \midrule
    ESAM-E~\cite{esam} & -- & 0.015 / 0.059 / 0.07 / 0.73 & -- & 0.015 / 0.070 / 0.05 / 0.71 \\
    OnlineAnySeg$^\dagger$~\cite{onlineanyseg} & 0.267 / 0.170 / 0.12 / 0.19 & 0.040 / 0.049 / 0.05 / 0.19 & -- & -- \\
    Stream3D~\cite{stream3d} & 0.268 / 0.112 / 0.51 / 0.75 & 0.046 / 0.059 / 0.45 / 0.72 & 0.210 / 0.079 / 0.40 / 0.78 & 0.052 / 0.067 / 0.43 / 0.71 \\
    DualMap$^\ddagger$~\cite{dualmap} & \multicolumn{2}{c}{0.257 / 0.294 / 0.15 / 0.18} & \multicolumn{2}{c}{--} \\
    SAM\,2 tracking & 0.639 / 0.536 / 0.01 / 0.10 & 0.115 / 0.373 / 0.02 / 0.14 & 0.491 / 0.433 / 0.01 / 0.11 & 0.114 / 0.321 / 0.02 / 0.12 \\
    tracker + re-ID (\cite{pointrefine}) & 0.637 / 0.524 / 0.01 / 0.10 & 0.120 / 0.364 / 0.04 / 0.14 & 0.493 / 0.453 / 0.01 / 0.11 & 0.112 / 0.289 / 0.03 / 0.12 \\
    IGGT4D tracking (\cite{iggt4d}) & 0.589 / 0.474 / 0.01 / 0.11 & 0.101 / 0.369 / 0.02 / 0.14 & 0.443 / 0.461 / 0.02 / 0.13 & 0.085 / 0.287 / 0.02 / 0.12 \\
    \midrule
    static world & 0.534 / 0.263 / 1.69 / 0.58 & 0.137 / 0.173 / 1.83 / 0.55 & 0.407 / 0.229 / 1.48 / 0.61 & 0.104 / 0.152 / 1.54 / 0.52 \\
    rules & 0.647 / 0.505 / 0.02 / 0.12 & 0.151 / 0.349 / 0.06 / 0.19 & 0.516 / 0.435 / 0.03 / 0.14 & 0.137 / 0.314 / 0.07 / 0.16 \\
    learned everywhere & 0.667 / 0.574 / 0.03 / 0.08 & 0.225 / 0.412 / 0.03 / 0.09 & 0.519 / 0.406 / 0.00 / 0.08 & 0.208 / 0.469 / 0.02 / 0.09 \\
    geometry-first hybrid & 0.685 / 0.586 / 0.04 / 0.10 & 0.243 / 0.459 / 0.04 / 0.12 & 0.568 / 0.481 / 0.02 / 0.08 & 0.224 / 0.447 / 0.06 / 0.13 \\
    \rowcolor{idemrow}\textbf{IDEM (ours)} & 0.707 / 0.673 / 0.02 / 0.06 & 0.270 / 0.476 / 0.05 / 0.09 & 0.589 / 0.642 / 0.01 / 0.04 & 0.261 / 0.519 / 0.08 / 0.07 \\
    \bottomrule
  \end{tabular}}
\end{table*}
\begin{table*}[h]
  \centering\small
  \caption{\textbf{Other benchmarks, all methods}: AP50 / AP50$_\text{mv}$ on the synthetic benchmark (AP50 over all 30 sequences, 12 of them static) and on HOI4D, and AP50 on static ScanNet++, with relocations per scene in brackets for the methods run in our framework (every relocation is an error there). $^\dagger$OnlineAnySeg completes 22 of 30 synthetic and 11 of 19 ScanNet++ sequences. On these, IDEM reaches 0.874 / 0.873 (GT masks) and 0.470 / 0.720 (CropFormer) on the synthetic benchmark, and 0.713 and 0.273 on ScanNet++. $^\ddagger$Own detector, 18 of 19 ScanNet++ scenes, AP50 on its own, object-only map. Other notes as in Tab.~\ref{tab:main_full}.}
  \label{tab:other_full}
  \setlength{\tabcolsep}{3pt}
  \resizebox{\textwidth}{!}{%
\begin{tabular}{lcccccc}
    \toprule
    & \multicolumn{2}{c}{Synthetic} & \multicolumn{2}{c}{HOI4D} & \multicolumn{2}{c}{ScanNet++ (static)} \\
    \cmidrule(lr){2-3}\cmidrule(lr){4-5}\cmidrule(lr){6-7}
    Method & GT masks & CropFormer masks & GT masks & CropFormer masks & GT masks & CropFormer masks \\
    \midrule
    ESAM-E~\cite{esam} & -- & 0.155 / 0.379 & -- & 0.122 / 0.214 & -- & 0.101 \\
    OnlineAnySeg$^\dagger$~\cite{onlineanyseg} & 0.615 / 0.324 & 0.251 / 0.286 & 0.381 / 0.111 & 0.244 / 0.244 & 0.624 & 0.245 \\
    Stream3D~\cite{stream3d} & 0.610 / 0.497 & 0.271 / 0.436 & 0.472 / 0.245 & 0.228 / 0.327 & 0.419 & 0.203 \\
    DualMap$^\ddagger$~\cite{dualmap} & \multicolumn{2}{c}{0.536 / 0.439} & \multicolumn{2}{c}{0.289 / 0.646} & \multicolumn{2}{c}{0.350} \\
    SAM\,2 tracking & 0.771 / 0.785 & 0.344 / 0.653 & 0.762 / 0.408 & 0.249 / 0.458 & 0.375 (179) & 0.102 (507) \\
    IGGT4D tracking (\cite{iggt4d}) & 0.723 / 0.725 & 0.316 / 0.593 & 0.763 / 0.388 & 0.241 / 0.469 & 0.274 (375) & 0.095 (1023) \\
    tracker + re-ID (\cite{pointrefine}) & 0.773 / 0.768 & 0.338 / 0.643 & 0.762 / 0.306 & 0.253 / 0.385 & 0.372 (70.8) & 0.106 (323) \\
    \midrule
    static world & 0.711 / 0.473 & 0.329 / 0.437 & 0.770 / 0.286 & 0.232 / 0.229 & 0.326 (0.0) & 0.098 (0.0) \\
    rules & 0.781 / 0.782 & 0.352 / 0.592 & 0.758 / 0.327 & 0.259 / 0.458 & 0.473 (111) & 0.159 (204) \\
    learned everywhere & 0.800 / 0.847 & 0.413 / 0.727 & 0.735 / 0.388 & 0.227 / 0.580 & 0.327 (772) & 0.204 (1444) \\
    geometry-first hybrid & 0.838 / 0.861 & 0.427 / 0.730 & 0.753 / 0.361 & 0.275 / 0.569 & 0.466 (252) & 0.194 (394) \\
    \rowcolor{idemrow}\textbf{IDEM (ours)} & 0.854 / 0.897 & 0.467 / 0.773 & 0.763 / 0.429 & 0.290 / 0.625 & 0.675 (1.2) & 0.302 (1.1) \\
    \bottomrule
  \end{tabular}}
\end{table*}
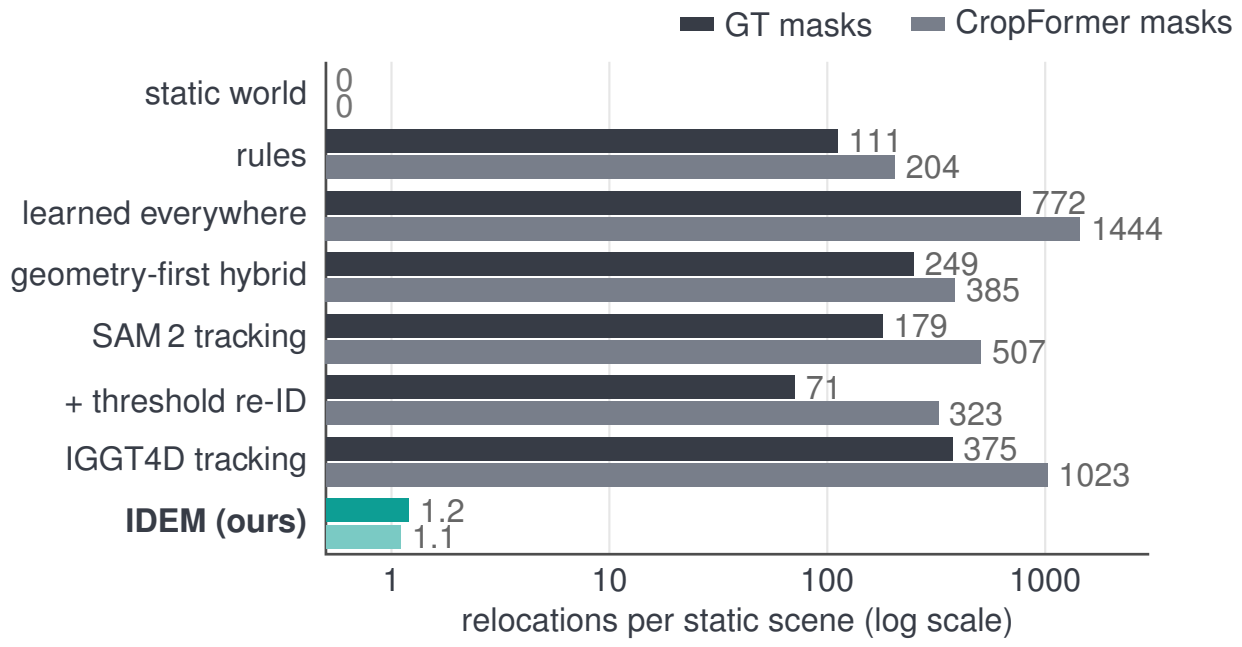
\begin{figure}[h]
  \centering
  \resizebox{\linewidth}{!}{\definecolor{tTeal}{RGB}{13,158,148}\definecolor{tInk}{RGB}{55,60,70}\definecolor{tGrey}{RGB}{120,126,138}\definecolor{tRed}{RGB}{214,38,41}
\begin{tikzpicture}[x=1cm,y=1cm,font=\fontfamily{phv}\fontsize{6}{7}\selectfont,lab/.style={text=tInk,inner sep=1pt}]
\draw[black!10,line width=0.4pt] (2.976,0) -- (2.976,-3.200); \node[lab,anchor=north] at (2.976,-3.250) {1};
\draw[black!10,line width=0.4pt] (4.392,0) -- (4.392,-3.200); \node[lab,anchor=north] at (4.392,-3.250) {10};
\draw[black!10,line width=0.4pt] (5.808,0) -- (5.808,-3.200); \node[lab,anchor=north] at (5.808,-3.250) {100};
\draw[black!10,line width=0.4pt] (7.224,0) -- (7.224,-3.200); \node[lab,anchor=north] at (7.224,-3.250) {1000};
\draw[black!70,line width=0.5pt] (2.550,0) -- (2.550,-3.200) -- (7.900,-3.200);
\node[lab,anchor=north] at (5.225,-3.500) {relocations per static scene (log scale)};
\node[lab,anchor=east] at (2.470,-0.200) {static world};
\node[lab,anchor=west,text=black!55] at (2.570,-0.115) {0};
\node[lab,anchor=west,text=black!55] at (2.570,-0.285) {0};
\node[lab,anchor=east] at (2.470,-0.600) {rules};
\fill[tInk] (2.550,-0.590) rectangle (5.873,-0.440);
\node[lab,anchor=west,text=black!60] at (5.903,-0.515) {111};
\fill[tGrey] (2.550,-0.760) rectangle (6.247,-0.610);
\node[lab,anchor=west,text=black!60] at (6.277,-0.685) {204};
\node[lab,anchor=east] at (2.470,-1.000) {learned everywhere};
\fill[tInk] (2.550,-0.990) rectangle (7.066,-0.840);
\node[lab,anchor=west,text=black!60] at (7.096,-0.915) {772};
\fill[tGrey] (2.550,-1.160) rectangle (7.450,-1.010);
\node[lab,anchor=west,text=black!60] at (7.480,-1.085) {1444};
\node[lab,anchor=east] at (2.470,-1.400) {geometry-first hybrid};
\fill[tInk] (2.550,-1.390) rectangle (6.370,-1.240);
\node[lab,anchor=west,text=black!60] at (6.400,-1.315) {249};
\fill[tGrey] (2.550,-1.560) rectangle (6.638,-1.410);
\node[lab,anchor=west,text=black!60] at (6.668,-1.485) {385};
\node[lab,anchor=east] at (2.470,-1.800) {SAM\,2 tracking};
\fill[tInk] (2.550,-1.790) rectangle (6.167,-1.640);
\node[lab,anchor=west,text=black!60] at (6.197,-1.715) {179};
\fill[tGrey] (2.550,-1.960) rectangle (6.807,-1.810);
\node[lab,anchor=west,text=black!60] at (6.837,-1.885) {507};
\node[lab,anchor=east] at (2.470,-2.200) {\quad + threshold re-ID};
\fill[tInk] (2.550,-2.190) rectangle (5.596,-2.040);
\node[lab,anchor=west,text=black!60] at (5.626,-2.115) {71};
\fill[tGrey] (2.550,-2.360) rectangle (6.528,-2.210);
\node[lab,anchor=west,text=black!60] at (6.558,-2.285) {323};
\node[lab,anchor=east] at (2.470,-2.600) {IGGT4D tracking};
\fill[tInk] (2.550,-2.590) rectangle (6.621,-2.440);
\node[lab,anchor=west,text=black!60] at (6.651,-2.515) {375};
\fill[tGrey] (2.550,-2.760) rectangle (7.238,-2.610);
\node[lab,anchor=west,text=black!60] at (7.268,-2.685) {1023};
\node[lab,anchor=east] at (2.470,-3.000) {\textbf{IDEM (ours)}};
\fill[tTeal] (2.550,-2.990) rectangle (3.088,-2.840);
\node[lab,anchor=west,text=black!60] at (3.118,-2.915) {1.2};
\fill[tTeal!55] (2.550,-3.160) rectangle (3.035,-3.010);
\node[lab,anchor=west,text=black!60] at (3.065,-3.085) {1.1};
\fill[tInk] (4.850,0.20) rectangle ++(0.22,0.09); \node[lab,anchor=west] at (5.100,0.245) {GT masks};
\fill[tGrey] (6.350,0.20) rectangle ++(0.22,0.09); \node[lab,anchor=west] at (6.600,0.245) {CropFormer masks};
\end{tikzpicture}}
  \caption{\textbf{Identity is not motion.} Relocations per static ScanNet++ test scene (19 scenes; every relocation is wrong). The hybrid is shown for seed 0 of its identity model, as in Tab.~\ref{tab:ablation} (mean of three seeds: 252 / 394).}
  \label{fig:reloc}
\end{figure}
\paragraph{Association errors by decision type} (Tab.~\ref{tab:errors}). We logged every decision of the rules and of learned everywhere that assigns a mask to an existing instance. The rules err most when they merge a further mask into an instance that is already matched in the same frame. This merge is wrong for 73\% of these masks with GT masks and for 51\% with CropFormer masks. With GT masks it is rare (0.7\% of the rules' decisions), and 81\% of the wrong merges put another object's mask into a table or the kitchen island. With CropFormer masks it makes up 35\% of the decisions, and 65\% of the wrong merges go into an instance of the apartment itself (walls, floor).
Learned association has a lower overall error rate with CropFormer masks (16.2\% vs.\ 27.9\%). With GT masks, the overall rates do not differ significantly (1.4\% vs.\ 1.2\%).
\begin{table}[h]
  \centering\small
  \caption{\textbf{Association errors by decision type} (60 ADT test sequences). A decision assigns a mask to an existing instance. It is wrong if the mask's majority ground-truth object differs from the instance's at that moment. Rules: the rules row of Tab.~\ref{tab:ablation}. Difference of the overall rates, learned everywhere $-$ rules (paired bootstrap over sequences, 95\%): $+0.19$ points $[-0.18, +0.55]$ with GT masks, $-11.7$ points $[-14.0, -9.4]$ with CropFormer masks.}
  \label{tab:errors}
  \resizebox{\linewidth}{!}{%
  \begin{tabular}{lrrrrrr}
    \toprule
    & \multicolumn{3}{c}{GT masks} & \multicolumn{3}{c}{CropFormer masks}\\\cmidrule(lr){2-4}\cmidrule(lr){5-7}
    decision & count & wrong & rate & count & wrong & rate \\
    \midrule
    \emph{rules}: first 3D-overlap match & 426{,}280 & 2{,}797 & 0.7\% & 193{,}806 & 31{,}004 & 16.0\% \\
    \quad merge of a further mask & 3{,}032 & 2{,}205 & 72.7\% & 112{,}469 & 57{,}726 & 51.3\% \\
    \quad short-term 2D warp & 3{,}311 & 133 & 4.0\% & 14{,}563 & 1{,}304 & 9.0\% \\
    \quad relocation & 3{,}395 & 313 & 9.2\% & 4{,}005 & 647 & 16.2\% \\
    \quad all decisions & 436{,}018 & 5{,}448 & 1.2\% & 324{,}843 & 90{,}681 & 27.9\% \\
    \midrule
    learned everywhere (all decisions) & 439{,}345 & 6{,}323 & 1.4\% & 323{,}859 & 52{,}501 & 16.2\% \\
    \bottomrule
  \end{tabular}}
\end{table}
\paragraph{$^\S$Ablation of the base system} (Tab.~\ref{tab:base}). We ablated the parts of an earlier version on the development splits, with a single run per variant. This base has gradient-boosted identity and motion models, keeps the old submap at a relocation when ICP aligns it well, and has no identity revision.
\begin{table*}[h]
  \centering\footnotesize
  \caption{\textbf{$^\S$Ablation of the base system} (development splits: 20 ADT and 15 HOI4D sequences, 12 ScanNet++ scenes). $^*$Significant difference from the base (paired bootstrap, 95\%).}
  \label{tab:base}
  \setlength{\tabcolsep}{5pt}
  \begin{tabular}{lcccccc}
    \toprule
    & \multicolumn{2}{c}{ADT: AP50 / R$_\text{mv}$} & \multicolumn{2}{c}{HOI4D: AP50} & \multicolumn{2}{c}{ScanNet++: AP50} \\
    \cmidrule(lr){2-3}\cmidrule(lr){4-5}\cmidrule(lr){6-7}
    & GT & CropFormer & GT & CropFormer & GT & CropFormer \\
    \midrule
    base & 0.614 / 0.552 & 0.199 / 0.366 & 0.751 & 0.342 & 0.659 & 0.233 \\
    \midrule
    ``same object'' executed as relocation & 0.614 / 0.531 & 0.164$^*$ / 0.338 & 0.755 & 0.319 & 0.405$^*$ & 0.104$^*$ \\
    no motion model & 0.610 / 0.476$^*$ & 0.195 / 0.352 & 0.763$^*$ & 0.342 & 0.637$^*$ & 0.222 \\
    no ownership revision & 0.632$^*$ / 0.545 & 0.193 / 0.441$^*$ & 0.726 & 0.315 & 0.628$^*$ & 0.214$^*$ \\
    no presence updates & 0.611 / 0.517 & 0.190$^*$ / 0.414$^*$ & 0.750 & 0.336 & 0.635$^*$ & 0.234 \\
    no fragment merging & 0.614 / 0.552 & 0.198 / 0.393$^*$ & 0.751 & 0.342 & 0.659 & 0.232 \\
    no exclusive output for small objects & 0.606$^*$ / 0.538 & 0.195$^*$ / 0.366 & 0.756 & 0.350 & 0.652$^*$ & 0.240 \\
    \midrule
    identity model: first version & 0.612 / 0.483$^*$ & 0.206$^*$ / 0.386 & 0.751 & 0.306$^*$ & 0.644 & 0.231 \\
    identity model: no static training data & 0.614 / 0.483 & 0.200 / 0.359 & 0.751 & 0.332 & 0.640$^*$ & 0.217 \\
    \bottomrule
  \end{tabular}
\end{table*}
In the second row, a matched mask with little 3D support always relocates the object. This lowers static AP50 far more than any other change and raises the relocations from 4.8 / 37 to 264 / 636 per static scene (GT / CropFormer masks). Without a motion model, a matched mask relocates the object unless at least 5\% of the mask overlaps it. In that case it is fused in place, or corrects the pose by ICP if the object is small. The first version of the identity model was trained only on logs of the rules on the 66 synthetic rearrangement sequences, without ADT, static scenes or logs of the learned system itself. The other effects are small, and several differ in sign between the mask sources or benchmarks.

\paragraph{Identity across benchmarks} (Tab.~\ref{tab:rid}). IDEM keeps significantly more identities than the hybrid on every benchmark with moved objects, except on HOI4D with GT masks, where the difference is not significant (0.327 vs.\ 0.265 of 49 objects). It also keeps significantly more than every other method on ADT, with ground-truth and with SLAM poses, and on the synthetic benchmark with GT masks. With CropFormer masks, its lead is not significant over SAM\,2 and IGGT4D tracking on the synthetic benchmark and over learned everywhere on HOI4D. With GT masks, its only significant lead on HOI4D is over tracker + re-ID.
\emph{Tracker + re-ID} is our port of the re-identification rule of~\cite{pointrefine} on top of SAM\,2 tracking, not their full system. It buffers removed objects, skips ambiguous matches and links a pair after three consecutive agreements, checked every 10 frames. Tuned on our ADT development split, it requires a cosine similarity of at least 0.75 (CLIP) and 0.30 (DINOv2) and sets no limit on the difference in box volume. With the published thresholds (0.9, 0.95 and at most 0.1), it accepts no correct pair on that split and keeps 5.2\% / 4.6\% of identities on ADT test. IDEM keeps significantly more identities than the tuned rule in every column (paired bootstrap, 95\%; the stars in the table compare with the hybrid).
\begin{table}[h]
  \centering\small
  \caption{\textbf{Identity across moves}: R$_\text{id}$, the fraction of moved objects segmented at the end by a qualifying instance created before the move (test sets, GT / CropFormer masks). The hybrid is the mean of three seeds. $^*$Significant difference from the hybrid (paired bootstrap, 95\%).}
  \label{tab:rid}
  \setlength{\tabcolsep}{2.5pt}
  \resizebox{\linewidth}{!}{%
  \begin{tabular}{lcccc}
    \toprule
    & ADT & ADT, SLAM & Synthetic & HOI4D \\
    moved objects & 478 & 150 & 110 & 49 \\
    \midrule
    geometry-first hybrid & 0.098 / 0.079 & 0.038 / 0.044 & 0.018 / 0.003 & 0.265 / 0.238 \\
    learned everywhere & 0.130$^*$ / 0.082 & 0.053 / 0.073 & 0.091$^*$ / 0.045$^*$ & 0.306 / 0.286 \\
    SAM\,2 tracking & 0.098 / 0.071 & 0.027 / 0.047 & 0.100$^*$ / 0.091$^*$ & 0.224 / 0.204 \\
    IGGT4D tracking & 0.067$^*$ / 0.059 & 0.027 / 0.033 & 0.036 / 0.055$^*$ & 0.245 / 0.184 \\
    tracker + re-ID (\cite{pointrefine}) & 0.067$^*$ / 0.048$^*$ & 0.013 / 0.027 & 0.091$^*$ / 0.055$^*$ & 0.184 / 0.184 \\
    IDEM without revision & 0.144$^*$ / 0.090 & -- & -- & -- \\
    \rowcolor{idemrow}\textbf{IDEM (ours)} & \textbf{0.291}$^*$ / \textbf{0.192}$^*$ & \textbf{0.220}$^*$ / \textbf{0.153}$^*$ & \textbf{0.191}$^*$ / \textbf{0.136}$^*$ & \textbf{0.327} / \textbf{0.347}$^*$ \\
    \bottomrule
  \end{tabular}}
\end{table}
\paragraph{Identity when it is needed} (60 ADT test sequences, Tab.~\ref{tab:lat}). R$_\text{id}$ is measured at the end of the scan, after all revisions. To see what a robot would get while scanning, we evaluate every 10\,s snapshot \emph{as the map stood at that moment}. A moved object keeps its identity in a snapshot if its best instance there (IoU $\ge$0.25) was created before the move from a mask of the object. We take the 332 moved objects that come to rest at a new place at least 30\,s before the end ($>$0.3\,m from where they were, moving less than 3\,cm over the next 30 frames).
Already in the first snapshot after they come to rest, IDEM keeps about twice as many identities as the hybrid (17.2\% vs.\ 7.8\% with GT and 12.3\% vs.\ 6.3\% with CropFormer masks), and the gap widens as revisions arrive. Recovered identities return after a median of 11\,s / 12\,s (GT / CropFormer masks), 86\% of them within 30\,s. In the first snapshot, SAM\,2 tracking and learned everywhere do not differ significantly from IDEM. They keep fewer identities in every later column, and with SAM\,2 the share falls throughout.
\begin{table}[h]
  \centering\footnotesize
  \caption{\textbf{Identity in the causal map}: share of 332 moved ADT test objects whose best instance (IoU $\ge$0.25) was created before the move from a mask of the object. First: first snapshot after the object comes to rest. +10\,s, +30\,s: first snapshot at least that much later. Avg.: over all snapshots after it comes to rest. Hybrid: seed 0. $^*$Significant difference from IDEM (paired bootstrap over sequences, 95\%).}
  \label{tab:lat}
  \setlength{\tabcolsep}{3pt}
  \begin{tabular}{lccccc}
    \toprule
    & first & +10\,s & +30\,s & end & avg. \\
    \midrule
    \multicolumn{6}{l}{\emph{GT masks}} \\
    SAM\,2 tracking & 0.139 & 0.111$^*$ & 0.084$^*$ & 0.078$^*$ & 0.091$^*$ \\
    learned everywhere & 0.136 & 0.117$^*$ & 0.105$^*$ & 0.102$^*$ & 0.108$^*$ \\
    geometry-first hybrid & 0.078$^*$ & 0.087$^*$ & 0.078$^*$ & 0.075$^*$ & 0.080$^*$ \\
    IDEM without revision & 0.087$^*$ & 0.111$^*$ & 0.108$^*$ & 0.114$^*$ & 0.109$^*$ \\
    \rowcolor{idemrow}\textbf{IDEM (ours)} & \textbf{0.172} & \textbf{0.244} & \textbf{0.280} & \textbf{0.301} & \textbf{0.269} \\
    \midrule
    \multicolumn{6}{l}{\emph{CropFormer masks}} \\
    SAM\,2 tracking & \textbf{0.130} & 0.105$^*$ & 0.081$^*$ & 0.069$^*$ & 0.085$^*$ \\
    learned everywhere & 0.090 & 0.102$^*$ & 0.087$^*$ & 0.069$^*$ & 0.082$^*$ \\
    geometry-first hybrid & 0.063$^*$ & 0.066$^*$ & 0.057$^*$ & 0.051$^*$ & 0.057$^*$ \\
    IDEM without revision & 0.063$^*$ & 0.081$^*$ & 0.072$^*$ & 0.066$^*$ & 0.069$^*$ \\
    \rowcolor{idemrow}\textbf{IDEM (ours)} & 0.123 & \textbf{0.190} & \textbf{0.205} & \textbf{0.205} & \textbf{0.190} \\
    \bottomrule
  \end{tabular}
\end{table}
\paragraph{Snapshots at IoU 0.5} (Tab.~\ref{tab:snap}). We repeat the comparison with the IoU threshold of R$_\text{id}$, for IDEM and seed 0 of the hybrid. IDEM again keeps significantly more identities at every point, and more objects that lack theirs in the first snapshot have it at the end. IDEM also loses more: 7.8\% / 8.4\% of the objects have their identity in some snapshot but not at the end, against 4.5\% / 3.9\% for the hybrid (significant with CropFormer masks).
The lower part of the table counts identity switches over consecutive snapshots in which a moved object is matched in both. IDEM switches significantly more often than the hybrid. About two thirds of the difference in rate are switches \emph{to} an original instance (one created before the move from a mask of the object), and only this kind differs significantly. In absolute numbers, IDEM has 166 / 139 more switches, of which 73 / 52 return to an original instance, and it is also matched in more snapshot pairs. We count returns from the snapshots and do not link them to revision events.
\begin{table}[h]
  \centering\footnotesize
  \caption{\textbf{Identity in 10\,s snapshots at IoU 0.5} (60 ADT test sequences, IDEM / hybrid seed 0). Top: share of the 332 objects of Tab.~\ref{tab:lat}. Bottom: share of consecutive snapshot pairs in which a moved object is matched in both. $^*$Significant difference (paired bootstrap over sequences, 95\%).}
  \label{tab:snap}
  \setlength{\tabcolsep}{4pt}
  \begin{tabular}{lcc}
    \toprule
    & GT masks & CropFormer masks \\
    \midrule
    original identity, first snapshot & 15.4 / 5.7\%$^*$ & 9.9 / 3.9\%$^*$ \\
    \quad at the end & 26.8 / 4.2\%$^*$ & 17.8 / 2.7\%$^*$ \\
    \quad average over snapshots & 24.1 / 4.8\%$^*$ & 16.5 / 3.4\%$^*$ \\
    \quad in every snapshot & 9.9 / 1.8\%$^*$ & 6.6 / 0.9\%$^*$ \\
    \quad not at first, but at the end & 15.4 / 2.1\%$^*$ & 10.8 / 1.8\%$^*$ \\
    \quad held, but not at the end & 7.8 / 4.5\% & 8.4 / 3.9\%$^*$ \\
    \midrule
    matched snapshot pairs & 3205 / 2789 & 2633 / 2178 \\
    switches, all & 17.6 / 14.3\%$^*$ & 16.7 / 13.8\%$^*$ \\
    \quad to an original instance & 2.8 / 0.6\%$^*$ & 2.5 / 0.7\%$^*$ \\
    \quad away from an original instance & 6.4 / 6.3\% & 5.4 / 5.5\% \\
    \quad between original instances & 1.0 / 1.0\% & 0.8 / 0.6\% \\
    \quad between other instances & 7.5 / 6.3\% & 7.9 / 7.1\% \\
    \bottomrule
  \end{tabular}
\end{table}
\paragraph{Identity switches} (60 ADT test sequences, IoU $\ge$0.25, mean of three hybrid seeds). For each moved object, we follow the predicted instance it is matched to through the 10\,s snapshots. Counted causally, IDEM has significantly more switches per moved object, 1.83 against 1.68 with GT masks and 1.83 against 1.60 with CropFormer masks. A moved object is often first given a new instance that is revised later, and IDEM matches moved objects in more snapshots. If every snapshot is relabelled with the final identities, which is the map's revised account of the past, IDEM has fewer, 1.07 against 1.68 ($-0.61$ [$-0.72$, $-0.51$]) and 1.27 against 1.60 ($-0.33$ [$-0.41$, $-0.25$]).
\paragraph{One fixed instance.} R$_\text{id}$ accepts any instance created before the move from a mask of the object. A stricter test requires the one instance that last held the object (IoU $\ge$0.5 in a 10\,s snapshot) before the move. IDEM ends with this instance for 0.241 / 0.159 of the 478 moved objects and the hybrid for 0.075 / 0.054 (mean of three seeds, 0.069--0.079 / 0.052--0.056 for single seeds). R$_\text{id}$ is 0.291 / 0.192 against 0.098 / 0.079. The difference in the stricter test is $+0.166$ [$+0.129$, $+0.204$] and $+0.105$ [$+0.077$, $+0.135$].
\paragraph{Where IDEM helps} (Tab.~\ref{tab:where}). We split the 463 moved objects of R$_\text{mv}$ by how far they moved, by where they end, by their size and by the number of people in the recording. IDEM keeps more identities than the hybrid in every group. Only two of these differences are not significant, both with CropFormer masks: below 0.6\,m and for objects that end near their first place. Beyond 1.5\,m the hybrid keeps almost none (2\% / 1\% with GT / CropFormer masks), although it recovers 62\% / 47\% of these objects, nearly always with another instance. IDEM keeps 23\% / 11\% there, which is also its lowest share of the three distances. An object also counts as moved if it ends near the place where it was first seen, as when it is put back. This holds for 101 of the 463, and the hybrid keeps 38\% / 33\% of their identities. Of the other 362 it keeps 2\% / 1\%, and IDEM 25\% / 15\%.
The differences in R$_\text{mv}$ are smaller, and with CropFormer masks five of the ten are not significant (below 0.6\,m the hybrid is even slightly higher, 0.46 against 0.45). Objects below 30 voxels are hard for both methods.
\begin{table}[h]
  \centering\footnotesize
  \caption{\textbf{Moved objects by distance, size and people} (R$_\text{mv}$ / R$_\text{id}$, 463 moved objects of 60 ADT test sequences). Distance: largest distance between the final and an earlier observed position. First place: position when first seen. Size: GT voxels at the end. Hybrid: mean of three seeds. $^*$Significant difference from IDEM (paired bootstrap over sequences, 95\%).}
  \label{tab:where}
  \setlength{\tabcolsep}{3pt}
  \resizebox{\linewidth}{!}{%
  \begin{tabular}{lrcccc}
    \toprule
    & & \multicolumn{2}{c}{GT masks} & \multicolumn{2}{c}{CropFormer masks} \\
    \cmidrule(lr){3-4}\cmidrule(lr){5-6}
    & $n$ & hybrid & IDEM & hybrid & IDEM \\
    \midrule
    moved 0.3--0.6\,m & 86 & 0.53$^*$ / 0.24$^*$ & 0.63 / 0.44 & 0.46 / 0.21 & 0.45 / 0.28 \\
    moved 0.6--1.5\,m & 111 & 0.64 / 0.18$^*$ & 0.68 / 0.37 & 0.52$^*$ / 0.16$^*$ & 0.59 / 0.34 \\
    moved $>$1.5\,m & 266 & 0.62$^*$ / 0.02$^*$ & 0.70 / 0.23 & 0.47$^*$ / 0.01$^*$ & 0.52 / 0.11 \\
    \midrule
    ends $\ge$0.3\,m from first place & 362 & 0.60$^*$ / 0.02$^*$ & 0.67 / 0.25 & 0.47$^*$ / 0.01$^*$ & 0.52 / 0.15 \\
    ends closer to it & 101 & 0.64$^*$ / 0.38$^*$ & 0.72 / 0.49 & 0.54 / 0.33 & 0.56 / 0.38 \\
    \midrule
    small ($<$30 voxels) & 68 & 0.27 / 0.02$^*$ & 0.32 / 0.15 & 0.26 / 0.04$^*$ & 0.26 / 0.12 \\
    medium (30--149) & 294 & 0.61$^*$ / 0.12$^*$ & 0.69 / 0.28 & 0.45$^*$ / 0.08$^*$ & 0.50 / 0.17 \\
    large ($\ge$150) & 101 & 0.83$^*$ / 0.11$^*$ & 0.91 / 0.48 & 0.74 / 0.12$^*$ & 0.79 / 0.34 \\
    \midrule
    one person & 163 & 0.58$^*$ / 0.08$^*$ & 0.70 / 0.34 & 0.48 / 0.08$^*$ & 0.51 / 0.20 \\
    two people & 300 & 0.62$^*$ / 0.11$^*$ & 0.67 / 0.28 & 0.48$^*$ / 0.08$^*$ & 0.54 / 0.20 \\
    \bottomrule
  \end{tabular}}
\end{table}
\paragraph{Why moved objects are not recovered} (60 ADT test sequences, GT / CropFormer masks). IDEM recovers 316 / 244 of the 463 moved objects counted by R$_\text{mv}$. Tab.~\ref{tab:misses} sorts the 147 / 219 misses by the instance that overlaps the object best.
\begin{table}[h]
  \centering\footnotesize
  \caption{\textbf{Moved objects that IDEM misses} (463 moved objects of 60 ADT test sequences). Each miss is counted in the first row that applies. Purity: share of the best-overlapping instance that lies on the object. Coverage: share of the object's mapped voxels that the instance holds.}
  \label{tab:misses}
  \setlength{\tabcolsep}{3pt}
  \resizebox{\linewidth}{!}{%
  \begin{tabular}{lcc}
    \toprule
    & GT & CropFormer \\
    \midrule
    hardly reconstructed ($<$30\% of its GT voxels in the map) & 34 & 37 \\
    in no instance ($<$30\% of its mapped voxels in any) & 5 & 3 \\
    merged into a larger instance (purity $<$0.5, coverage $\ge$0.5) & 47 & 67 \\
    partly covered (purity $\ge$0.5, coverage $<$0.5) & 28 & 52 \\
    fragmented and mixed (both $<$0.5) & 8 & 29 \\
    near miss (both $\ge$0.5, IoU $\le$0.5) & 25 & 31 \\
    \bottomrule
  \end{tabular}}
\end{table}
\emph{Merged objects} are the largest group, about a third of the misses (Fig.~\ref{fig:absorb}). They are small, with a median of 32 / 34 GT voxels against 61 for all moved objects, and the instance that holds them is about five times as large as the object's mapped surface. The largest other object in that instance is usually movable itself (35 of 47 / 44 of 67), such as a utility cart, a cutlery tray or a bowl. In 17 of the 47 cases with GT masks and 20 of the 67 with CropFormer masks, the instance received most of its masks from the moved object, so the object's own instance has spread over its surroundings. No other instance holds 59\% / 58\% of the merged objects' voxels.
\emph{Perfect identities leave most of these cases.} On the development split, 18 / 24 of the 150 moved objects are merged. With ground-truth identity for matching and for identity revision, 16 / 18 still are. If ground truth also decides whether a further mask joins an instance that is already matched, 16 / 21 are. In both tests R$_\text{mv}$ rises by 0.028 / 0.034 (not significant).
\begin{figure*}[t]
\centering
\definecolor{tTeal}{RGB}{13,158,148}\definecolor{tOrange}{RGB}{240,140,30}
\setlength{\tabcolsep}{1.5pt}\renewcommand{\arraystretch}{0.6}
\newcommand{\ab}[1]{\includegraphics[height=3.3cm]{fig/abs/#1}}
\begin{tabular}{ccccc}
 & \small input frame & \small ground truth & \small IDEM & \small hybrid \\[2pt]
\rotatebox{90}{\hspace{0.5cm}\small spoon into bowl} & \ab{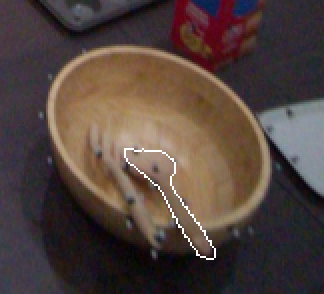} & \ab{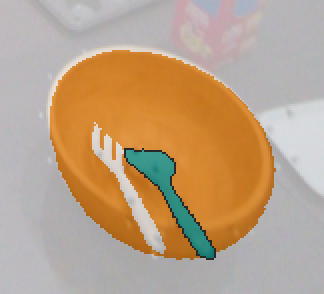} & \ab{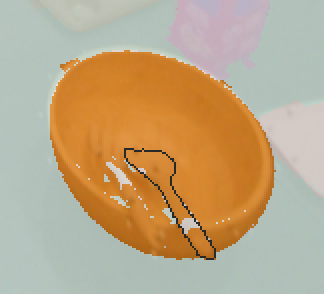} & \ab{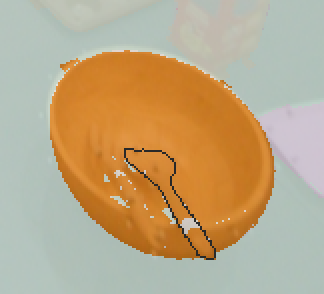} \\[2pt]
\rotatebox{90}{\hspace{0.6cm}\small can onto cart} & \ab{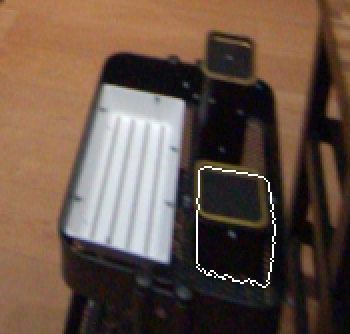} & \ab{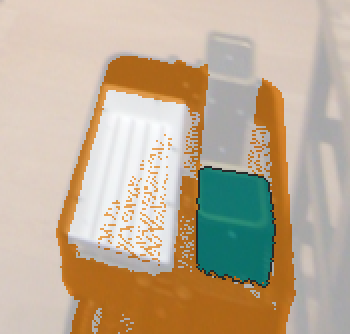} & \ab{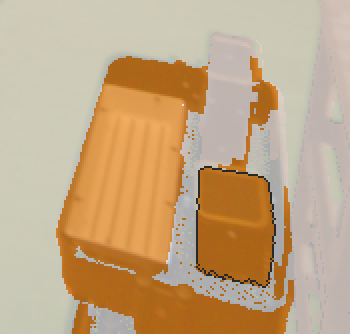} & \ab{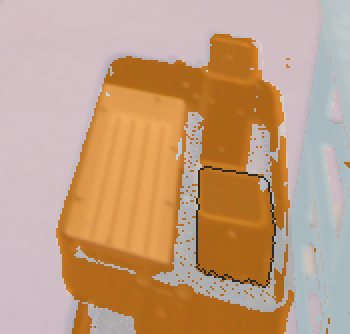} \\
\end{tabular}
\caption{\textbf{Absorption, the most frequent failure on moved objects} (ADT test, CropFormer masks; final maps labelled into one input frame after the object was put down). Top: a wooden spoon put into a bowl (meal\_seq145, frame 1032). Bottom: a coffee can put onto a utility cart (clean\_seq143, frame 1062). The moved object is outlined; \textcolor{tOrange}{orange} is the instance that holds its support, \textcolor{tTeal}{teal} the object itself in the ground truth. Both IDEM and the hybrid merge the object -- and the fork and the tray next to it -- into the instance of the object it rests in or on.}
\label{fig:absorb}
\end{figure*}

\begin{figure}[h]
  \centering
  \includegraphics[width=\linewidth]{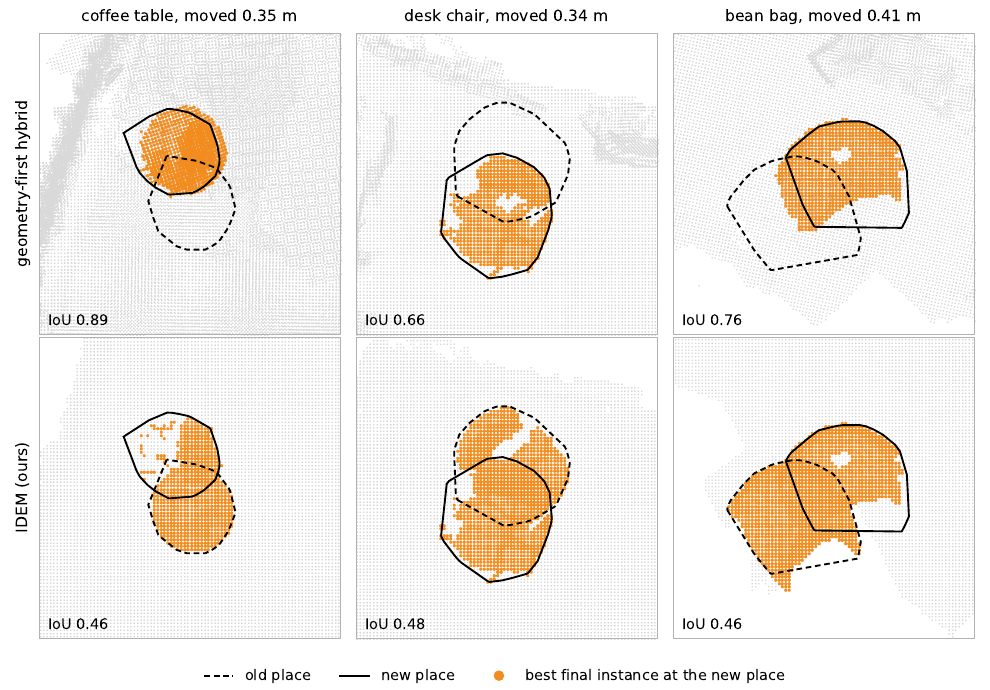}
  \caption{\textbf{Failure case} (3RScan, stitched training pairs, GT masks; top view of the final map). When an object moves by less than its own size, its old and new footprints can overlap. The hybrid relocates the object. IDEM keeps it where it was mapped and adds the rescan's observations to it, so its instance covers both places and misses the IoU threshold at the new one.}
  \label{fig:r3s_fail}
\end{figure}

\paragraph{Revision precision of the final IDEM} (Tab.~\ref{tab:revprec}). A revision joins an older instance with a newer one. We call it wrong if the two had different majority ground-truth objects before they were joined. In static ScanNet++ scenes, a right revision therefore reunites two instances of the same object. About a third of the revisions are wrong there, and 26\% / 34\% on ADT. A wrong revision gives the newer instance the identity of another object but keeps its geometry. The older instance loses its own submap, even if its object is still in place. Overall, revisions do not lower static AP50. Without them it is 0.672 / 0.288 instead of 0.675 / 0.302 (significant with CropFormer masks).
\begin{table}[h]
  \centering\footnotesize
  \caption{\textbf{Identity revisions of the final IDEM} (test sets, GT / CropFormer masks). Shares are of all revisions. $^a$With CropFormer masks, at least 7.2, 0.1 and 0.3 revisions per sequence (ScanNet++, synthetic, HOI4D) join an instance without a ground-truth majority. They cannot be judged and are not counted as wrong.}
  \label{tab:revprec}
  \setlength{\tabcolsep}{3pt}
  \resizebox{\linewidth}{!}{%
  \begin{tabular}{lccc}
    \toprule
    & revisions / sequence & wrong & wrong / sequence \\
    \midrule
    static ScanNet++ & 26.0 / 68.8$^a$ & 32\% / 37\% & 8.4 / 25.4 \\
    ADT & 25.0 / 28.9 & 26\% / 34\% & 6.5 / 10.0 \\
    ADT, SLAM poses & 35.9 / 34.4 & 37\% / 38\% & 13.3 / 13.1 \\
    synthetic & 3.5 / 3.1$^a$ & 20\% / 24\% & 0.7 / 0.8 \\
    HOI4D & 0.5 / 1.7$^a$ & 13\% / 24\% & 0.1 / 0.4 \\
    \bottomrule
  \end{tabular}}
\end{table}
\paragraph{Which revisions keep identities} (Tab.~\ref{tab:revab}). We switch off or replace parts of identity revision. Outside the two rules, AP50 changes by at most 0.002 and R$_\text{mv}$ by at most 0.013.
\begin{table}[h]
  \centering\footnotesize
  \caption{\textbf{Parts of identity revision} (R$_\text{id}$, 60 ADT test sequences). \emph{Once}: a departure is scored only on the mask frame on which the instance is marked missing. \emph{Look-back}: candidates may be created up to 600 frames before the departed object last received a mask, otherwise only since then. \emph{Window}: pairs are re-scored for 600 frames, and new instances join the candidates unless these are fixed at the departure. $^*$Significant difference from IDEM (paired bootstrap over sequences, 95\%).}
  \label{tab:revab}
  \setlength{\tabcolsep}{4pt}
  \begin{tabular}{lcc}
    \toprule
    & GT & CropFormer \\
    \midrule
    no revision & 0.144$^*$ & 0.090$^*$ \\
    \midrule
    \multicolumn{3}{l}{\emph{departure-opened pairs only}} \\
    once & 0.222$^*$ & 0.153$^*$ \\
    once, look-back & 0.241$^*$ & 0.159$^*$ \\
    window & 0.234$^*$ & 0.146$^*$ \\
    window, look-back, fixed candidates & 0.255$^*$ & 0.174 \\
    window, look-back (as in IDEM) & 0.266 & 0.174 \\
    rule: window, look-back & 0.201$^*$ & 0.149$^*$ \\
    rule: once, look-back of 80 frames & 0.211$^*$ & 0.151$^*$ \\
    \midrule
    arrival-opened pairs only & 0.209$^*$ & 0.111$^*$ \\
    both, scorers without free-space cues & 0.291 & 0.167$^*$ \\
    \rowcolor{idemrow}\textbf{both (IDEM)} & \textbf{0.291} & \textbf{0.192} \\
    \bottomrule
  \end{tabular}
\end{table}
\emph{Timing.} Scoring each departure once already brings 53\% / 61\% of IDEM's gain over no revision. The full departure side adds 0.044 [0.008, 0.081] / 0.021 [0.002, 0.040] to this. The look-back alone, the window alone, and both together with the candidates fixed at the departure do not improve significantly on scoring once. The last of these still accounts for 16 of the 21 additional identities with GT masks and all 10 with CropFormer masks. Arrival-opened pairs add another 0.025 / 0.019 (not significant).
\emph{Learned scorers.} The rules pair a departure with its most similar candidate (similarity $\ge$0.65). With the same trigger, window and look-back, the learned scorer keeps 0.065 [0.037, 0.094] more with GT masks and 0.025 [$-0.004$, 0.054] more with CropFormer masks. In static ScanNet++ scenes, the rules revise less often than IDEM (14--16 / 27--29 against 26 / 69 revisions per scene), but 94--95\% / 74--76\% of their revisions are wrong (IDEM 32\% / 37\%). On ADT they lower AP50 with CropFormer masks (0.255$^*$ against 0.270) and R$_\text{mv}$ (0.665$^*$ and 0.670 against 0.683 with GT masks, 0.495$^*$ and 0.497$^*$ against 0.527 with CropFormer masks). Static ScanNet++ AP50 is higher with the rules with GT masks (0.697$^*$ against 0.675) and not significantly different with CropFormer masks.
\emph{Free-space cues.} We retrain both scorers without the evidence that the arrival's space was seen empty before it appeared and that the old place was seen through since. The triggers still use free space. R$_\text{id}$ then falls only with CropFormer masks, and the share of wrong static revisions hardly changes (31\% / 37\%).
\paragraph{$^\S$Identity revision variants} (Tab.~\ref{tab:revvar}). We built identity revision in steps on the development splits. Every earlier step keeps significantly fewer identities than the last one. The rule on appearance keeps as many as the learned classifier with arrival evidence, but more of its static revisions are wrong (89\% / 60\% against 55\% / 39\%).
\begin{table}[h]
  \centering\footnotesize
  \caption{$^\S$\textbf{Steps of identity revision} (GT / CropFormer masks). R$_\text{id}$: 150 moved objects of 20 ADT development sequences. Revisions per scene and share of wrong ones: 12 static ScanNet++ development scenes. Revisions are not counted as relocations. $^*$Significant difference from the last row (paired bootstrap over sequences, 95\%, only tested for R$_\text{id}$).}
  \label{tab:revvar}
  \setlength{\tabcolsep}{3pt}
  \resizebox{\linewidth}{!}{%
  \begin{tabular}{lccc}
    \toprule
    & R$_\text{id}$ & revisions / scene & wrong \\
    \midrule
    rule: similarity $\ge$0.65, 80 frames & 0.173$^*$ / 0.087$^*$ & 5.9 / 13.8 & 89\% / 60\% \\
    learned, no arrival evidence & 0.147$^*$ / 0.060$^*$ & 4.2 / 18.5 & 58\% / 44\% \\
    + arrival evidence & 0.173$^*$ / 0.080$^*$ & 3.5 / 18.8 & 55\% / 39\% \\
    + exemplars, shape, re-scoring, one-to-one & 0.227$^*$ / 0.093$^*$ & 5.8 / 22.6 & 56\% / 45\% \\
    + arrival-opened pairs & 0.300 / 0.140 & 12.9 / 46.6 & 34\% / 34\% \\
    \bottomrule
  \end{tabular}}
\end{table}
The last row scores arrival-opened pairs with a classifier of their own. When we instead added them to the third row and scored them with the departure classifier (thresholds 0.3 to 0.7), R$_\text{id}$ was 0.12--0.14 / 0.06--0.09 and 55--69\% / 40--42\% of the static revisions were wrong. On the 60 test sequences, the version of the last row reaches 0.218 / 0.116 (mean of three seeds of its identity model) and the final IDEM 0.291 / 0.192 (Tab.~\ref{tab:rid}).
\paragraph{ADT, original and added test sequences} (Tab.~\ref{tab:origadd}). The first 20 test sequences had already been used to evaluate earlier versions of our system when we added 40 more, drawn at random. Later versions were evaluated on both. IDEM has significantly higher AP50 and R$_\text{id}$ than the hybrid on both subsets with both mask sources. With CropFormer masks, its lead in AP50$_\text{mv}$ is not significant on either subset, and its lead in R$_\text{mv}$ is significant only on the added 40. None of these leads differs significantly between the two subsets.
\begin{table}[h]
  \centering\footnotesize
  \caption{\textbf{Original and added ADT test sequences} (ground-truth poses, 144 and 319 moved objects of at least 8 GT voxels). Hybrid: mean of three seeds. We do not compute R$_\text{id}$ for Stream3D. $^*$Significant difference from IDEM (paired bootstrap over sequences, 95\%).}
  \label{tab:origadd}
  \setlength{\tabcolsep}{3pt}
  \resizebox{\linewidth}{!}{%
  \begin{tabular}{llcccc}
    \toprule
    & & AP50 & AP50$_\text{mv}$ & R$_\text{mv}$ & R$_\text{id}$ \\
    \midrule
    \multicolumn{6}{l}{\emph{GT masks}} \\
    original 20 & Stream3D & 0.252$^*$ & 0.058$^*$ & 0.104$^*$ & -- \\
    & hybrid & 0.675$^*$ & 0.552$^*$ & 0.611$^*$ & 0.049$^*$ \\
    & IDEM & 0.699 & 0.665 & 0.708 & 0.260 \\
    added 40 & Stream3D & 0.276$^*$ & 0.139$^*$ & 0.207$^*$ & -- \\
    & hybrid & 0.690$^*$ & 0.603$^*$ & 0.607$^*$ & 0.121$^*$ \\
    & IDEM & 0.710 & 0.677 & 0.671 & 0.305 \\
    \midrule
    \multicolumn{6}{l}{\emph{CropFormer masks}} \\
    original 20 & Stream3D & 0.053$^*$ & 0.044$^*$ & 0.069$^*$ & -- \\
    & hybrid & 0.253$^*$ & 0.465 & 0.481 & 0.042$^*$ \\
    & IDEM & 0.287 & 0.479 & 0.542 & 0.180 \\
    added 40 & Stream3D & 0.043$^*$ & 0.067$^*$ & 0.097$^*$ & -- \\
    & hybrid & 0.237$^*$ & 0.456 & 0.484$^*$ & 0.096$^*$ \\
    & IDEM & 0.261 & 0.475 & 0.520 & 0.198 \\
    \bottomrule
  \end{tabular}}
\end{table}
\paragraph{Stress test: changes between visits (3RScan)} (Tab.~\ref{tab:r3s}). IDEM addresses objects moved \emph{during} the scan. Here we test the neighbouring problem of long-term mapping, objects rearranged between two visits while nobody looked. We stitch a 3RScan~\cite{rio} reference scan and a rescan of the same room into one sequence. The motion is never observed, the whole room is seen again after an abrupt jump, and the rescan is registered to its reference only approximately. None of our models was trained on 3RScan, and the 227 pairs come from 137 rooms. We used 54 of them (26 rooms) as a development split.
On the other 173 / 169 pairs (GT / CropFormer masks), IDEM keeps three to four times as many identities as the hybrid (0.527 against 0.128$^*$ / 0.081 against 0.023$^*$) at a higher AP50 (0.729 against 0.544$^*$ / 0.109 against 0.067$^*$). R$_\text{mv}$ does not differ significantly (0.940 against 0.956 / 0.407 against 0.403). With CropFormer masks, ESAM-E has a significantly higher AP50 than IDEM on these pairs (0.153$^*$).
On all pairs, the static world already finds 95\% of the moved objects with GT masks, because the rescan observes the whole room again. Learned everywhere leaves significantly fewer ghosts than IDEM with both mask sources, and the hybrid does so with CropFormer masks. With CropFormer masks, IDEM's lead in R$_\text{id}$ over learned everywhere is not significant.
\begin{table*}[t]
  \centering\small
  \caption{\textbf{Stress test: changes between visits} (3RScan, no training on it). GT masks: 227 stitched pairs from 137 rooms, 312 moved objects. CropFormer masks: 223 pairs from 135 rooms, 304 moved objects. All pairs, including the 54 of our development split. The numbers in Sec.~\ref{sec:exp_id} leave these out (see text). Ghost: ghost instances per moved object. Geom.: ghost geometry. Lower is better for both. Hybrid: mean of three seeds. $^*$Significant difference from IDEM (paired bootstrap over rooms, 95\%).}
  \label{tab:r3s}
  \setlength{\tabcolsep}{4pt}
  \begin{tabular}{lcccccccccccc}
    \toprule
    & \multicolumn{6}{c}{GT masks} & \multicolumn{6}{c}{CropFormer masks} \\
    \cmidrule(lr){2-7}\cmidrule(lr){8-13}
    & AP50 & AP50$_\text{mv}$ & R$_\text{mv}$ & R$_\text{id}$ & ghost & geom. & AP50 & AP50$_\text{mv}$ & R$_\text{mv}$ & R$_\text{id}$ & ghost & geom. \\
    \midrule
    Stream3D & 0.403$^*$ & 0.470$^*$ & 0.590$^*$ & -- & 0.79$^*$ & 0.75$^*$ & 0.116 & 0.328 & 0.388 & -- & 0.90$^*$ & 0.76$^*$ \\
    ESAM-E & -- & -- & -- & -- & -- & -- & \textbf{0.150}$^*$ & 0.341 & 0.398 & -- & 0.25 & 0.76$^*$ \\
    static world & 0.455$^*$ & 0.681$^*$ & 0.946 & 0.013$^*$ & 0.82$^*$ & 0.71$^*$ & 0.055$^*$ & \textbf{0.386} & \textbf{0.457} & 0.000$^*$ & 0.96$^*$ & 0.65$^*$ \\
    rules + forgetting & 0.528$^*$ & 0.882 & \textbf{0.958} & 0.087$^*$ & 0.08 & 0.18$^*$ & 0.059$^*$ & 0.382 & 0.421 & 0.010$^*$ & 0.21 & 0.37$^*$ \\
    learned everywhere & 0.439$^*$ & \textbf{0.892} & 0.917 & 0.215$^*$ & \textbf{0.04}$^*$ & \textbf{0.08}$^*$ & 0.055$^*$ & 0.328 & 0.365 & 0.043 & \textbf{0.06}$^*$ & \textbf{0.13}$^*$ \\
    geometry-first hybrid & 0.531$^*$ & 0.890 & 0.955 & 0.123$^*$ & 0.05 & 0.14$^*$ & 0.065$^*$ & 0.360 & 0.380 & 0.021$^*$ & 0.12$^*$ & 0.25$^*$ \\
    \rowcolor{idemrow}\textbf{IDEM (ours)} & \textbf{0.714} & 0.862 & 0.936 & \textbf{0.513} & 0.06 & 0.23 & 0.106 & 0.363 & 0.401 & \textbf{0.079} & 0.18 & 0.42 \\
    \bottomrule
  \end{tabular}
\end{table*}
\emph{Construction.} We use rescans that have rearranged objects but no removed or non-rigidly changed ones. Each gives one sequence, the reference scan's frames followed by the rescan's frames. The provided scan transform brings the rescan into the reference frame. Tango depth (224$\times$172) is too coarse, so depth and instance masks are rendered at 640$\times$480 from each scan's annotated mesh. Colour is cropped to 4:3, and rescans with other intrinsics are resampled to the reference camera. An object's motion is the provided rigid transform composed with the scan alignment and refined by ICP. We keep it if the final chamfer distance is below 5\,cm. We use all 54 such validation pairs and those 173 of the 417 training pairs in which at least one object moves by more than 0.3\,m (the test split has no instance annotations). The displacement of an object is that of its centroid. Of the 227 pairs, 188 contain a moved object that is evaluated. CropFormer masks are missing for 4 pairs. ESAM-E needs no gravity rotation, as 3RScan is z-up. Pairs of one room share a reference scan, so we resample rooms for significance. The evaluation protocol is that of ADT.
\emph{Earlier versions.} IDEM with 3\,cm maps reaches 0.720 / 0.830 / 0.897 / 0.05 / 0.23 with GT and 0.120 / 0.320 / 0.368 / 0.17 / 0.42 with CropFormer masks (AP50 / AP50$_\text{mv}$ / R$_\text{mv}$ / ghost / geom.). The version before it, with rule-based fragments and gradient-boosted likelihoods, also with 3\,cm maps, reaches 0.744 / 0.841 / 0.913 / 0.05 / 0.23 and 0.089 / 0.278 / 0.317 / 0.18 / 0.41.
\emph{Why IDEM loses AP50 with GT masks.} With GT masks, IDEM is 0.030 AP50 below this earlier version (0.025 at the same 3\,cm), and with CropFormer masks it is 0.017 above (0.031 at 3\,cm). We compare the two 3\,cm versions on the 54 development pairs, over all 1895 annotated objects and with one seed of the earlier version. 57 objects that it finds are missed and 34 are gained. Of the 57, 35 are covered by less than half by an instance that lies mostly on them (median purity 0.96, coverage 0.44). 26 are walls, ceilings or floors, and the median size of the 57 is four times that of all objects. This suggests that the likelihood network merges pieces of large surfaces less readily outside its training domain. A single network loses 0.021 or 0.025 AP50 there (two seeds), the three-network ensemble 0.033, and the ensemble that also decides fragments 0.038.
\emph{Why moved objects are missed} (Tab.~\ref{tab:r3miss}). For each moved object of the training pairs, we take the final instance with the highest point-level IoU against the object's full model at its last pose. This is stricter than R$_\text{mv}$, which is measured on the observed surface and counts 264 / 268 of the 281 objects as recovered with GT masks and 111 / 113 of the 273 with CropFormer masks (IDEM / hybrid). One failure is more frequent with IDEM, an instance that also covers the object's old place. With GT masks this happens for 10 objects, against 1 with the hybrid (significant). All 10 moved by less than their own largest extent, so old and new footprints lie close together or overlap. No relocation or revision was made for these instances, so the rescan's observations were added at the old pose (Fig.~\ref{fig:r3s_fail}).
\begin{table}[h]
  \centering\footnotesize
  \caption{\textbf{Moved objects missed on 3RScan} (173 / 169 stitched training pairs with GT / CropFormer masks, IDEM and seed 0 of the hybrid). Best final instance by point-level IoU against the object's full model. A miss is counted in the first row that applies. $^*$Significant difference from IDEM (paired bootstrap over rooms, 95\%).}
  \label{tab:r3miss}
  \setlength{\tabcolsep}{3pt}
  \resizebox{\linewidth}{!}{%
  \begin{tabular}{lcccc}
    \toprule
    & \multicolumn{2}{c}{GT masks (281)} & \multicolumn{2}{c}{CropFormer (273)} \\
    \cmidrule(lr){2-3}\cmidrule(lr){4-5}
    & IDEM & hybrid & IDEM & hybrid \\
    \midrule
    recovered (IoU $\ge$0.5) & 240 & 251 & 100 & 95 \\
    also covers the old place ($>$20\% of its points) & 10 & 1$^*$ & 9 & 5 \\
    covers less than half of the object (purity $\ge$0.5) & 23 & 22 & 47 & 75$^*$ \\
    merged into a larger instance (purity $<$0.5) & 6 & 3 & 65 & 57 \\
    other (fragmented, mixed, near miss) & 2 & 4 & 52 & 41 \\
    \bottomrule
  \end{tabular}}
\end{table}
\paragraph{Departure events in other mappers} (Tab.~\ref{tab:plugin}; an earlier, rules-based version with 3\,cm maps). We tested whether departure events also remove ghosts from other online mappers. A departure is a rule here: at least 60\% of an instance's observed points are seen through.
As a \emph{post-process} on map snapshots taken every 20 frames, the events hide departed instances, and a new instance can take over the identity and geometry of a similar departed one. This removes all ghost instances from DualMap and OnlineAnySeg and lowers their ghost geometry, without lowering AP50 significantly. On the synthetic benchmark it also raises OnlineAnySeg's AP50$_\text{mv}$.
\emph{Inside} OnlineAnySeg's mapping loop, the events delete an instance and its geometry. Ghosts disappear as well, but AP50 falls on ADT with GT masks and on static ScanNet++, where on average 64 instances per scene are deleted although nothing moves.
\begin{table}[h]
  \centering\footnotesize
  \caption{\textbf{Departure events in other mappers} (mapper alone $\rightarrow$ with events). GT / CF: ground-truth / CropFormer masks. Ghost: ghost instances per moved object. Geom.: ghost geometry. ADT: first 20 test sequences. OnlineAnySeg: only the sequences it completes ($n$). DualMap's numbers differ from Tab.~\ref{tab:other_full} because they come from a separate run that saves these snapshots. AP50$_\text{mv}$ is averaged over the sequences on which both maps define it (44 instead of 45 for OnlineAnySeg on HOI4D with CropFormer masks). $^*$Significant change (paired bootstrap over sequences, 95\%).}
  \label{tab:plugin}
  \setlength{\tabcolsep}{2.5pt}
  \resizebox{\linewidth}{!}{%
  \begin{tabular}{lrcccc}
    \toprule
    & $n$ & AP50 & AP50$_\text{mv}$ & ghost & geom. \\
    \midrule
    \multicolumn{6}{l}{\emph{DualMap, post-process}} \\
    ADT & 20 & 0.298$\rightarrow$0.298 & 0.276$\rightarrow$0.280 & 0.11$\rightarrow$0$^*$ & 0.15$\rightarrow$0.10$^*$ \\
    synthetic & 30 & 0.536$\rightarrow$0.537 & 0.408$\rightarrow$0.454 & 0.26$\rightarrow$0$^*$ & 0.21$\rightarrow$0.05$^*$ \\
    HOI4D & 52 & 0.284$\rightarrow$0.297 & 0.701$\rightarrow$0.684 & 0$\rightarrow$0 & 0.22$\rightarrow$0.13$^*$ \\
    \midrule
    \multicolumn{6}{l}{\emph{OnlineAnySeg, post-process}} \\
    synthetic, GT & 22 & 0.615$\rightarrow$0.618$^*$ & 0.324$\rightarrow$0.420$^*$ & 0.26$\rightarrow$0$^*$ & 0.33$\rightarrow$0.20$^*$ \\
    synthetic, CF & 22 & 0.251$\rightarrow$0.254$^*$ & 0.286$\rightarrow$0.397$^*$ & 0.26$\rightarrow$0$^*$ & 0.33$\rightarrow$0.21$^*$ \\
    \midrule
    \multicolumn{6}{l}{\emph{OnlineAnySeg, inside the mapping loop}} \\
    ADT, GT & 11 & 0.263$\rightarrow$0.205$^*$ & 0.120$\rightarrow$0.084$^*$ & 0.12$\rightarrow$0$^*$ & 0.18$\rightarrow$0.11$^*$ \\
    ADT, CF & 11 & 0.044$\rightarrow$0.041 & 0.041$\rightarrow$0.047 & 0.06$\rightarrow$0 & 0.18$\rightarrow$0.13$^*$ \\
    HOI4D, GT & 52 & 0.381$\rightarrow$0.378 & 0.111$\rightarrow$0.111 & 0$\rightarrow$0 & 0.06$\rightarrow$0.03$^*$ \\
    HOI4D, CF & 52 & 0.244$\rightarrow$0.232 & 0.227$\rightarrow$0.159 & 0$\rightarrow$0 & 0.06$\rightarrow$0.03$^*$ \\
    ScanNet++, GT & 11 & 0.624$\rightarrow$0.413$^*$ & -- & -- & -- \\
    ScanNet++, CF & 11 & 0.245$\rightarrow$0.172$^*$ & -- & -- & -- \\
    \bottomrule
  \end{tabular}}
\end{table}
\paragraph{Related systems} (Tab.~\ref{tab:mech}). We compare how related systems, as described in their papers, associate observations, what they do when an object has moved, what they map and what they are trained on. Two rows keep the identity of an object that moved out of view by a described mechanism. Point-level refinable mapping~\cite{pointrefine} matches it by fixed thresholds that must agree three times in a row, and IDEM pairs departures with arrivals by learned scores, also when the departure was not seen. Khronos~\cite{khronos} associates fragments by label and box overlap and does not link an object across such a move.
\begin{table*}[h]
  \centering\footnotesize
  \caption{\textbf{Mechanisms of related systems}, as described in the cited papers. ``--'': not addressed.}
  \label{tab:mech}
  \setlength{\tabcolsep}{3pt}
  \begin{tabular}{>{\raggedright\arraybackslash}p{2.4cm}>{\raggedright\arraybackslash}p{4.0cm}>{\raggedright\arraybackslash}p{4.7cm}>{\raggedright\arraybackslash}p{2.7cm}>{\raggedright\arraybackslash}p{2.5cm}}
    \toprule
    & association of observations & an object that moved & output & trained on \\
    \midrule
    OnlineAnySeg~\cite{onlineanyseg} & overlap, CLIP and geometric features, support from other views & -- & scene with 3D instances & no training \\
    Stream3D~\cite{stream3d} & 3D overlap of masks & -- & scene with 3D instances & no training \\
    ESAM-E~\cite{esam} & learned: box overlap, instance feature, semantics & -- & scene with 3D instances & ScanNet200 \\
    IGGT4D~\cite{iggt4d} & learned instance features, clustered and matched to a codebook & no motion model, keeps its id if its features match & cameras, depth, instance features per frame & static and dynamic video, real and synthetic \\
    Khronos~\cite{khronos} & in view: volumetric overlap and label; backend: label and box overlap & in view: tracked as a dynamic object; out of view: not linked across the move & 4D metric-semantic map & no training \\
    DualMap~\cite{dualmap} & feature similarity and 3D overlap & map updated during navigation, goal reselected when the queried object is not found & objects; static anchors listing the movable objects on them & no training \\
    SuperMap~\cite{supermap} & 2D tracker, predictions projected from the 3D map & points that have disappeared are pruned by an existence confidence; identity after a relocation not described & object-level map and 4D scene graph & no training \\
    LongTerm\-Seg3D~\cite{longtermseg3d} & overlap, semantic and geometric similarity, support from other views & outdated instances are retired after several contradicting observations; identity after a relocation not described & scene with 3D instances & no training \\
    ReSegMap~\cite{resegmap} & graph of map regions, revised by support and conflict between views & outdated surfaces are removed; identity after a relocation not described & scene with 3D instances & no training \\
    Point-level refinable mapping~\cite{pointrefine} & 2D tracker & in view: tracked; out of view: matched to removed instances by CLIP, DINO and volume thresholds, three consecutive times & objects with a confidence per point & no training \\
    \textbf{IDEM} & learned three-hypothesis likelihood, presence belief as prior & a separate hypothesis, checked when little of the mask lies on the instance or the two are offset; identities revised over a fixed lag by departure--arrival pairs & scene with 3D instances & simulation, ADT, ScanNet++ \\
    \bottomrule
  \end{tabular}
\end{table*}
\paragraph{Baselines.} \emph{ESAM-E}. We use the released class-agnostic model, trained on ScanNet200, and give it the CropFormer masks that our system receives in place of its FastSAM masks. ScanNet worlds are z-up, whereas ADT worlds are y-up and HOI4D uses the first camera frame. We therefore rotate the input so that the mean camera up direction becomes $+z$. This raises its AP50 from 0.004 to 0.014 on the first 20 ADT sequences (0.015 on all 60), from 0.043 to 0.155 on the synthetic benchmark and from 0.078 to 0.122 on HOI4D. We report the rotated runs. We did not run it with ground-truth masks.
\emph{Stream3D} receives the same masks on every second mask frame, and the 2\,cm point cloud of these frames. As in its released code, this point cloud is given in full before the run. We also ran it on ADT with every mask frame. AP50 falls (GT / CropFormer masks: 0.234$^*$ / 0.032$^*$ instead of 0.268 / 0.046), and so does R$_\text{mv}$ (0.149 / 0.037$^*$ instead of 0.175 / 0.089, $^*$significant). It leaves fewer ghost instances (0.32$^*$ / 0.31$^*$ instead of 0.51 / 0.45 per moved object) but more ghost geometry (0.82$^*$ / 0.80$^*$ instead of 0.75 / 0.72). We had fixed the setting that we report before this comparison.
\emph{OnlineAnySeg} runs out of memory on the longest sequences with our 24\,GB GPUs. We report it on the sequences it completes.
\emph{AutoSeg3D}~\cite{autoseg3d} extends ESAM with instance tracking and reports 2.8 AP more than ESAM on ScanNet200. Its code is public, but its weights are not. It is trained on ScanNet like ESAM, and its authors leave moving objects to future work. We therefore use ESAM-E to represent learned online merging.
\paragraph{IGGT4D tracking} (Tab.~\ref{tab:trackids}). IGGT4D~\cite{iggt4d} is a feed-forward streaming model that predicts geometry and instance features and clusters the features into masks with persistent ids. We use these ids as we use the tracks of SAM\,2. The model runs causally on the mask frames with the ground-truth cameras (the SLAM cameras for ADT-SLAM), and ids already given are not rewritten later. Each CropFormer or GT mask takes the id of the IGGT4D instance that it overlaps with IoU $\ge$0.5. The map assigns the mask to the instance that last received this id, unless at least half of the mask lies on another instance and less than 10\% on this one. Masks without an id are associated as in the rules system.

\emph{Whole sequences.} IGGT4D's memory grows with the sequence, so we run it on GPUs with 80 or 141\,GB. An earlier version used 24\,GB GPUs and split sequences into chunks of 150 mask frames, with ids carried over on shared frames. On ADT, whole sequences give R$_\text{mv}$ 0.514 / 0.397 (GT / CropFormer masks) instead of 0.510 / 0.356, and R$_\text{id}$ 0.067 / 0.059 instead of 0.065 / 0.046. Only AP50 with GT masks changes significantly, from 0.602 to 0.589.

\emph{Training data.} IGGT4D is trained on recordings of ADT, HOI4D and ScanNet++, among others. We do not know whether our test sequences are among them.

\emph{Moved objects} (Tabs.~\ref{tab:main} and~\ref{tab:rid}). On ADT with GT masks, IGGT4D tracking recovers significantly fewer moved objects than SAM\,2 tracking (R$_\text{mv}$ 0.514 vs.\ 0.551) and keeps fewer identities (R$_\text{id}$ 0.067 vs.\ 0.098). With CropFormer masks these differences are not significant (0.397 vs.\ 0.421 and 0.059 vs.\ 0.071), and neither is any difference between the two on HOI4D. IDEM is significantly better than IGGT4D tracking in AP50, R$_\text{mv}$ and R$_\text{id}$ on every dynamic benchmark, with two exceptions. On HOI4D with GT masks none of the three differs significantly, and there only 31\% of the masks take an IGGT4D id. On the synthetic benchmark with CropFormer masks, R$_\text{id}$ (0.136 vs.\ 0.055) does not differ significantly.

\emph{Static scenes.} Every relocation in ScanNet++ is an error. IGGT4D tracking makes 375 / 1023 per scene (GT / CropFormer masks). In 269 / 867 of them, a mask carries the id of an instance that lies elsewhere. The other 106 / 156 come from the re-identification rule of the map, which makes 111 / 204 relocations when it runs without any ids (rules in Tab.~\ref{tab:ablation}). For SAM\,2 tracking, the ids account for 68 / 316 of 179 / 507.
\begin{table}[h]
  \centering\footnotesize
  \caption{\textbf{Share of masks that take an id} from the tracker (\%, GT / CropFormer masks, mean over sequences). On HOI4D with GT masks, no mask takes an IGGT4D id in 7 of the 52 sequences.}
  \label{tab:trackids}
  \setlength{\tabcolsep}{4pt}
  \begin{tabular}{lcccc}
    \toprule
    & ADT & Synthetic & HOI4D & ScanNet++ \\
    \midrule
    SAM\,2 & 46 / 58 & 76 / 60 & 63 / 95 & 35 / 41 \\
    IGGT4D & 32 / 49 & 73 / 83 & 31 / 85 & 53 / 66 \\
    \bottomrule
  \end{tabular}
\end{table}

\paragraph{Tracking carried objects} (Tab.~\ref{tab:carry}). Our maps change the pose of an object only when it is relocated. An alternative is to update the pose of an object in motion in every mask frame, by ICP between the new depth and its submap. We compared the two in the rules system with 3\,cm voxels, and did not repeat this with IDEM. Tracking lowers AP50 in every setting, and significantly in all but one. With CropFormer masks, AP50 falls by about a third on ADT, and the loss on the synthetic benchmark grows with pose drift. AP50$_\text{mv}$ goes up in some settings and down in others, and only one of these changes, a loss, is significant. The one advantage we find is that tracking leaves significantly less ghost geometry on the synthetic benchmark with 2\,cm drift (0.108 / 0.134 instead of 0.136 / 0.151).
\begin{table}[h]
  \centering\footnotesize
  \caption{\textbf{Relocation only vs.\ tracking in every mask frame} (rules system, 3\,cm voxels; AP50 / AP50$_\text{mv}$; ADT: first 20 test sequences). Drift is simulated as in Fig.~\ref{fig:noise}, with one realization. $^*$Significant difference from relocation only (paired bootstrap, 95\%).}
  \label{tab:carry}
  \setlength{\tabcolsep}{3pt}
  \resizebox{\linewidth}{!}{%
  \begin{tabular}{lcccc}
    \toprule
    & \multicolumn{2}{c}{GT masks} & \multicolumn{2}{c}{CropFormer masks} \\
    \cmidrule(lr){2-3}\cmidrule(lr){4-5}
    & relocation & tracking & relocation & tracking \\
    \midrule
    ADT & 0.587 / 0.421 & 0.574$^*$ / 0.370 & 0.142 / 0.233 & 0.092$^*$ / 0.282 \\
    ADT-SLAM & 0.482 / 0.339 & 0.461$^*$ / 0.378 & 0.120 / 0.225 & 0.078$^*$ / 0.208 \\
    HOI4D & 0.653 / 0.163 & 0.626$^*$ / 0.163 & 0.247 / 0.313 & 0.231$^*$ / 0.302 \\
    Synthetic & 0.786 / 0.793 & 0.782 / 0.780 & 0.365 / 0.586 & 0.338$^*$ / 0.585 \\
    \quad 1\,cm drift & 0.721 / 0.711 & 0.683$^*$ / 0.718 & 0.290 / 0.578 & 0.223$^*$ / 0.503$^*$ \\
    \quad 2\,cm drift & 0.652 / 0.709 & 0.554$^*$ / 0.646 & 0.240 / 0.566 & 0.150$^*$ / 0.527 \\
    \bottomrule
  \end{tabular}}
\end{table}

\paragraph{Training without ADT} (Tab.~\ref{tab:noadt}). ADT records a single apartment, and our models are trained on 23 other ADT sequences from it. We therefore retrained all models, the three likelihood networks as well as the gradient-boosted ones, on the synthetic and ScanNet++ training data only. ADT still enters indirectly. The PCA projection of the appearance tokens is fitted on training images that include ADT, the training pairs were logged with earlier models that had seen ADT, and the training epoch and the thresholds were chosen on ADT development sequences.

IDEM drops in all four metrics with both mask sources, and only the drop in AP50$_\text{mv}$ with CropFormer masks is not significant. The hybrid loses a little AP50 (0.004 / 0.014 with GT / CropFormer masks, both significant), and its other changes are not significant. Without ADT training data, IDEM no longer recovers more moved objects than the hybrid, as neither AP50$_\text{mv}$ nor R$_\text{mv}$ differs significantly. Its AP50 is higher than the hybrid's with GT masks ($+0.010$) and lower with CropFormer masks ($-0.016$), both significantly. It still keeps significantly more identities with GT masks (R$_\text{id}$ $+0.069$), but not with CropFormer masks ($+0.015$, not significant). IDEM's lead in recovering moved objects on ADT thus depends on training data from ADT.
\begin{table}[h]
  \centering\footnotesize
  \caption{\textbf{Training with and without ADT data} (60 ADT test sequences; AP50 / AP50$_\text{mv}$ / R$_\text{mv}$ / R$_\text{id}$; hybrid: identity model seed 0). $^*$Significant difference from training with ADT (paired bootstrap, 95\%).}
  \label{tab:noadt}
  \setlength{\tabcolsep}{3pt}
  \resizebox{\linewidth}{!}{%
  \begin{tabular}{lcc}
    \toprule
    & GT masks & CropFormer masks \\
    \midrule
    IDEM, with ADT & 0.707 / 0.673 / 0.683 / 0.291 & 0.270 / 0.476 / 0.527 / 0.192 \\
    IDEM, without ADT & 0.690$^*$ / 0.574$^*$ / 0.600$^*$ / 0.174$^*$ & 0.214$^*$ / 0.441 / 0.469$^*$ / 0.086$^*$ \\
    hybrid, with ADT & 0.685 / 0.591 / 0.616 / 0.094 & 0.244 / 0.444 / 0.471 / 0.071 \\
    hybrid, without ADT & 0.680$^*$ / 0.586 / 0.611 / 0.105 & 0.230$^*$ / 0.466 / 0.495 / 0.071 \\
    \bottomrule
  \end{tabular}}
\end{table}

\paragraph{Sensitivity} (Tab.~\ref{tab:sens}). On the development splits we changed three frozen thresholds one at a time: the motion threshold on $r_{mj}$, the ownership decay $\lambda$ and the departure strength $\kappa_d$. AP50 changes by at most 0.010 on ADT and in static scenes. Only two of these changes are significant, a gain of 0.004 on ADT with $\lambda=0.7$ and a loss of 0.006 in static scenes with $\kappa_d=2.0$, both with GT masks. R$_\text{mv}$ changes by up to 0.062 and R$_\text{id}$ by up to 0.033, never significantly. With only 150 moved objects (145 for R$_\text{mv}$) the intervals are wide, however, and the largest drop in R$_\text{mv}$ ($\lambda=0.3$, CropFormer masks) has the interval [$-0.123$, $0.000$]. AP50$_\text{mv}$ with GT masks falls significantly, from 0.725 to 0.695 with a motion threshold of 0.7 and to 0.715 with $\kappa_d=1.0$. A motion threshold of 0.3 raises the relocations per static scene significantly, from 0.58 to 2.25 with GT masks. No setting is better than the frozen one in every column.
\begin{table}[h]
  \centering\footnotesize
  \caption{\textbf{Sensitivity} (GT and CropFormer (CF) masks; 20 ADT development sequences: AP50 / R$_\text{mv}$ / R$_\text{id}$; 12 static ScanNet++ development scenes: AP50 (relocations per scene)). $^*$Significant difference from the frozen setting (paired bootstrap, 95\%).}
  \label{tab:sens}
  \setlength{\tabcolsep}{3pt}
  \resizebox{\linewidth}{!}{%
  \begin{tabular}{lcccc}
    \toprule
    & ADT, GT & ADT, CF & static, GT & static, CF \\
    \midrule
    frozen & 0.692 / 0.738 / 0.413 & 0.297 / 0.579 / 0.220 & 0.673 (0.58) & 0.270 (0.17) \\
    motion threshold 0.3 & 0.691 / 0.752 / 0.413 & 0.297 / 0.559 / 0.240 & 0.672 (2.25$^*$) & 0.270 (0.25) \\
    motion threshold 0.7 & 0.691 / 0.724 / 0.407 & 0.300 / 0.586 / 0.220 & 0.673 (0.42) & 0.270 (0.17) \\
    $\lambda=0.3$ & 0.692 / 0.724 / 0.420 & 0.288 / 0.517 / 0.200 & 0.668 (0.58) & 0.274 (0.17) \\
    $\lambda=0.7$ & 0.696$^*$ / 0.724 / 0.427 & 0.289 / 0.559 / 0.253 & 0.670 (0.58) & 0.261 (0.08) \\
    $\kappa_d=1.0$ & 0.692 / 0.731 / 0.400 & 0.297 / 0.579 / 0.220 & 0.669 (0.50) & 0.271 (0.17) \\
    $\kappa_d=2.0$ & 0.692 / 0.724 / 0.413 & 0.294 / 0.559 / 0.233 & 0.667$^*$ (0.50) & 0.272 (0.17) \\
    \bottomrule
  \end{tabular}}
\end{table}

\paragraph{Do the learned components memorise objects?} (Tab.~\ref{tab:hold}). ADT training and test sequences share one apartment and its objects. We chose 31 of the 63 objects that move in any ADT sequence at random and held them out of training in three steps. \emph{Likelihood}: the likelihood networks are retrained without any training or development pair whose mask shows a held-out object. \emph{All components}: in addition, the revision, motion and identity models are replaced by versions trained without any ADT data. \emph{Strict}: in addition, the PCA projection of the appearance tokens is refitted without ADT data, and the likelihood networks are retrained without any pair whose mask \emph{or candidate} shows a held-out object. In the strict step, no learned component is trained on a held-out object. Two indirect links remain. The training pairs are logged with earlier models that had seen these objects, and similar objects stay in the training data, such as a smaller version of a held-out candle dish.

The held-out objects happen to be harder to recover for every method, so we compare methods within each group. No step changes R$_\text{mv}$ on the held-out objects significantly (strict vs.\ all data: $+0.010$ [$-0.018$, $+0.038$] with GT masks, $-0.005$ [$-0.039$, $+0.028$] with CropFormer masks). In the strict step, IDEM still recovers more of them than the hybrid (seed 0), whose identity model was trained on them. The difference is significant with GT masks ($+0.067$ [$+0.011$, $+0.122$]) but not with CropFormer masks ($+0.046$ [$-0.005$, $+0.093$]).

R$_\text{id}$ on the held-out objects falls significantly once the revision classifiers are trained without ADT data. It also falls on the other objects, and the two drops do not differ significantly in any step (strict: the held-out objects lose 0.029 more with GT masks [$-0.098$, $+0.041$] and 0.014 less with CropFormer masks [$-0.050$, $+0.077$]). In the strict step, IDEM keeps significantly more identities of held-out objects than the hybrid with GT masks ($+0.101$ [$+0.052$, $+0.156$]), but not with CropFormer masks ($+0.039$ [$-0.005$, $+0.085$]). We thus detect no larger drop for held-out objects, but the intervals are wide enough to allow an effect of several percentage points, and the strict step replaces several components at once.
\begin{table}[h]
  \centering\footnotesize
  \caption{\textbf{Held-out objects} (60 ADT test sequences; R$_\text{mv}$ / R$_\text{id}$ on the moved objects that are held out and on the others, 194 and 269 for R$_\text{mv}$, 207 and 271 for R$_\text{id}$ (Sec.~\ref{sec:supp_eval}); hybrid: seed 0). $^*$Significant difference from IDEM trained on all data (paired bootstrap, 95\%).}
  \label{tab:hold}
  \setlength{\tabcolsep}{3pt}
  \resizebox{\linewidth}{!}{%
  \begin{tabular}{lcccc}
    \toprule
    & \multicolumn{2}{c}{GT masks} & \multicolumn{2}{c}{CropFormer masks} \\
    \cmidrule(lr){2-3}\cmidrule(lr){4-5}
    & held out & others & held out & others \\
    \midrule
    IDEM, all data & 0.582 / 0.266 & 0.755 / 0.310 & 0.474 / 0.174 & 0.565 / 0.207 \\
    held out: likelihood & 0.577 / 0.246 & 0.743 / 0.295 & 0.459 / 0.155 & 0.565 / 0.214 \\
    held out: all components & 0.588 / 0.179$^*$ & 0.751 / 0.218$^*$ & 0.474 / 0.130$^*$ & 0.572 / 0.155$^*$ \\
    held out: strict & 0.593 / 0.188$^*$ & 0.751 / 0.262 & 0.469 / 0.106$^*$ & 0.550 / 0.125$^*$ \\
    hybrid (trained on all) & 0.526$^*$ / 0.087$^*$ & 0.680$^*$ / 0.100$^*$ & 0.423$^*$ / 0.068$^*$ & 0.506$^*$ / 0.074$^*$ \\
    \bottomrule
  \end{tabular}}
\end{table}

\paragraph{Mask rate.} CropFormer masks are given on every second keyframe of ADT. GT masks are given at the same rate on the 40 added test sequences, but on every keyframe of the first 20 (Sec.~\ref{sec:supp_algo}). To see whether this matters, we also ran the first 20 with GT masks on every second keyframe. Over all 60 sequences, IDEM then reaches AP50 / R$_\text{mv}$ / R$_\text{id}$ of 0.716 / 0.691 / 0.291 instead of 0.707 / 0.683 / 0.291, and the hybrid (seed 0) 0.697 / 0.629 / 0.105 instead of 0.685 / 0.616 / 0.094. The small gains in AP50 are significant, the other changes are not. IDEM's lead over the hybrid is significant in all three metrics at both rates. The mask rate thus does not explain the large gap between GT and CropFormer masks.
\paragraph{Mask source} (Tab.~\ref{tab:masksrc}). We also ran the maps on the automatic masks of SAM ViT-H~\cite{sam} and of SAM\,2 (Hiera-L)~\cite{sam2}. These masks are given on every keyframe, twice as often as CropFormer masks. AP50 is nevertheless much lower than with CropFormer masks for every method that we ran on both. IDEM still has the highest value in every column. With SAM\,2 masks its lead is significant over every method and in every metric. With SAM ViT-H masks it is significant in AP50 and R$_\text{mv}$, but not in R$_\text{id}$, and in AP50$_\text{mv}$ only over the rules. GT masks, at the other extreme, more than double the AP50 of every method that accepts them (Tab.~\ref{tab:main_full}). The low absolute numbers with zero-shot masks are thus largely due to the masks.
\begin{table}[h]
  \centering\footnotesize
  \caption{\textbf{Mask sources} on ADT (AP50 / AP50$_\text{mv}$ / R$_\text{mv}$ / R$_\text{id}$; hybrid: seed 0). Top: 20 development sequences. Bottom: 60 test sequences. $^*$Significant difference from IDEM with the same masks (paired bootstrap, 95\%).}
  \label{tab:masksrc}
  \setlength{\tabcolsep}{3pt}
  \resizebox{\linewidth}{!}{%
  \begin{tabular}{lcc}
    \toprule
    & automatic masks & CropFormer masks \\
    \midrule
    \emph{development} & SAM ViT-H & \\
    IDEM & 0.085 / 0.331 / 0.421 / 0.100 & 0.297 / 0.535 / 0.579 / 0.220 \\
    hybrid & 0.072$^*$ / 0.276 / 0.331$^*$ / 0.047 & 0.256$^*$ / 0.403$^*$ / 0.490$^*$ / 0.073$^*$ \\
    rules & 0.053$^*$ / 0.208$^*$ / 0.303$^*$ / 0.073 & -- \\
    \midrule
    \emph{test} & SAM\,2 & \\
    IDEM & 0.125 / 0.465 / 0.482 / 0.128 & 0.270 / 0.476 / 0.527 / 0.192 \\
    hybrid & 0.110$^*$ / 0.354$^*$ / 0.374$^*$ / 0.054$^*$ & 0.244$^*$ / 0.444 / 0.471$^*$ / 0.071$^*$ \\
    rules + forgetting & 0.083$^*$ / 0.332$^*$ / 0.354$^*$ / 0.027$^*$ & -- \\
    Stream3D & 0.025$^*$ / 0.023$^*$ / 0.043$^*$ / -- & 0.046$^*$ / 0.059$^*$ / 0.089$^*$ / -- \\
    \bottomrule
  \end{tabular}}
\end{table}

\paragraph{Map resolution} (Tab.~\ref{tab:vox}). All methods of our framework use 2\,cm map voxels unless stated otherwise. External methods keep their own settings, and all maps are evaluated at 4\,cm. An earlier version used 3\,cm. We chose 2\,cm on the development splits, before any test run at this resolution, although it costs IDEM AP50 on 3RScan.

On ADT, all three methods gain significantly in AP50 and R$_\text{mv}$ from the finer voxels. IDEM leads the other two significantly in AP50, R$_\text{mv}$ and R$_\text{id}$ at both resolutions. With 2\,cm voxels, IDEM recovers 16 / 17 more of the 145 moved objects (GT / CropFormer masks). Fewer are hardly reconstructed (3 instead of 7 / 4 instead of 11) or fragmented and mixed (1 instead of 9 / 8 instead of 18, categories of Tab.~\ref{tab:misses}). The number merged into a larger instance does not change significantly (16 instead of 15 / 22 instead of 27). In static scenes, IDEM does not change significantly, whereas the hybrid and learned everywhere relocate significantly more often.

On 3RScan (227 / 223 pairs), IDEM's AP50 falls from 0.120 to 0.106 with CropFormer masks (significant) and from 0.720 to 0.714 with GT masks (not significant). R$_\text{mv}$ rises from 0.368 to 0.401 (not significant) and from 0.897 to 0.936 (significant). The maps hold more instances at 2\,cm, 122 instead of 103 per validation pair with CropFormer masks. A larger minimum instance size removes the surplus but not the loss: with 97 or 84 instances per pair, AP50 stays at 0.097, against 0.096 without it and 0.126 at 3\,cm.
\begin{table}[h]
  \centering\footnotesize
  \caption{\textbf{Map resolution} (GT and CropFormer (CF) masks; 20 ADT development sequences: AP50 / R$_\text{mv}$ / R$_\text{id}$; 12 static ScanNet++ development scenes: AP50 (relocations per scene); hybrid: seed 0). $^*$Significant difference from 3\,cm (paired bootstrap, 95\%).}
  \label{tab:vox}
  \setlength{\tabcolsep}{3pt}
  \resizebox{\linewidth}{!}{%
  \begin{tabular}{llcccc}
    \toprule
    & & ADT, GT & ADT, CF & static, GT & static, CF \\
    \midrule
    IDEM & 3\,cm & 0.635 / 0.628 / 0.353 & 0.243 / 0.462 / 0.173 & 0.670 (0.8) & 0.262 (0.2) \\
    & 2\,cm & 0.692$^*$ / 0.738$^*$ / 0.413 & 0.297$^*$ / 0.579$^*$ / 0.220 & 0.673 (0.6) & 0.270 (0.2) \\
    \midrule
    hybrid & 3\,cm & 0.615 / 0.503 / 0.060 & 0.208 / 0.324 / 0.047 & 0.554 (118) & 0.203 (226) \\
    & 2\,cm & 0.669$^*$ / 0.586$^*$ / 0.080 & 0.256$^*$ / 0.490$^*$ / 0.073 & 0.506$^*$ (174$^*$) & 0.196 (287$^*$) \\
    \midrule
    learned & 3\,cm & 0.615 / 0.448 / 0.107 & 0.186 / 0.366 / 0.047 & 0.404 (435) & 0.150 (937) \\
    everywhere & 2\,cm & 0.651$^*$ / 0.545$^*$ / 0.087 & 0.228$^*$ / 0.476$^*$ / 0.087 & 0.360$^*$ (623$^*$) & 0.172 (1145$^*$) \\
    \bottomrule
  \end{tabular}}
\end{table}

\paragraph{Pose drift.}
\begin{figure*}[h]
  \centering
  \input{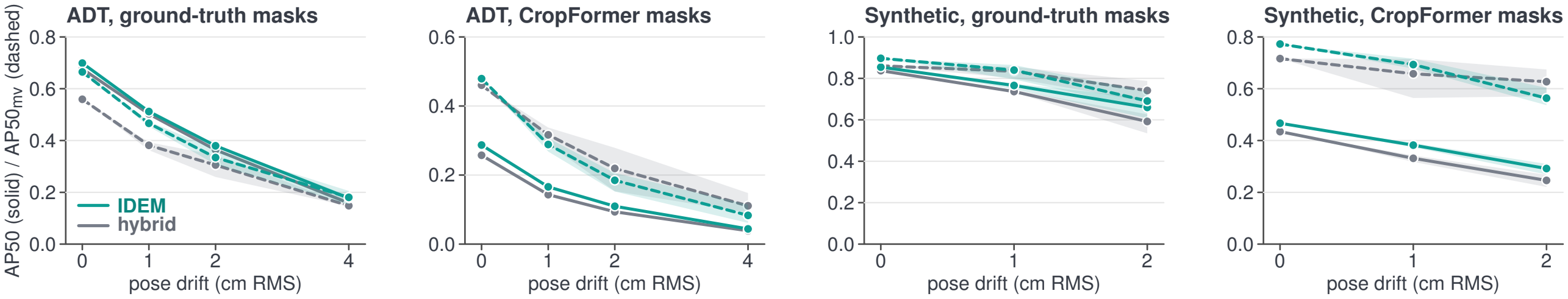}
  \caption{\textbf{Pose drift} (ADT test, 20 sequences, and synthetic test; smooth translation and rotation drift added to the ground-truth camera poses; mean over three drift realizations, band: min--max; hybrid: identity model seed 0). Solid: AP50, dashed: AP50$_\text{mv}$.}
  \label{fig:noise}
\end{figure*}
We add smooth random translation and rotation errors (RMS 1--4\,cm and 0.5$^\circ$ per cm, smoothed over 30 frames) to the ground-truth camera poses and evaluate in the true world frame (Fig.~\ref{fig:noise}, Tab.~\ref{tab:drift}). This drift is harder than the SLAM poses of ADT. Those have an RMSE of 0.5--2.3\,cm (Sec.~\ref{sec:supp_data}), yet both methods lose less AP50 with them (Tab.~\ref{tab:main}) than with 1\,cm of simulated drift.

AP50 falls steeply for both methods, and IDEM's stays significantly higher at every level, on both benchmarks and with both mask sources. For example, it is 0.512 vs.\ 0.503 / 0.166 vs.\ 0.143 on ADT at 1\,cm (GT / CropFormer masks) and 0.660 vs.\ 0.592 / 0.292 vs.\ 0.246 on the synthetic benchmark at 2\,cm.

IDEM's advantage on moved objects does not survive. With GT masks on ADT, it is significant in AP50$_\text{mv}$ and R$_\text{mv}$ up to 1\,cm, but not at 2 or 4\,cm. The hybrid is significantly better in both metrics at 4\,cm on ADT with CropFormer masks, and at 2\,cm on the synthetic benchmark with both mask sources. IDEM keeps significantly more identities at every level on the synthetic benchmark. On ADT it does so up to 2\,cm with GT masks and up to 1\,cm with CropFormer masks. At 4\,cm both methods lose nearly all identities.
\begin{table}[h]
  \centering\footnotesize
  \caption{\textbf{Moved objects under pose drift} (AP50$_\text{mv}$ / R$_\text{mv}$ / R$_\text{id}$; ADT: first 20 test sequences; mean over three drift realizations; hybrid: seed 0). $^*$Significant difference from IDEM (paired bootstrap over sequences, 95\%).}
  \label{tab:drift}
  \setlength{\tabcolsep}{3pt}
  \resizebox{\linewidth}{!}{%
  \begin{tabular}{lcccc}
    \toprule
    & \multicolumn{2}{c}{GT masks} & \multicolumn{2}{c}{CropFormer masks} \\
    \cmidrule(lr){2-3}\cmidrule(lr){4-5}
    & IDEM & hybrid & IDEM & hybrid \\
    \midrule
    ADT, no drift & 0.665 / 0.708 / 0.260 & 0.559$^*$ / 0.625$^*$ / 0.033$^*$ & 0.479 / 0.542 / 0.180 & 0.460 / 0.479 / 0.033$^*$ \\
    \quad 1\,cm & 0.467 / 0.528 / 0.173 & 0.381$^*$ / 0.433$^*$ / 0.038$^*$ & 0.289 / 0.322 / 0.100 & 0.316 / 0.326 / 0.038$^*$ \\
    \quad 2\,cm & 0.334 / 0.382 / 0.098 & 0.306 / 0.361 / 0.033$^*$ & 0.185 / 0.204 / 0.049 & 0.219 / 0.213 / 0.024 \\
    \quad 4\,cm & 0.181 / 0.197 / 0.011 & 0.148 / 0.164 / 0.020 & 0.083 / 0.079 / 0.011 & 0.111$^*$ / 0.106$^*$ / 0.011 \\
    \midrule
    Synthetic, no drift & 0.897 / 0.900 / 0.191 & 0.861 / 0.873 / 0.018$^*$ & 0.773 / 0.782 / 0.136 & 0.716 / 0.745 / 0.000$^*$ \\
    \quad 1\,cm & 0.840 / 0.858 / 0.179 & 0.834 / 0.855 / 0.015$^*$ & 0.693 / 0.730 / 0.112 & 0.658 / 0.712 / 0.006$^*$ \\
    \quad 2\,cm & 0.691 / 0.706 / 0.115 & 0.741$^*$ / 0.752$^*$ / 0.012$^*$ & 0.564 / 0.591 / 0.079 & 0.627$^*$ / 0.652$^*$ / 0.003$^*$ \\
    \bottomrule
  \end{tabular}}
\end{table}

\paragraph{Depth noise} (Tab.~\ref{tab:depthnoise}). The depth of ADT is rendered from the true geometry. We replace it by two noisy versions and keep the masks, the poses and the evaluation against the true geometry. \emph{N1} follows the noise model of a structured-light sensor~\cite{nguyen2012kinect}, with $\sigma = 1.2\,\text{mm} + 1.9\,\text{mm}\cdot(z/\text{m} - 0.4)^2$ at depth $z$, and drops half of the pixels at depth edges and 1\% of the others. The remaining pixels have a median error of 4\,mm and a 95th percentile of 46\,mm. \emph{N2} averages depth down to 256$\times$192, the resolution of a phone LiDAR depth map, adds Gaussian noise of 1\% of the depth and upsamples by nearest neighbour (median error 15\,mm, 95th percentile 93\,mm).

Under N1, IDEM loses 0.022 / 0.038 AP50 (GT / CropFormer masks, both significant). Its AP50$_\text{mv}$ and R$_\text{mv}$ do not change significantly, and its R$_\text{id}$ falls significantly only with CropFormer masks, from 0.192 to 0.157. It stays significantly better than the hybrid in every column. Against learned everywhere this also holds with GT masks, but with CropFormer masks only the lead in R$_\text{id}$ is significant.

Under N2, IDEM drops significantly in every column. Its R$_\text{id}$ falls significantly more than that of both other methods ($-0.094$ / $-0.063$), and its R$_\text{mv}$ significantly more than that of learned everywhere ($-0.127$ / $-0.110$ against $-0.076$ / $-0.045$). It still keeps significantly more identities than both with either mask source. With GT masks, its lead in AP50 and R$_\text{mv}$ is also significant. With CropFormer masks, IDEM does not differ significantly from either in AP50$_\text{mv}$ and R$_\text{mv}$. Its AP50 is significantly higher than the hybrid's (0.200 vs.\ 0.177) but lower than that of learned everywhere (0.219).
\begin{table}[h]\centering\footnotesize
\caption{\textbf{Depth noise} (60 ADT test sequences; GT poses; one run per method, seed 0 for the hybrid and learned everywhere; $^*$significant difference from IDEM under the same depth).}
\label{tab:depthnoise}
\setlength{\tabcolsep}{2.2pt}\resizebox{\linewidth}{!}{\begin{tabular}{llcccccccc}\toprule
 & & \multicolumn{4}{c}{GT masks} & \multicolumn{4}{c}{CropFormer masks}\\\cmidrule(lr){3-6}\cmidrule(lr){7-10}
Depth & Method & AP50 & AP50$_\text{mv}$ & R$_\text{mv}$ & R$_\text{id}$ & AP50 & AP50$_\text{mv}$ & R$_\text{mv}$ & R$_\text{id}$\\\midrule
exact & hybrid & 0.685$^*$ & 0.591$^*$ & 0.616$^*$ & 0.094$^*$ & 0.244$^*$ & 0.444 & 0.471$^*$ & 0.071$^*$\\
 & learned everywhere & 0.667$^*$ & 0.574$^*$ & 0.575$^*$ & 0.130$^*$ & 0.225$^*$ & 0.412$^*$ & 0.462$^*$ & 0.082$^*$\\
 & IDEM & \textbf{0.707} & \textbf{0.673} & \textbf{0.683} & \textbf{0.291} & \textbf{0.270} & \textbf{0.476} & \textbf{0.527} & \textbf{0.192}\\\midrule
N1 & hybrid & 0.663$^*$ & 0.603$^*$ & 0.618$^*$ & 0.103$^*$ & 0.219$^*$ & 0.423$^*$ & 0.473$^*$ & 0.069$^*$\\
 & learned everywhere & 0.622$^*$ & 0.551$^*$ & 0.575$^*$ & 0.119$^*$ & 0.222 & 0.440 & 0.484 & 0.092$^*$\\
 & IDEM & \textbf{0.684} & \textbf{0.684} & \textbf{0.678} & \textbf{0.297} & \textbf{0.232} & \textbf{0.478} & \textbf{0.525} & \textbf{0.157}\\\midrule
N2 & hybrid & 0.600$^*$ & 0.487 & 0.505$^*$ & 0.082$^*$ & 0.177$^*$ & 0.373 & 0.397 & 0.059$^*$\\
 & learned everywhere & 0.580$^*$ & 0.497 & 0.499$^*$ & 0.096$^*$ & \textbf{0.219}$^*$ & \textbf{0.377} & \textbf{0.417} & 0.073$^*$\\
 & IDEM & \textbf{0.627} & \textbf{0.525} & \textbf{0.555} & \textbf{0.197} & 0.200 & 0.369 & \textbf{0.417} & \textbf{0.130}\\\bottomrule
\end{tabular}}\end{table}
\paragraph{Runtime} (Tab.~\ref{tab:runtime}). We time the methods of the table on the same two ADT test sequences (1198 and 1248 frames) and the same machine (two 32-core AMD EPYC 9354, NVIDIA RTX 4500 Ada). The CPU back ends run four at a time, each on its own cores. The 2D front end (masks and features) is timed separately.

\emph{Where the time goes.} The main cost is rigid alignment, which provides six of the 44 cues of the likelihood network. Every geometrically ambiguous mask--candidate pair is aligned by ICP from two initializations, which makes 31--42 distinct alignments per frame. Networks retrained without these cues need no alignment, and the back end is then four to six times faster on one thread. This costs 0.001 / 0.006 AP50 and 0.011 / 0.000 R$_\text{id}$ on ADT and 0.003 / 0.009 AP50 on static ScanNet++ (GT / CropFormer masks, Tab.~\ref{tab:comp}).

\emph{Parallel version.} The runs behind all reported results compute the alignments one after another (\emph{sequential}). The parallel version computes those of a frame together on worker threads and serves repeated ones from a cache. Its final maps and revision logs are byte-identical to the reported ones in all runs that we compared (20 ADT test sequences, both mask sources).

\emph{Real time.} The input has 10 frames per second. The parallel back end is three to five times slower than that, and two to three times slower without the ICP cues. The front end is five to six times slower, mostly because of CropFormer and CLIP. IDEM thus does not run in real time. The identity latencies of Tab.~\ref{tab:lat} are in sequence time, and a system that has to keep up with the camera would add its processing backlog to them.
\begin{table}[h]
  \centering\footnotesize
  \caption{\textbf{Speed} in input frames per second on two ADT test sequences, and peak memory on the CPU. In these sequences GT masks come on every keyframe and CropFormer masks on every second one. The front end computes CropFormer masks with CLIP and DINOv2 features on every fourth input frame, without loading the models. It is not included in the other rows.}
  \label{tab:runtime}
  \setlength{\tabcolsep}{3pt}
  \begin{tabular}{lccc}
    \toprule
    & GT masks & CropFormer & memory \\
    \midrule
    \emph{CPU} & & & \\
    IDEM, sequential, 1 thread & 0.8--0.9 & 0.8--0.9 & 0.9\,GB \\
    IDEM, parallel, 4 threads & 1.9--2.1 & 2.1--2.2 & 1.2\,GB \\
    IDEM, parallel, 16 threads & 1.9--2.1 & 2.8--3.1 & 1.6\,GB \\
    IDEM without ICP cues, 1 thread & 3.2--3.5 & 4.9--5.0 & 0.9\,GB \\
    geometry-first hybrid, 1 thread & 4.0--4.5 & 7.9--8.7 & 0.9\,GB \\
    \midrule
    \emph{GPU} & & & \\
    Stream3D & 4.1--4.8 & 8.2--9.2 & \\
    ESAM-E & -- & 8.2--8.4 & \\
    front end & -- & 1.6--1.9 & \\
    \bottomrule
  \end{tabular}
\end{table}
\input{fig/qual_main}
\input{fig/qual_rev}
\begin{figure}[t]
  \centering
  \resizebox{\linewidth}{!}{\input{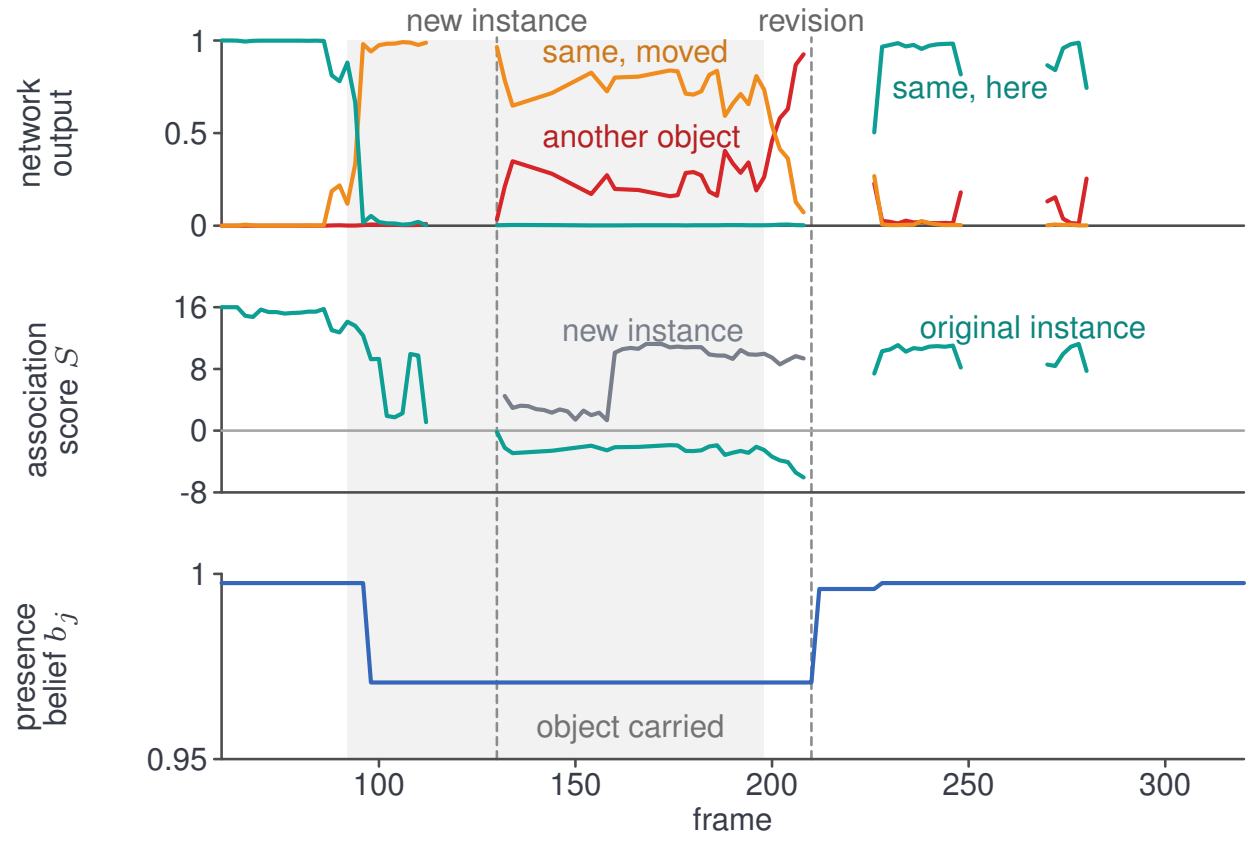}}
  \caption{\textbf{Inside the revision of Fig.~\ref{fig:qual_rev}} (GT masks). Values are shown for every frame in which a mask of the object is scored against the instance. Top: network output for these masks against the original instance. When the object is lifted, ``same object, here'' gives way to ``same object, moved''. Middle: association score $S$ (Eq.~\ref{eq:posterior}) for joining the original instance (teal) or the new one (grey). A mask can join only if $S>0$. Bottom: presence belief of the original instance. In frames 96--112 the original instance is relocated with the object. This resets $\beta_j$ from 6 to $\beta_0=3$, and the confirmation in the same frame raises it to 3.5. The object is next seen at frame 130. Its mask no longer overlaps the instance, so the prior of a match is $\rho(1-b_j)=0.015$. The score falls just below zero ($-0.16$), and the object starts a new instance. After the object is put down, the revision at frame 210 merges the new instance into the original one. The original was never marked missing (its belief stays at 0.97), so the pair was opened from the arrival side. The original instance takes over the new one's geometry and belief. Later masks are again explained as ``same object, here''.}
  \label{fig:mech}
\end{figure}
\input{fig/qual_supp}
\paragraph{Where is it now?} (Tab.~\ref{tab:whereis}). A user who saw an object before it was moved asks the final map where it is now. The map answers from its memory of the object, which is the set of instances created from a mask of the object before it first moved. The answer is the centroid of the largest such instance that is still in the final map. It is \emph{correct} within 0.3\,m of the object's true final centroid, otherwise \emph{stale} within 0.3\,m of the place where the object was first seen, and \emph{wrong} elsewhere. It is \emph{missing} if no such instance is left.

Of the 478 moved objects in the 60 ADT test sequences, 104 end within 0.3\,m of the place where they were first seen. For these, a map that never moves anything can give the right answer. We therefore report the other 374 separately.

On these 374, IDEM answers correctly significantly more often than every alternative with both mask sources, but still only for 29\% / 18\% (GT / CropFormer masks). The hybrid and the static world almost never do. IDEM's misleading answers, stale or wrong, add up to 31\% / 36\%. This does not differ significantly from learned everywhere (30\% / 32\%) or the hybrid (31\% / 33\%). It is significantly more than for SAM\,2 tracking (20\% / 24\%), which has no memory of most objects, and significantly less than for the static world (83\% / 69\%). Among them, IDEM gives more wrong answers than every alternative (not significant against learned everywhere with GT masks).

On the 104 objects that end near their first place, the order differs. The static world is significantly better than IDEM with both mask sources, and learned everywhere with GT masks.
\begin{table}[h]
  \centering\footnotesize
  \caption{\textbf{Where is it now?} Share of answers for moved objects that end at least 0.3\,m from their first place (374), and share of correct answers for those that end closer to it (104). The hybrid uses seed 0. $^*$Significant difference from IDEM (paired bootstrap over sequences, 95\%).}
  \label{tab:whereis}
  \setlength{\tabcolsep}{4pt}
  \resizebox{\linewidth}{!}{%
  \begin{tabular}{lccccc}
    \toprule
    & \multicolumn{4}{c}{ends $\ge$0.3\,m away} & ends closer \\
    \cmidrule(lr){2-5}\cmidrule(lr){6-6}
    & correct & stale & wrong & missing & correct \\
    \midrule
    \emph{GT masks} \\
    static world & 0.008$^*$ & 0.826$^*$ & 0.008$^*$ & 0.158$^*$ & 0.894$^*$ \\
    SAM\,2 tracking & 0.094$^*$ & 0.144$^*$ & 0.051$^*$ & 0.711$^*$ & 0.337$^*$ \\
    learned everywhere & 0.112$^*$ & 0.225 & 0.080 & 0.583$^*$ & 0.702$^*$ \\
    hybrid & 0.045$^*$ & 0.291$^*$ & 0.021$^*$ & 0.642$^*$ & 0.654 \\
    IDEM & 0.289 & 0.195 & 0.118 & 0.398 & 0.596 \\
    \midrule
    \emph{CropFormer masks} \\
    static world & 0.013$^*$ & 0.666$^*$ & 0.021$^*$ & 0.299$^*$ & 0.692$^*$ \\
    SAM\,2 tracking & 0.088$^*$ & 0.150$^*$ & 0.086$^*$ & 0.676$^*$ & 0.452 \\
    learned everywhere & 0.067$^*$ & 0.243 & 0.075$^*$ & 0.615$^*$ & 0.529 \\
    hybrid & 0.032$^*$ & 0.275$^*$ & 0.053$^*$ & 0.639$^*$ & 0.558 \\
    IDEM & 0.182 & 0.214 & 0.147 & 0.457 & 0.529 \\
    \bottomrule
  \end{tabular}}
\end{table}

\paragraph{What did not work.} These are the main changes that we tried and dropped. Items (i)--(vi) were tested with earlier versions of the system (3\,cm map voxels), mostly on the ADT and ScanNet++ development splits. Pairs are GT / CropFormer masks, and $^*$ marks a significant change.

(i) \emph{Masks from SAM~2 video tracking}, started from CropFormer masks. They cover fewer objects. On the same 1219 frames, 39\% of the visible objects have a mask with an IoU of at least 0.5, against 46\% with CropFormer (34\% against 42\% for objects of 300--2000 pixels).

(ii) \emph{A separate re-identification model}, trained only on pairs of masks and instances without 3D overlap. On objects that move, its average precision is 0.118, against 0.184 for the identity model of that version. This comparison favours the identity model. It had seen most of these sequences in training, while the separate model was cross-validated over sequences.

(iii) \emph{A weaker presence prior for relocations.} Raising $\rho$ from 0.5 to 3 increases R$_\text{id}$ on ADT from 0.067 / 0.040 to 0.120$^*$ / 0.080$^*$, but lowers AP$_{50}$ on ScanNet++ from 0.660 / 0.238 to 0.621$^*$ / 0.200$^*$. Without the prior, AP$_{50}$ on ScanNet++ falls to 0.519$^*$ / 0.183$^*$, and R$_\text{id}$ (0.100 / 0.087) is not significantly higher.

(iv) \emph{Splitting an instance whose masks differ in appearance} (tested in the hybrid). All four settings lower AP$_{50}$ significantly, by 0.01--0.03 on ADT and by 0.02--0.11 on ScanNet++. None changes R$_\text{mv}$ significantly.

(v) \emph{Keeping a mask with the instance that it clearly overlaps}, unless the learned model strongly rejects this (tested in learned association). With CropFormer masks, AP$_{50}$ on ADT falls from 0.168 to 0.142$^*$. If the rule is limited to instances at most four times as large as the mask, nothing changes significantly.

(vi) \emph{Matching masks to those of the previous frame}, warped into the current view, for masks that learned association leaves unmatched. We tried this in four configurations. None gained significantly with both mask sources, and three lost AP$_{50}$ on ADT with CropFormer masks (by 0.02--0.03$^*$).

(vii) \emph{A neural revision scorer} in place of the gradient-boosted trees. Its average precision on the ADT development split is 0.30 against 0.34 for pairs opened by a departure, and 0.57 against 0.55 for pairs opened by an arrival (one training run). The trees are those of the final system. Their precision differs from Sec.~\ref{sec:supp_learn} because these pairs come from later logs. We did not run it in the full system. Better scoring could still help. If ground truth scores the same pairs, the final IDEM keeps the identity of 51\%$^*$ / 31\%$^*$ of the moved objects on this split instead of 41\% / 22\%.

\section{Qualitative results}
\label{sec:supp_qual}
Fig.~\ref{fig:qual} compares final maps after a move, and Fig.~\ref{fig:qual_supp} adds three examples. We chose these five objects because IDEM keeps their identity and the hybrid does not, so they are not typical. Over all ADT test sequences, IDEM keeps the identity of 29\% / 19\% of the moved objects with GT / CropFormer masks (Tab.~\ref{tab:rid}). Figs.~\ref{fig:absorb} and~\ref{fig:r3s_fail} show failures. Fig.~\ref{fig:qual_rev} follows one identity revision frame by frame, and Fig.~\ref{fig:mech} shows the network output, the association score and the presence belief behind it. All maps come from the final IDEM and the baselines of the main tables.

The supplementary video has three parts. The first shows the revision of Fig.~\ref{fig:qual_rev} as it unfolds, for IDEM and learned everywhere. The second shows the final maps of Fig.~\ref{fig:teaser}. The third shows the static ScanNet++ scene of Fig.~\ref{fig:teaser} and marks the instances that each method has relocated so far. At the end, learned everywhere has made 738 relocations and IDEM none. The two moved objects were selected because IDEM keeps their identity, so the video closes with R$_\text{id}$ over the whole ADT test set.

\end{document}